\documentclass[10pt,twocolumn,letterpaper]{article}
\usepackage[OT1]{fontenc}
\usepackage{iftex}
\ifXeTeX
  \usepackage{newunicodechar}
  \newunicodechar{’}{\textquoteright}
  \newunicodechar{‘}{\textquoteleft}
  \newunicodechar{–}{\textendash}
  \newunicodechar{—}{\textemdash}
\fi

\usepackage[pagenumbers]{cvpr}

\newcommand{\method}{Mathes\xspace}

\usepackage{booktabs}
\usepackage{array}
\usepackage{multirow}
\usepackage{graphicx}
\usepackage{booktabs,algorithm,algpseudocode}

\newlength{\RealTestWidth}
\newcommand{\RealTestPair}[1]{%
    \includegraphics[width=\RealTestWidth]
        {Figure/real_test/images/#1_reference.jpg} &
    \includegraphics[width=\RealTestWidth]
        {Figure/real_test/images/#1_reconstruction.jpg}%
}

\newlength{\maresBaseWidth}
\newlength{\maresHarnessWidth}
\newlength{\maresMetricWidth}

\definecolor{cvprblue}{rgb}{0.21,0.49,0.74}
\usepackage[breaklinks,colorlinks,allcolors=cvprblue]{hyperref}
\hypersetup{pdfauthor={Cheng Wan, Yongsen Mao, Zhiyang Dou, Haiping Wang, Yiheng Zhang, Guanghui Ma, Minhua Xu, Yuanzhi Gan, Yuan Liu, Wenping Wang},pdftitle={Mathes: Multi-Agent Tool Harness Framework with Evolving Strategies for Agentic Single-view 3D Reconstruction}}

\def\confName{CVPR}
\def\confYear{2027}

\title{Mathes: \underline{M}ulti-\underline{A}gent \underline{T}ool \underline{H}arness Framework with \underline{E}volving \underline{S}trategies for Agentic Single-view 3D Reconstruction}

\author{%
\parbox{\textwidth}{\centering
Cheng Wan\textsuperscript{1}\quad Yongsen Mao\textsuperscript{1}\quad Zhiyang Dou\textsuperscript{2}\quad Haiping Wang\textsuperscript{1}\quad Yiheng Zhang\textsuperscript{1}\\[3pt]
Guanghui Ma\textsuperscript{3}\quad Minhua Xu\textsuperscript{3}\quad Yuanzhi Gan\textsuperscript{3}\quad Yuan Liu\textsuperscript{1,\dag}\quad Wenping Wang\textsuperscript{4,\dag}\\[6pt]
{\small
\textsuperscript{1}The Hong Kong University of Science and Technology, Hong Kong\\
\textsuperscript{2}Massachusetts Institute of Technology, USA\\
\textsuperscript{3}Tencent, China\\
\textsuperscript{4}Texas A\&M University, College Station, USA\\
\textsuperscript{\dag}Corresponding authors.
}
}}

\makeatletter
\patchcmd{\@maketitle}{\vskip .375in}{\vskip .125in}{}{}
\patchcmd{\@maketitle}{\vspace*{24pt}}{\vspace*{10pt}}{}{}
\patchcmd{\@maketitle}{\vspace*{12pt}}{\vspace*{4pt}}{}{}
\g@addto@macro\@maketitle{%
    \noindent
    \begin{minipage}{\textwidth}
        \centering
    \includegraphics[width=\linewidth]{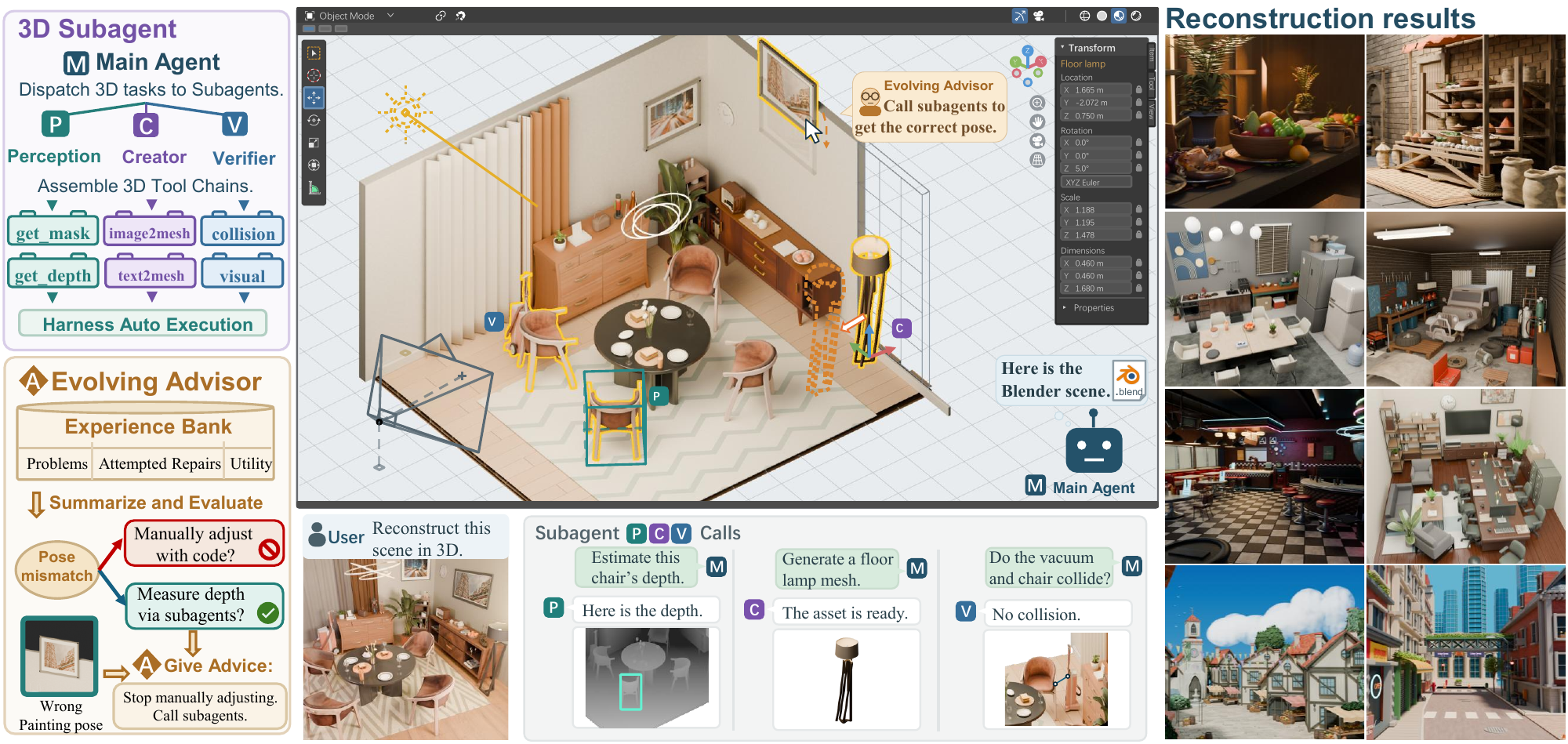}
        \captionof{figure}{
            \textbf{Overview of \method}.
            Our multi-agent harness enables coding agents to reconstruct complex 3D scenes through specialized 3D subagents and experience-guided refinement.
            The right shows diverse reconstruction results across different scene types.
        }
        \label{fig:teaser}
    \end{minipage}
    \par\vspace{6pt}
}
\makeatother

\begin{document}
\maketitle

\begin{abstract}
Coding agents have demonstrated strong 3D generation capabilities,
yet accurate single-view 3D scene reconstruction remains a challenge. 
Their reconstruction decisions primarily rely on 2D observations, 
leading to frequent spatial inconsistency, missing details, and physical implausibility. 
Specialized 3D modules can help bridge this 2D-3D gap.
However, existing methods often confine coding agents to limited stages of predefined 3D pipelines,
severely limiting agents' capability.
To address these limitations, we propose \method, a multi-agent harness framework that enables coding agents to flexibly orchestrate 3D modules and improve their use through experience. Specifically, 3D subagents autonomously
orchestrate
standardized 3D tool bricks into executable pipelines, review their results, and return reliable 3D evidence to the main agent, reducing tool orchestration overhead. 
Meanwhile, we design an evolving advisor to abstract past reconstruction issues and repair outcomes into reusable strategies, guiding agents to prioritize promising repairs.
Extensive experiments on \method-Bench demonstrate that \method outperforms GPT-6 Astra across multiple metrics and generalizes across foundation models and consistently outperforms different coding harnesses.
Project page: \url{https://adamcwan.github.io/mathes-page/}.
\end{abstract}

\section{Introduction}

\label{sec:introduction}

Coding agents have demonstrated strong capabilities across a wide range of tasks \cite{yang2024swe,guo2024ds, wang2024executable, wang2025openhands,antoniades2025swe}. 
Recently, they have also been applied to various 3D tasks, achieving impressive results \cite{blenderworld,4dcodebench,lmbuild}. These agents can directly manipulate Blender to construct objects from basic geometric primitives and render images for feedback. Through iterative refinement, they can generate high-quality individual objects \cite{blenderalchemy,l3go,articraft}, human figures \cite{meshy2026mcp,tripo2026claude}, and even complex scenes \cite{viga,code-as-room,immersegen,li2026recursivecodeworldmodels}.

\begin{figure*}[t]
    \centering
    \includegraphics[width=\linewidth]{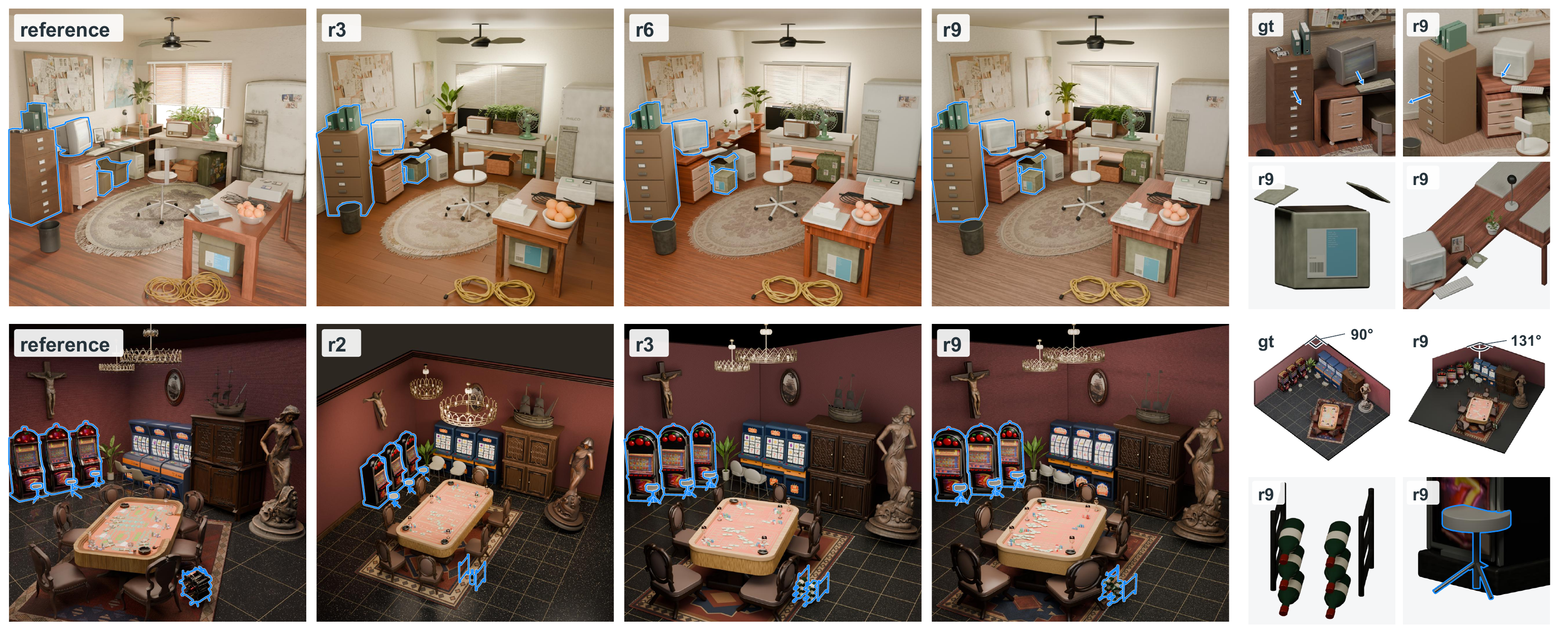}
    \caption{Astra's Performance on \method-bench over nine rounds. Obvious deviations and errors are highlighted with blue outlines and shown in the right panels. While Astra repeatedly refines less important details, these obvious errors remain largely unresolved. 
    }
    \label{fig:casino_comparison}
\end{figure*}

Recent advances in coding agents have demonstrated remarkable potential for single-view 3D scene reconstruction~\cite{lego-anything,blenderworld}. Unlike methods that produce monolithic representations, coding agents can construct complete, decomposed 3D scenes with individually modeled objects, offering greater flexibility for downstream editing, rendering, and simulation. \textit{However, how accurately can these agents recover complex 3D scenes, and what limitations remain behind their visually appealing results?}

To systematically evaluate the capabilities and limitations of coding agents in single-view 3D reconstruction, we introduce \method-bench, a challenging benchmark comprising 30 diverse scenes and over 2,500 visible assets across local arrangements, indoor rooms, and outdoor environments. Our evaluation of GPT-6 Astra \cite{openai_gpt6_astra} reveals a fundamental limitation in its reconstruction process: Astra primarily relies on comparing reference images with rendered outputs to guide code generation and iterative refinement. This leads to two major challenges, as illustrated in Fig.~\ref{fig:casino_comparison}. First, \textit{Perceptual Hallucination}: The agent often misinterprets intricate object details or overlooks less salient objects, resulting in inaccurate geometry and inconsistent scene layouts. Second, \textit{Ineffective Refinement}: The agent repeatedly modifies visually prominent discrepancies without effectively correcting underlying reconstruction errors, sometimes even disrupting previously accurate geometry. These findings highlight a critical gap between 2D visual feedback and 3D structural accuracy, limiting the reliability of coding agents for complex scene reconstruction.

Specialized 3D tools offer a promising solution to bridge this 2D–3D gap. 3D perception models \cite{vggt,groundingdino} can estimate scene layouts, generative models \cite{trellis,sam3d} can provide high-quality object assets, and 3D verification tools, such as physics simulators \cite{nvidia_isaac_sim}, can identify structural errors overlooked by 2D visual comparisons. \textit{However, effectively orchestrating these tools remains challenging for coding agents.} Even a single task, such as room layout estimation, may require coordinating multiple tools and interpreting extensive outputs, consuming substantial context and complicating the agent's decision-making. To circumvent these challenges, prior approaches \cite{litereality-agent,harmony,lumera,aha3d,kim2026sceneconductor3dscenegeneration,wu2026phymixphysicallyconsistentsingleimage} typically integrate 3D tools into \textit{manually predefined pipelines}, where scene layouts and assets are generated through fixed procedures before the coding agent performs subsequent construction or refinement. While simplifying tool orchestration, such rigid pipelines limit the agent's autonomy in planning reconstruction steps and adaptively leveraging 3D tools, restricting the potential of coding agents.

To address these limitations, we propose \textbf{\method}, a \textbf{M}ulti-\textbf{A}gent \textbf{T}ool \textbf{H}arness with \textbf{E}volving \textbf{S}trategies for 3D scene reconstruction. \method empowers coding agents to autonomously leverage specialized 3D tools for more reliable scene reconstruction, while continuously improving their refinement strategies through accumulated experience. It introduces two key components: \textbf{3D subagents} for flexible 3D tool orchestration and an \textbf{evolving advisor} for experience-guided refinement.

First, to mitigate \textbf{perceptual hallucinations}, we introduce \textbf{3D subagents} that enable coding agents to effectively leverage specialized 3D tools. Directly exposing numerous complex 3D tools to a single coding agent often leads to unreliable tool selection and execution. Prior approaches \cite{litereality-agent,harmony,lumera,aha3d} mitigate this complexity through predefined pipelines, but at the cost of restricting the agent's autonomy. In contrast, \method adopts a \textbf{task-specialized multi-agent architecture}, where different groups of 3D tools are assigned to dedicated subagents for perception, generation, and verification. By reducing the tool complexity faced by each agent, this design enables subagents to autonomously select and compose appropriate tools without constraining the overall reconstruction to a fixed pipeline. To further facilitate flexible tool composition, we standardize 3D modules into interchangeable \textbf{tool bricks}, which subagents can dynamically assemble into executable \textbf{brick chains}. These designs enable more reliable and adaptive use of 3D capabilities, providing the main coding agent with richer geometric evidence to reduce perceptual hallucinations.

Second, to overcome \textbf{ineffective refinement}, we introduce an \textbf{evolving advisor} that guides reconstruction using accumulated repair experience. Rather than directly overwhelming the main agent with numerous verification results, the advisor determines \textit{which errors to prioritize and how to address them}. Specifically, an \textbf{experience bank} records detected issues, attempted repairs, and their observed outcomes across iterations, and distills them into reusable issue categories and repair strategies with estimated effectiveness. Leveraging this experience, the advisor filters and prioritizes verification feedback, identifies overlooked or repeatedly unresolved errors, and recommends promising repair strategies to the main agent. By turning raw verification feedback into experience-informed guidance with evolving repair strategies, \method reduces redundant modifications and enables more targeted and effective iterative refinement.

Extensive experiments demonstrate \method's effectiveness and adaptivity. Our method achieves leading performance across asset fidelity, layout accuracy, image similarity, and physical plausibility, outperforming GPT-6 Astra with Codex.  Our harness also consistently outperforms existing coding harnesses, including Codex, Cursor \cite{cursor_agent}, and DeepSeek Harness \cite{deepseek_harness}.
Ablation studies and long-task evaluation further validate the benefits of \method in enhancing reconstruction capabilities and reducing ineffective refinement iterations.
\section{Related Work}
\label{sec:related work}

\paragraph{Coding Agents for 3D tasks.}
Coding agents have demonstrated strong capabilities in 3D creation. 
Early works explored LLM-based scene layout planning \cite{layoutgpt,layoutvlm,holodeck},
while recent works extended agents to complex scene synthesis through code generation and tool usage \cite{scenecraft, ll3m,liu2025agentic3dscenegeneration,sceneweaver,ling2025scenethesislanguagevisionagentic}. 
With the advances of foundation models such as GPT-6 Astra, coding agents have become increasingly capable of directly writing and executing Blender code to create complex 3D objects and scenes \cite{sceneorchestra,viga,seig,code-as-room,articraft,luo2026scenerigagenticsimulationready3d,shan2026unravelrecoveringinteractive3d}. 
In these tasks, agents automatically plan object geometry and scene layouts, construct 3D content through code, and iteratively refine their results using rendered feedback. 
However, despite their impressive performance in 3D generation, accurate reconstruction still remains challenging \cite{blenderworld,code4scene,lego-anything}. 

\paragraph{3D Modules for Coding Agents.}
Recent works have explored integrating specialized 3D modules into agentic scene reconstruction. 
These include 3D perception modules for estimating scene geometry and layouts \cite{litereality-agent,harmony,lumera,aha3d}, 3D generation models for reconstructing individual objects \cite{rest3d, scenemosaic}, and physics simulators for improving scene plausibility \cite{sage,rest3d}.
However, these approaches typically
integrate 3D tools into manually predefined pipelines.
They generate scene layouts and assets through fixed procedures, before the coding agent continues or refines the pipeline outcome.
This design 
restricts the agent from freely orchestrating 3D modules, 
limits its high-level planning ability, 
and can even become a bottleneck to pipeline adaptability when intermediate module results fail.

\section{Benchmark}
\label{sec:benchmark}

We first introduce Mathes-Bench, our benchmark for evaluating coding agents in 3D scene reconstruction.
Existing 3D reconstruction benchmarks, like 3DFront \cite{3dfront} and ScanNet \cite{scannet}, have two limitations. 
First, they primarily focus on common indoor scenes, such as bedrooms and living rooms, with limited scene and asset diversity. 
Second, most scenes contain only a few large objects with simple geometry, appearance, and layouts,
making them insufficiently challenging for frontier agents such as GPT-6 Astra.

\begin{figure}[htbp]
    \centering
    \includegraphics[width=\linewidth]{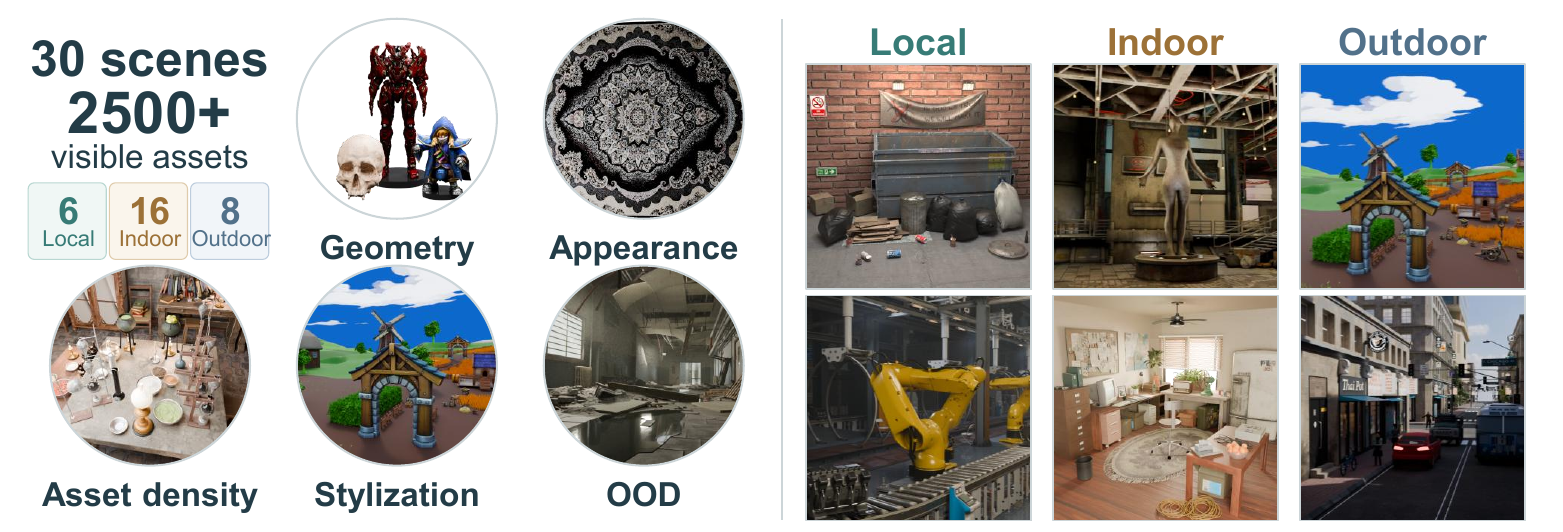}
    \caption{Overview of Mathes-Bench, comprising 30 scenes
    and over 2500 visible assets across local arrangements,
    indoor scenes, and outdoor environments, with five reconstruction challenges.
    }
    \label{fig:mares_bench}
\end{figure}

\begin{figure*}[t]
    \centering
    \includegraphics[width=\textwidth]{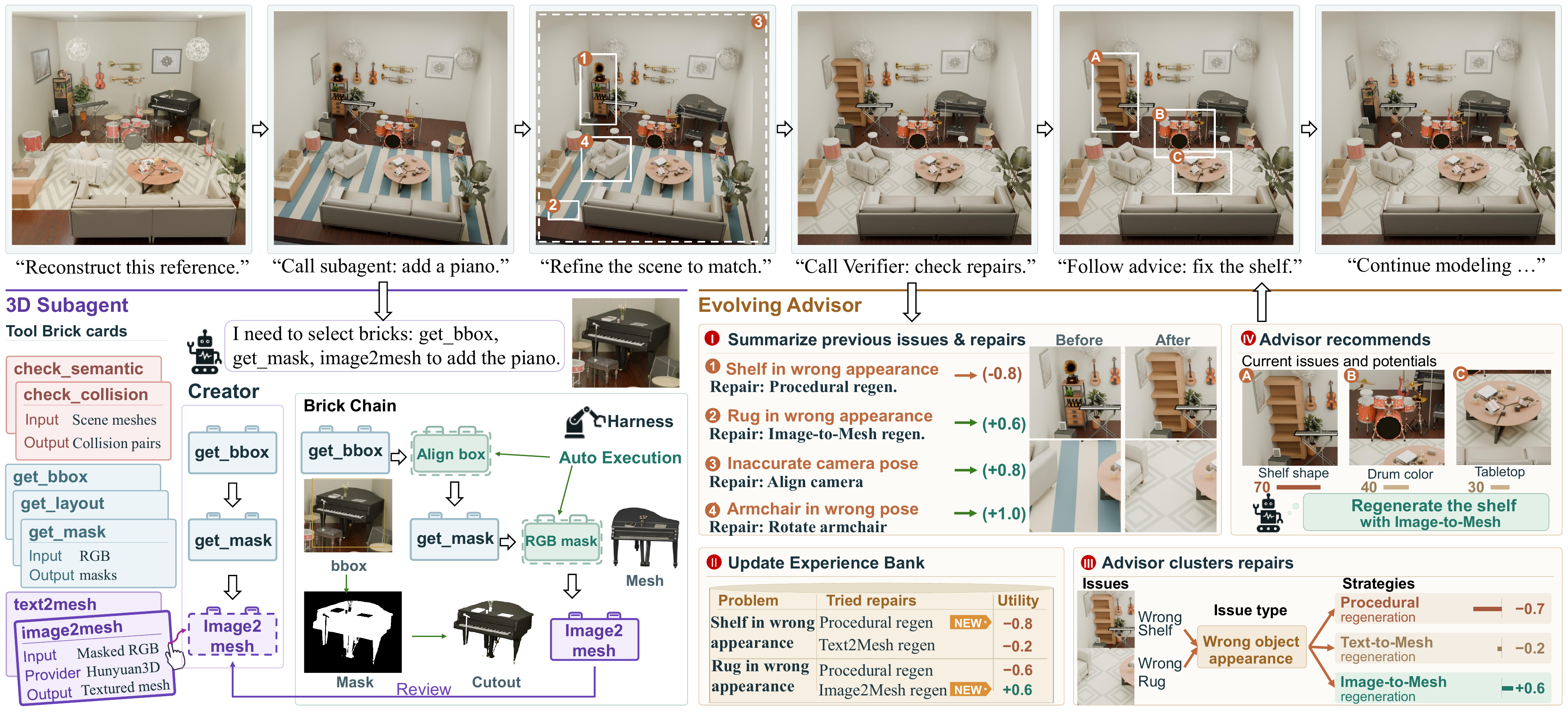}
    \caption{Overview of \method: 3D subagents orchestrate specialized tools, while the evolving advisor guides better refinement.}
    \label{fig:mares_pipeline}
\end{figure*}

To address this, we introduce Mathes-Bench, a single-view 3D scene reconstruction benchmark containing 30 scenes with 3D ground-truth and over 2,500 visible assets.
We construct 6 local arrangements, 16 indoor scenes, and 8 outdoor environments using existing datasets \cite{imaginarium} and free 3D assets from the Unreal Engine, each with a distinct theme. 
We define five reconstruction challenges with explicit, measurable criteria: (1) complex asset geometry, (2) complex asset appearance, (3) dense assets, (4) stylized scenes, and (5) out-of-distribution assets or environments. 
We collect and assemble assets from open datasets and free asset libraries for Unreal Engine, and manually refine each scene to meet at least three of the five challenges. 
We then review and adjust to ensure the plausibility and complexity of both the 3D scene and its rendered reference image.

We evaluate GPT-6 Astra (running in Codex with Hunyuan3D MCP \cite{hunyuan3d_mcp}) on Mathes-Bench and ask it to iteratively refine. 
We find that despite closely matching the reference images, Astra exhibits two major limitations.
First, the agent frequently gets trapped in perceptual hallucination, misinterpreting or overlooking object details.
Moreover, the agent often repeatedly attempts ineffective, even detrimental refinement. It spends substantial effort to adjust minor details, ignores critical issues, and even causes new errors.
\cref{fig:casino_comparison} illustrates such failures: across nine refinement iterations, the agent overlooks obvious orientation errors, oversimplified assets, and interpenetrated or floating objects. 
In the casino scene, it even breaks the previously correct right-angle room structure into an obtuse angle to improve visual similarity. 
To overcome these critical gaps between 2D visual feedback and 3D structural accuracy, we propose \method to equip coding agents with 3D tools.

\section{Method}

In this section, we introduce \method and its two core components: 3D subagents and the evolving advisor.
We first formalize the reconstruction process of a coding agent $\mathrm{AGENT}$ from a reference image $I$ as:
\begin{equation}
\label{equ:agent loop}
    a_t = \mathrm{AGENT}(I, S_t, F_{t-1}, H_{t-1}),
\end{equation}
where $t$ denotes the iteration, $a_t$ is the selected next action, $S_t$ is the current 3D scene, $F_{t-1}$ denotes previous feedback, and $H_{t-1}$ is the accumulated history of previous actions $\{a_1, \cdots,a_{t-1}\}$ and corresponding tool outputs.

For most coding agents, $F_{t-1}$ is a 2D rendering, while $a_t$ typically involves writing Blender edit code.
To enable 3D capability, 
\method extends the agent's action $a_t$ through 3D subagents and enhances its feedback $F_{t-1}$ through an evolving advisor, illustrated in the following subsections.

\subsection{3D Subagent}

\textbf{Task-Specialized Subagents.} First, \method introduces 3D subagents to enhance agents' 3D capability.
While specialized 3D tools can reduce perceptual hallucination, directly exposing them to the main agent introduces substantial orchestration overhead and reduces efficiency.
In contrast, \method extends $a_t$ into a compact interface of five tools:
\begin{itemize}
    \item \textit{execute\_code}(): Modifies the Blender scene through code, such as adding lights,
    or creating simple objects. 
    
    \item \textit{call\_perception}(): Invokes a perception subagent to estimate objects, camera parameters, and scene layouts.
    
    \item \textit{call\_creator}(): Invokes a generation subagent to produce 3D meshes.
    
    \item \textit{call\_verifier}(): Invokes a verification subagent to assess visual, semantic, spatial, and physical consistency.

    \item \textit{finish}(): Terminates and submits the final 3D scene.
\end{itemize}
Each subagent handles a specific category of 3D tasks.
For specialized 3D tasks, the main agent delegates high-level requests (e.g., ``reconstruct the chair in the reference image'' or ``estimate the scene layout'') to the corresponding subagents, which autonomously organize 3D pipelines and report reviewed evidence.
This frees the main agent from low-level 3D tool coordination, allowing it to focus on high-level reconstruction planning.

\textbf{Tool Bricks and Brick Chains.} Furthermore, to enable subagents' flexible 3D tool orchestration, we abstract separate 3D tools into standardized tool bricks and automatically executable brick chains.
3D modules with similar functions (e.g., Grounding DINO \cite{groundingdino} and YOLO-World \cite{yolo-world} for object detection) are grouped into a unified tool brick (e.g., \boxed{\text{get\_bbox}}) with interchangeable providers.
Each subagent has access to a task-specific set of tool bricks, with description cards specifying their providers, prerequisites, and outputs. 
Given a task, the subagent selects appropriate bricks, determines their providers, and assembles a complete brick chain.
The harness then automatically executes the chain, handling input/output processing, intermediate data alignment, and result transfer without further agent intervention.

For example, when a perception subagent needs to estimate object depths as evidence for layout estimation, it can assemble:
$\boxed{\text{get\_bbox}}
\rightarrow \boxed{\text{get\_mask}}
\rightarrow \boxed{\text{get\_depth}}$.
The harness will automatically detect object bounding boxes, segment them, and estimate their depths using the resulting masks.
The subagent then reviews the results and either reports the collected evidence to the main agent, or adjusts the brick chain and retries if the brick chain fails.
In this way, subagents improve efficiency
while still maintaining control over 3D tool orchestration.
We provide further implementation details of brick coordination in the appendix.

Importantly, although the main agent does not directly manage 3D tools, it retains high-level control over subagents and can explicitly request changes to specific tool bricks or providers when needed.
Moreover, \method's verifier also operates as a 3D subagent.
For example, it can combine $\boxed{\text{check\_collision}}$ for interpenetration detection, $\boxed{\text{check\_semantic}}$ for spatial relationship verification, and 3D perception bricks to check geometric consistency.
It then reports reconstruction issues to the main agent, providing richer geometric, semantic, and physical feedback.

\subsection{Evolving Advisor}

Next, we introduce another key component of \method, the \textbf{evolving advisor}.
As the 3D verifier subagent reports numerous additional issues (e.g., hundreds of object collisions and dozens of visual discrepancies), the main agent can easily become overwhelmed, struggling to decide which issues to prioritize and how to fix them.
To address this, the evolving advisor keeps an \textbf{experience bank} to summarize experience and offer more effective guidance.

\textbf{Repair History Maintenance.} First, the evolving advisor maintains and evaluates repair histories.
During reconstruction, the main agent may attempt multiple repairs $r_1,\ldots,r_n$ for the same issue $p$ across iterations. 
At each verification, the evolving advisor compares the current and previous verified scenes, evaluates each repair's effectiveness $o_i$ towards issue $p$, and accumulates a history record in the experience bank:
   $(p, [(r_1,o_1), (r_2,o_2),\cdots,(r_n,o_n) ])$,
while $o_i$ is positive for an effective repair, zero for no effect, and negative for degradation.

\begin{figure}
    \centering
    \includegraphics[width=\linewidth]{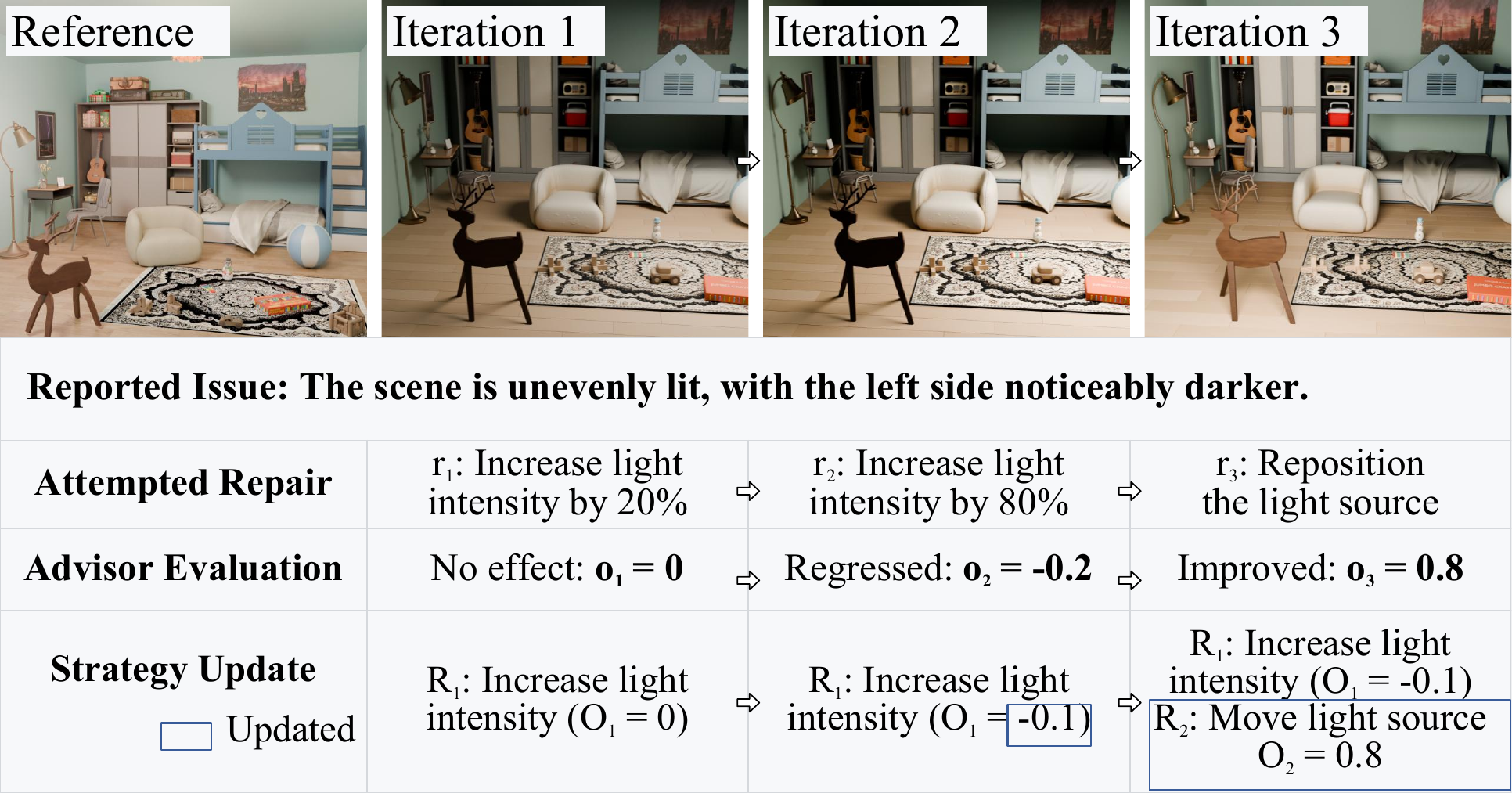}
    \caption{Illustration of experience abstraction. The Evolving Advisor evaluates repair outcomes and summarizes them into reusable strategies with updated utilities.}
    \label{fig:advisor_example}
\end{figure}

\textbf{Repair Strategy Extraction.}  The advisor further abstracts the repair records into general issue types and reusable strategies.
It first clusters similar issues $p$ into types $P$ using text-embedding distances.
Within each issue type, it then pools the corresponding repairs $r$ and clusters them into $N$ different strategy types $R_1,\cdots,R_N$.
The advisor reviews and refines these clusters, then computes each strategy's utility as the average outcome of its associated repairs:
$O_j = \frac{1}{n_j}\sum_{\ell=1}^{n_j}o_{j,\ell}$,
where $n_j$ is the number of attempts assigned to strategy $R_j$.
As illustrated in \cref{fig:advisor_example}, this process transforms individual repair attempts into reusable strategies with learned utilities.

\begin{figure*}[t]
\centering
\begingroup
\setlength{\tabcolsep}{0pt}
\renewcommand{\arraystretch}{0}

\begin{tabular}{
    @{}c
    @{\hspace{0.005\textwidth}}c
    @{\hspace{0.005\textwidth}}c
    @{\hspace{0.005\textwidth}}c
    @{\hspace{0.005\textwidth}}c@{}
}
{\small\strut Reference}
& {\small\strut \method}
& {\small\strut Astra}
& {\small\strut VIGA}
& {\small\strut Harmony}
\\[2pt]

\includegraphics[width=0.196\textwidth]{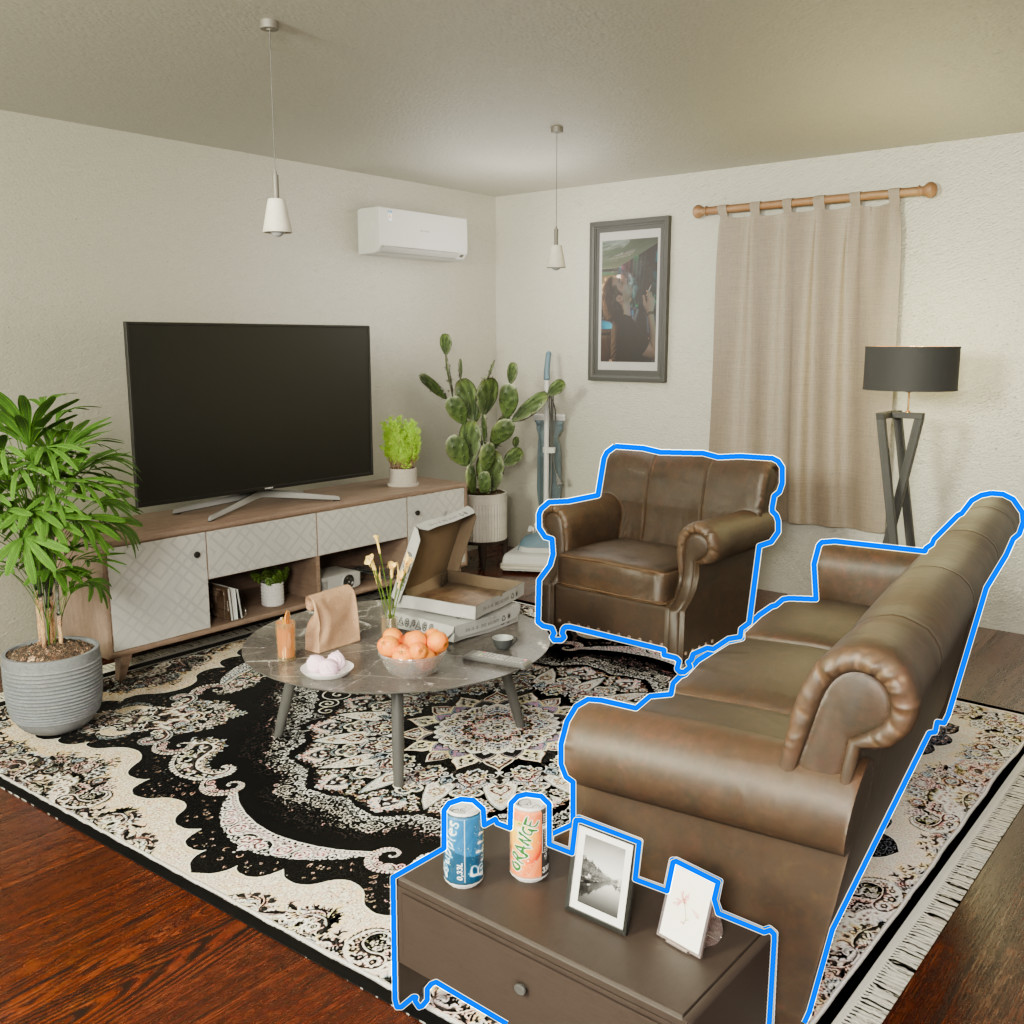} &
\includegraphics[width=0.196\textwidth]{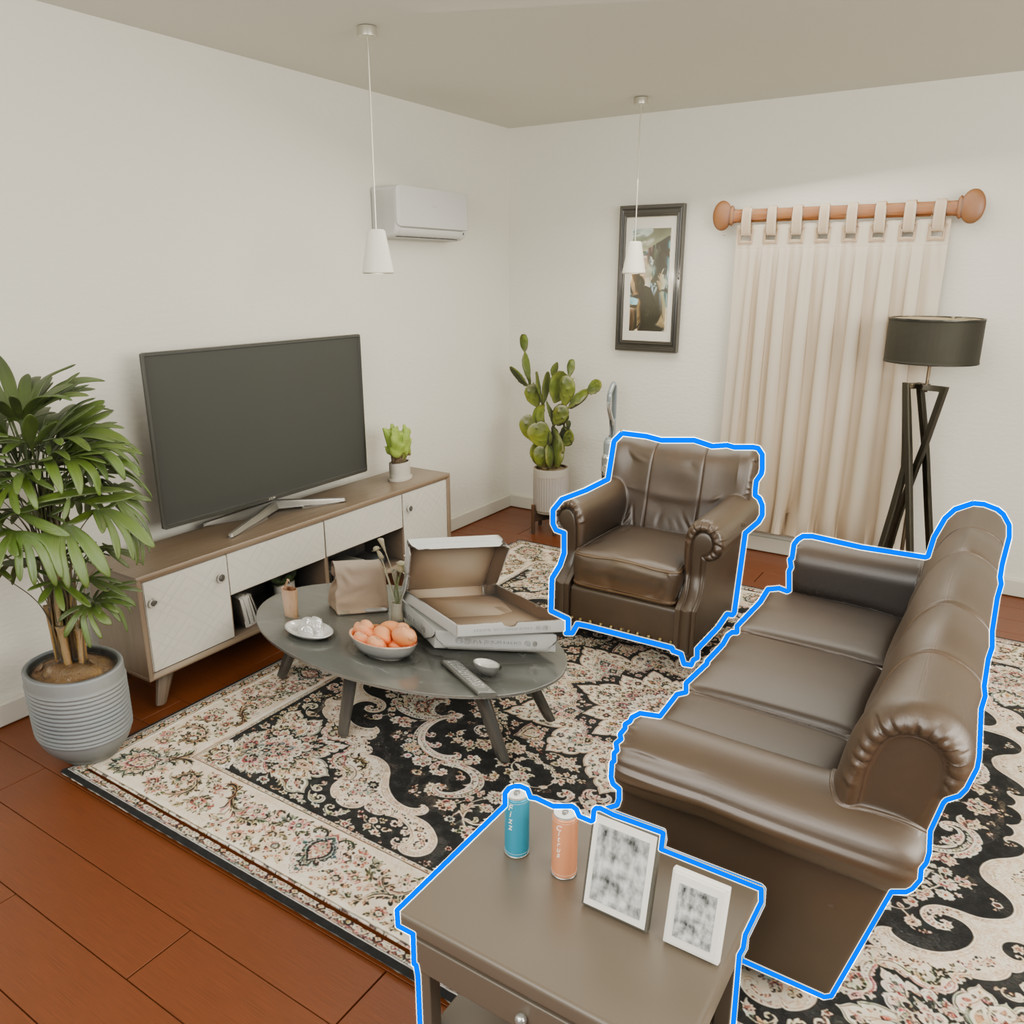} &
\includegraphics[width=0.196\textwidth]{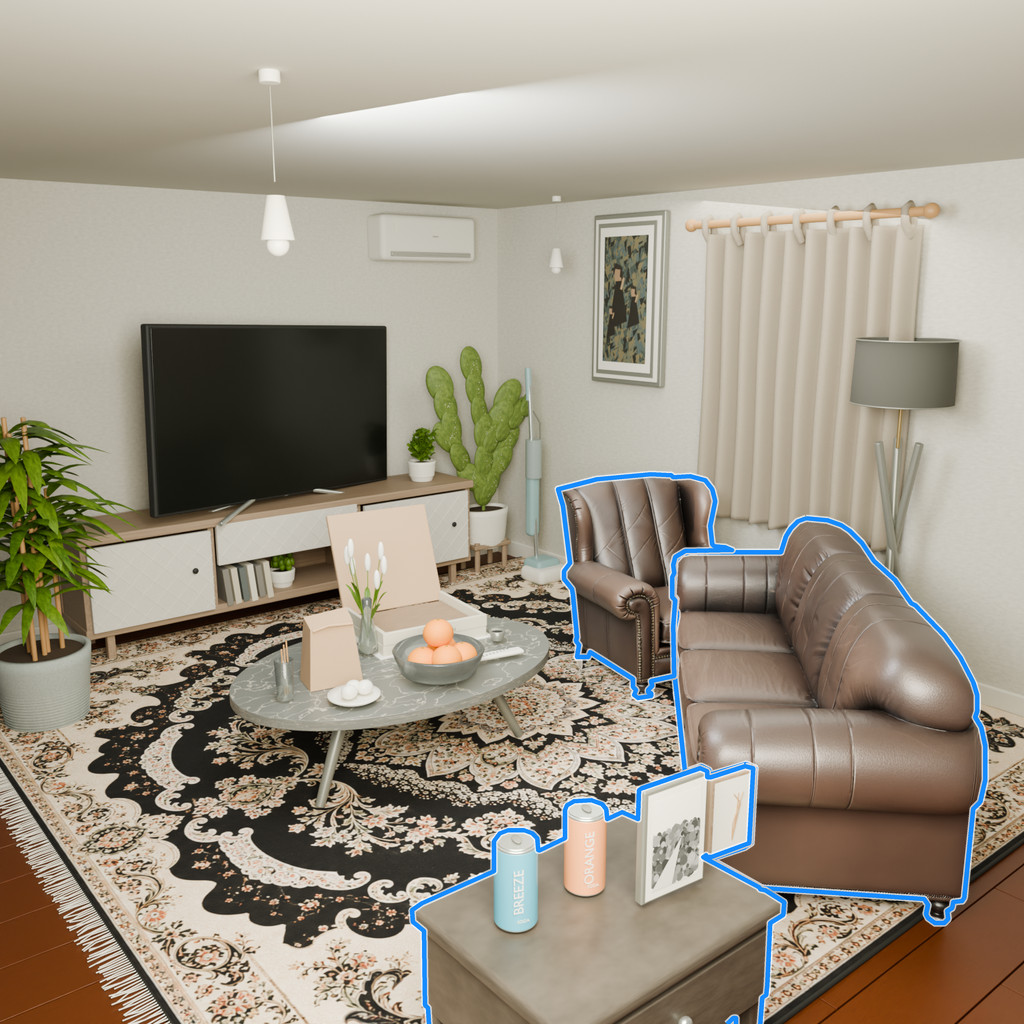} &
\includegraphics[width=0.196\textwidth]{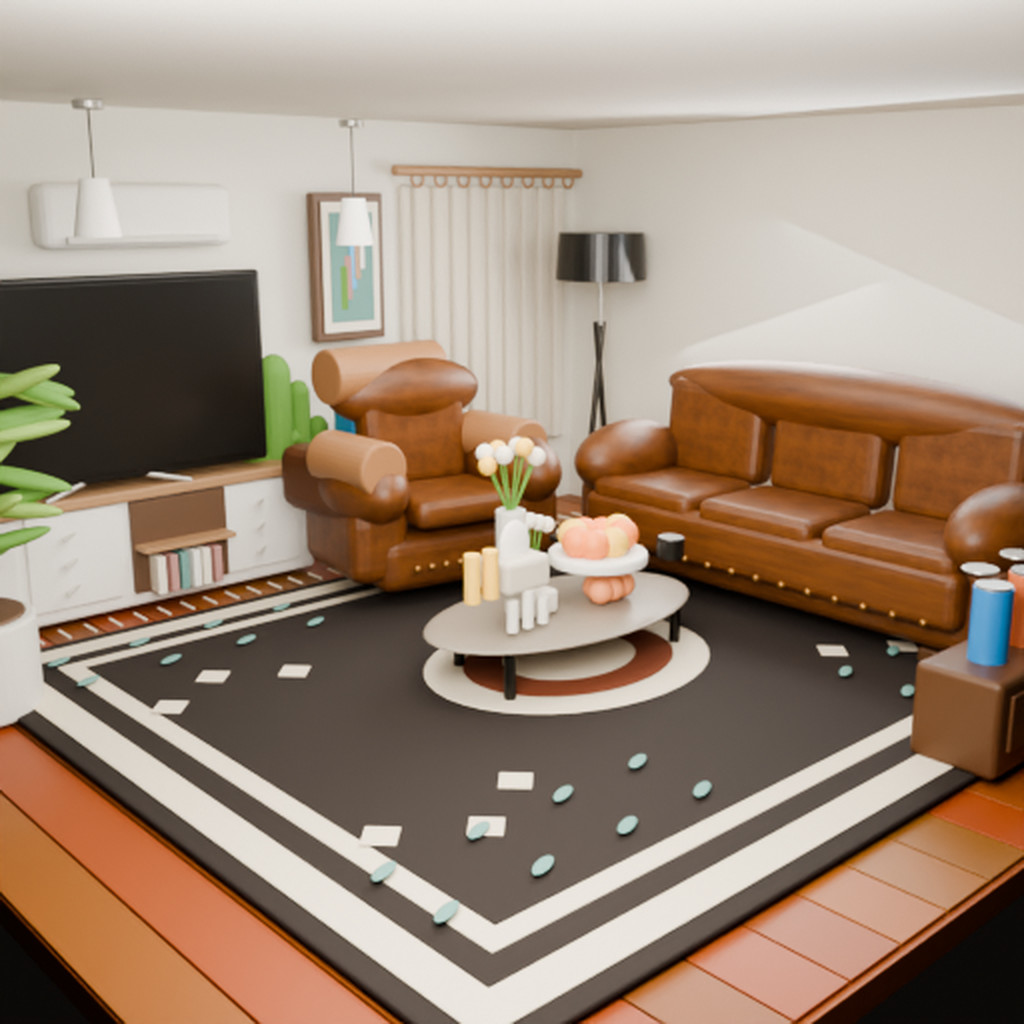} &
\includegraphics[width=0.196\textwidth]{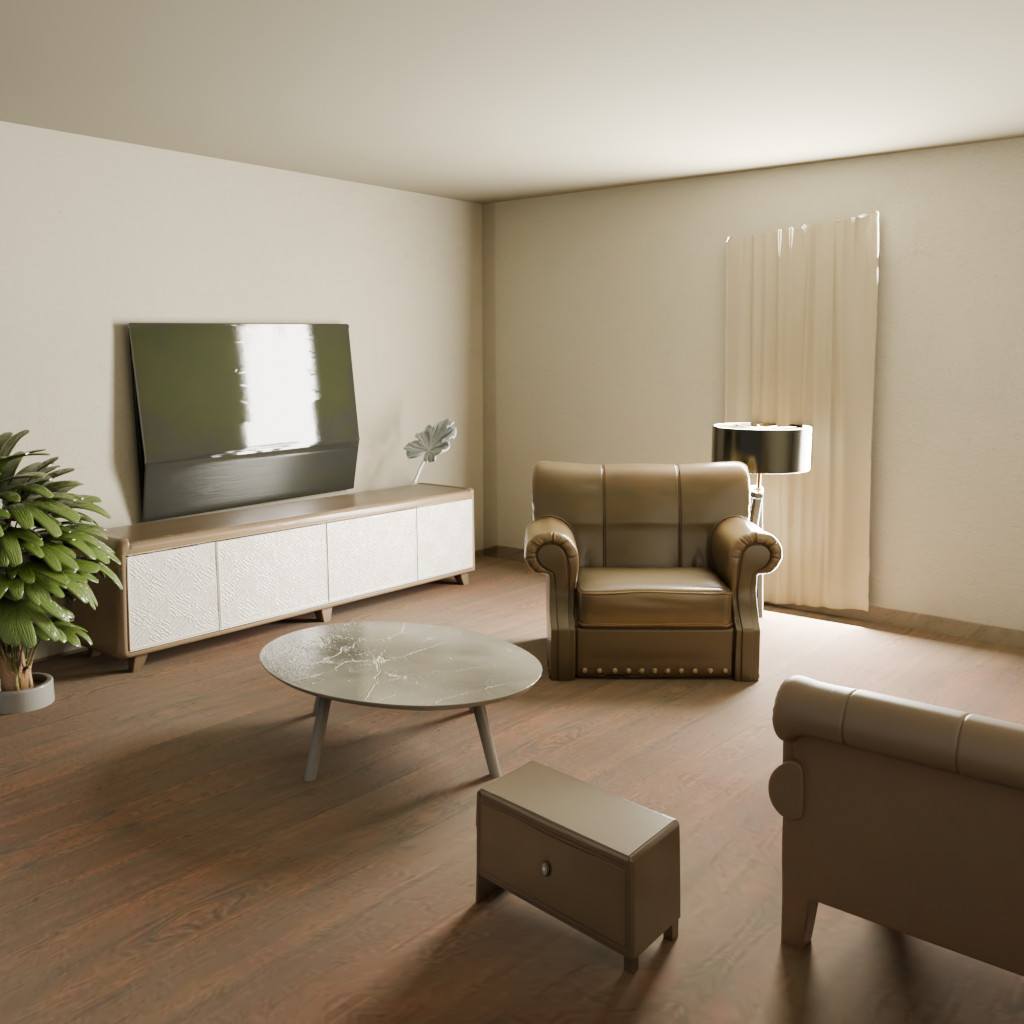}
\\[1pt]

\includegraphics[width=0.196\textwidth]{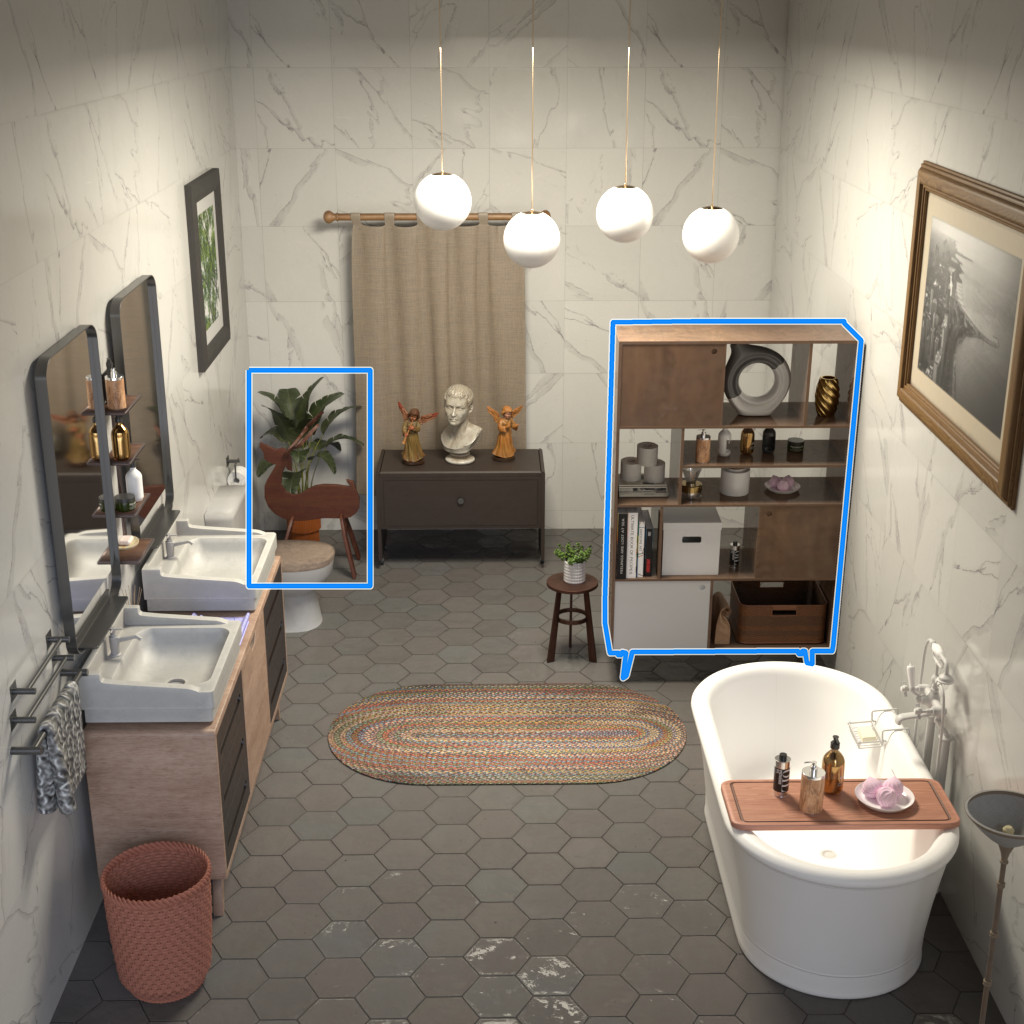} &
\includegraphics[width=0.196\textwidth]{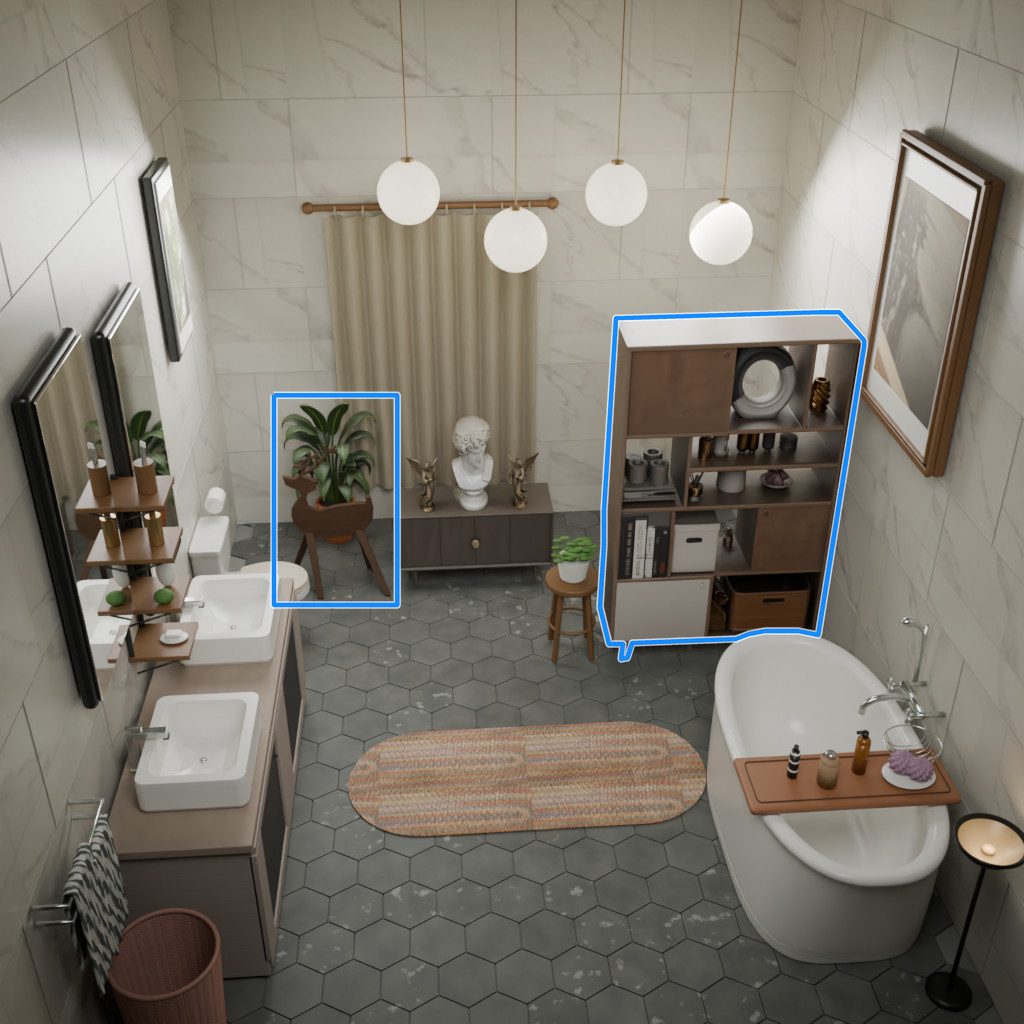} &
\includegraphics[width=0.196\textwidth]{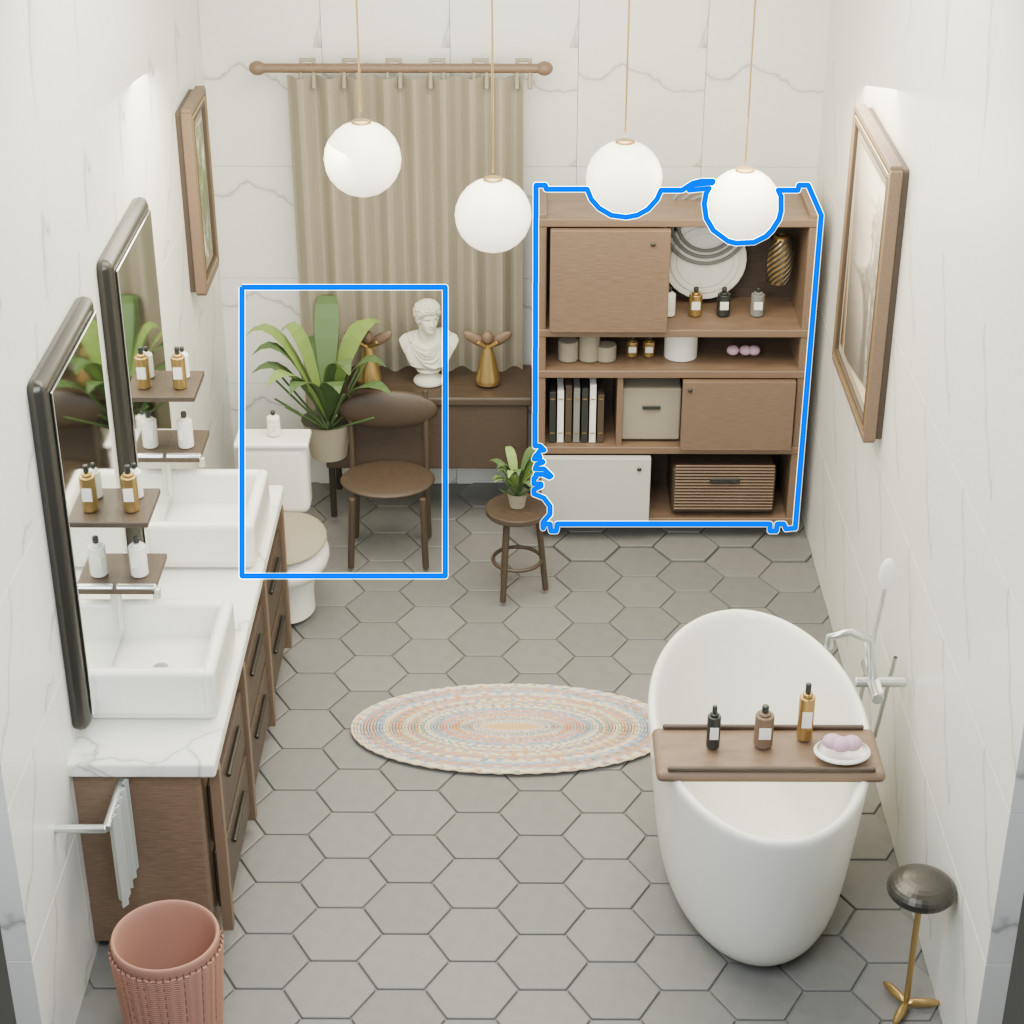} &
\includegraphics[width=0.196\textwidth]{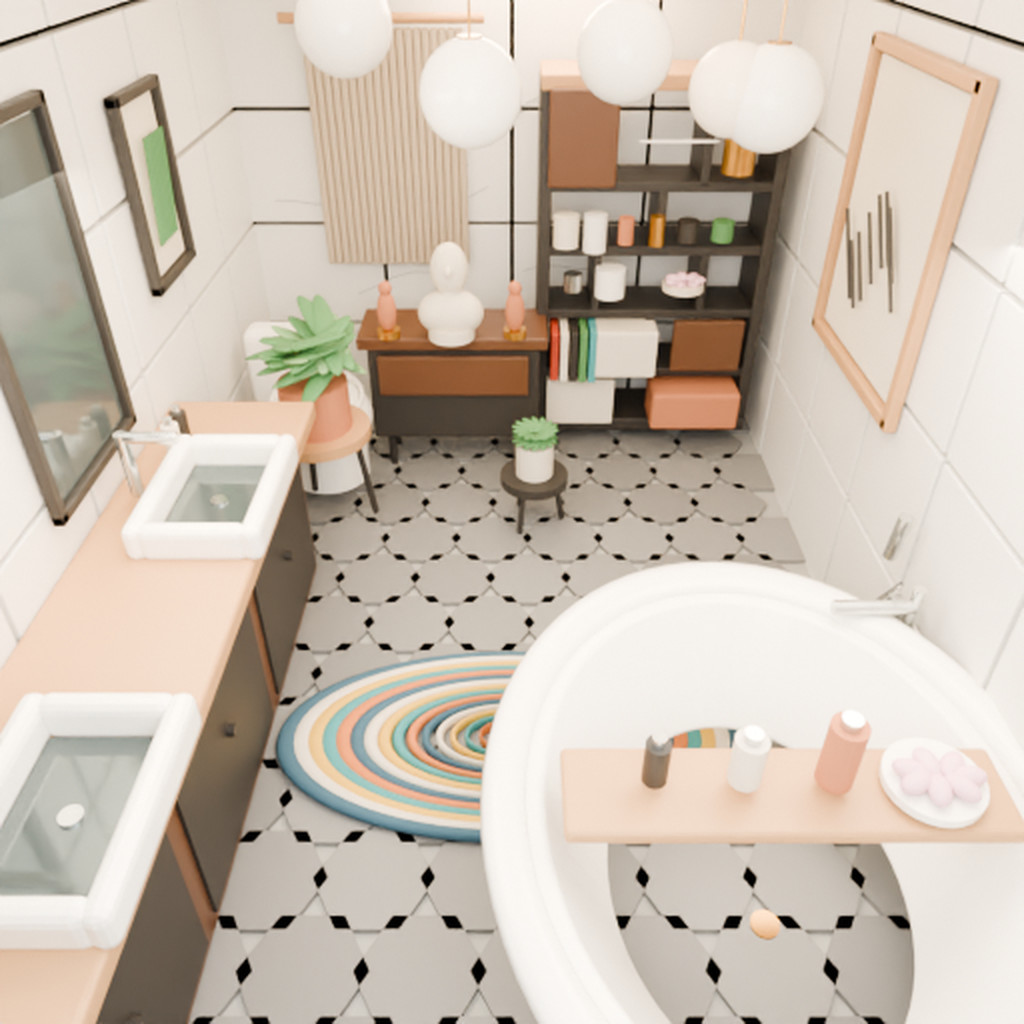} &
\includegraphics[width=0.196\textwidth]{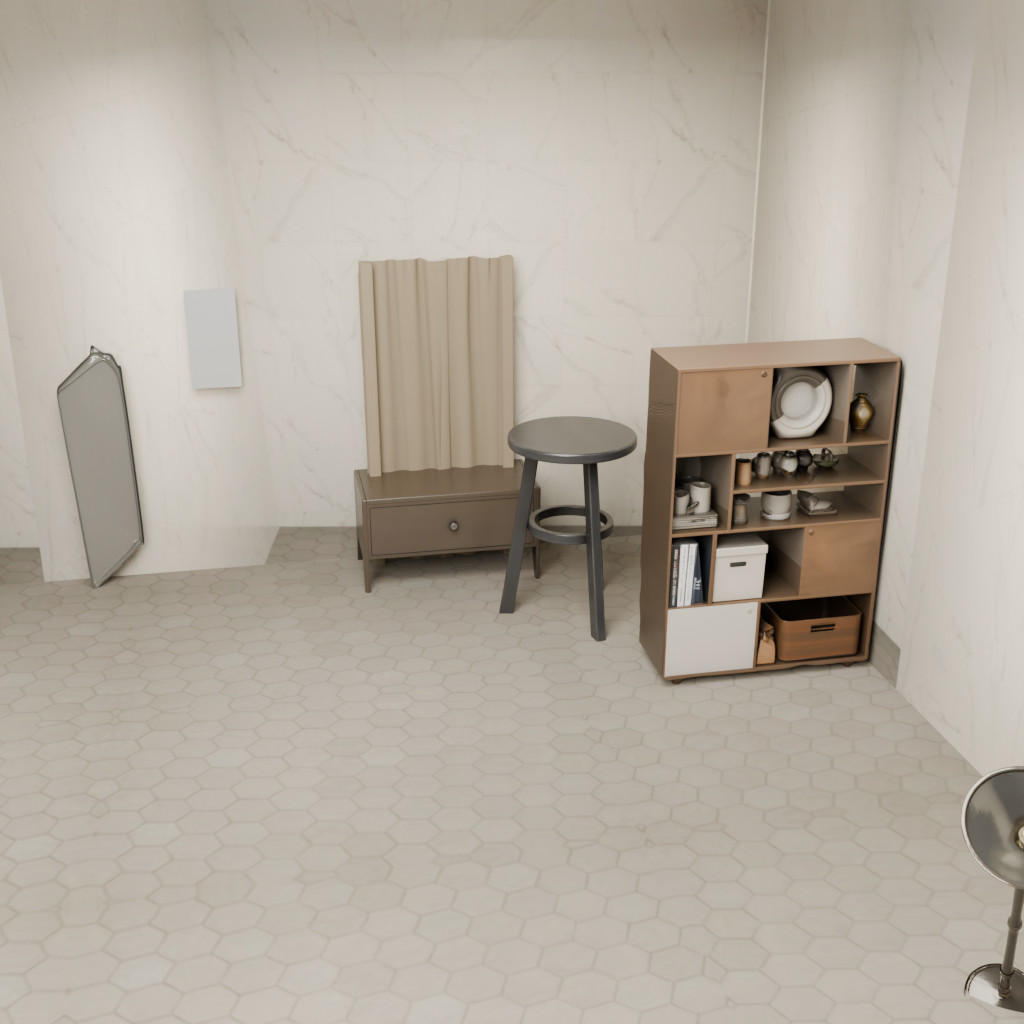}
\\[1pt]

\includegraphics[width=0.196\textwidth]{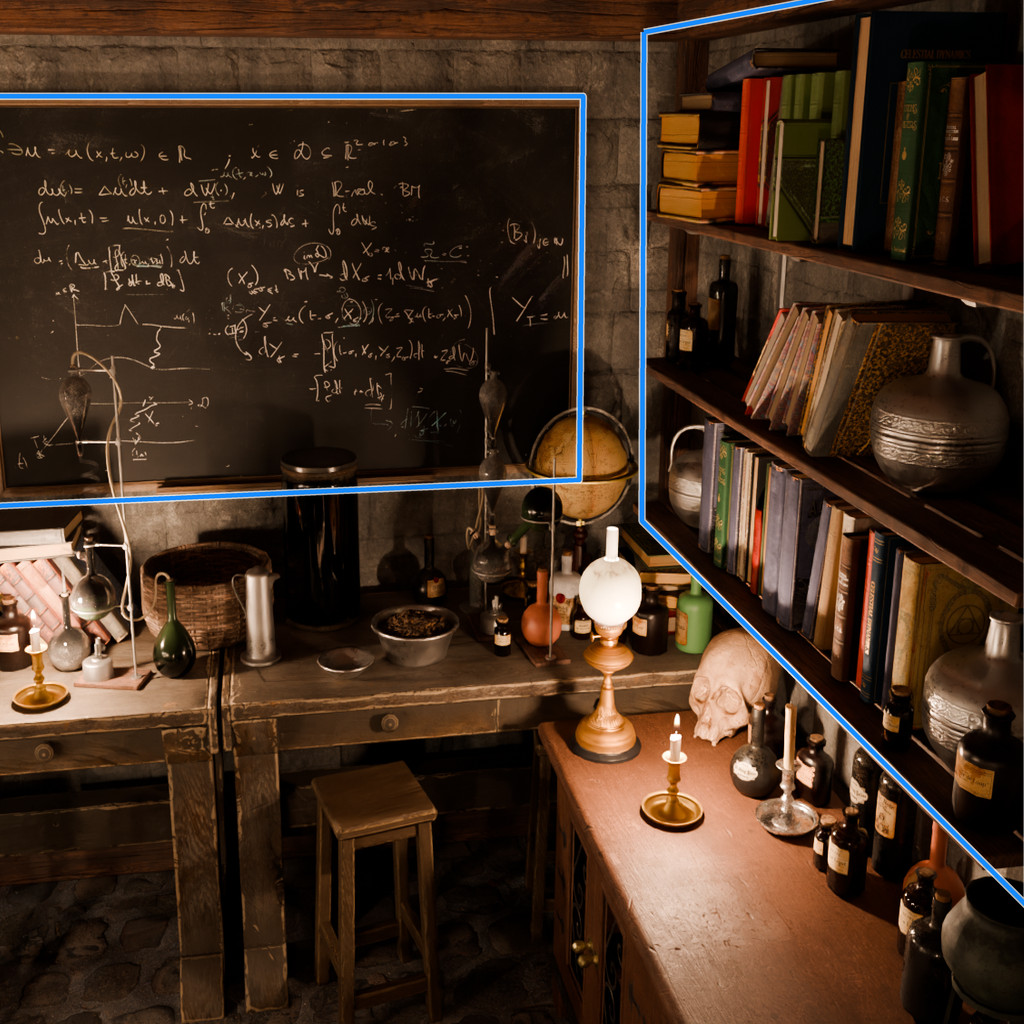} &
\includegraphics[width=0.196\textwidth]{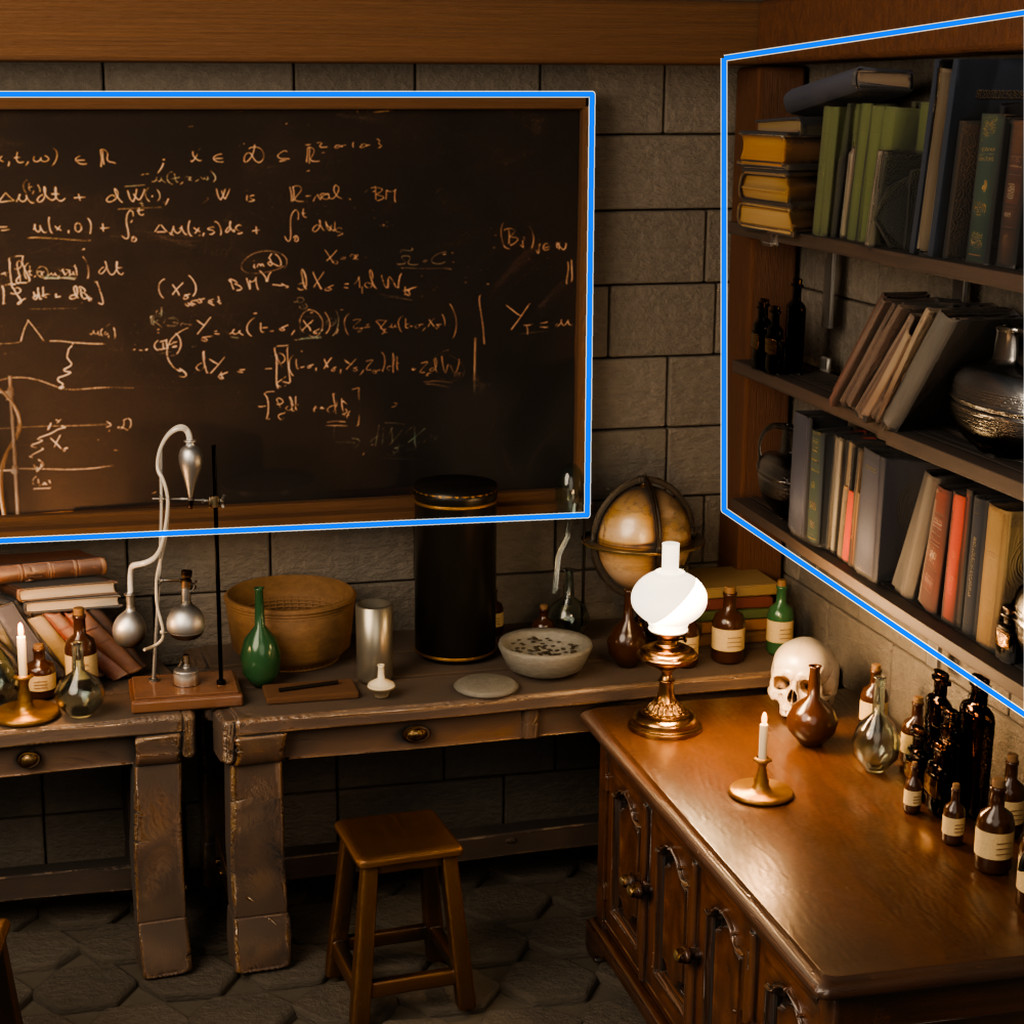} &
\includegraphics[width=0.196\textwidth]{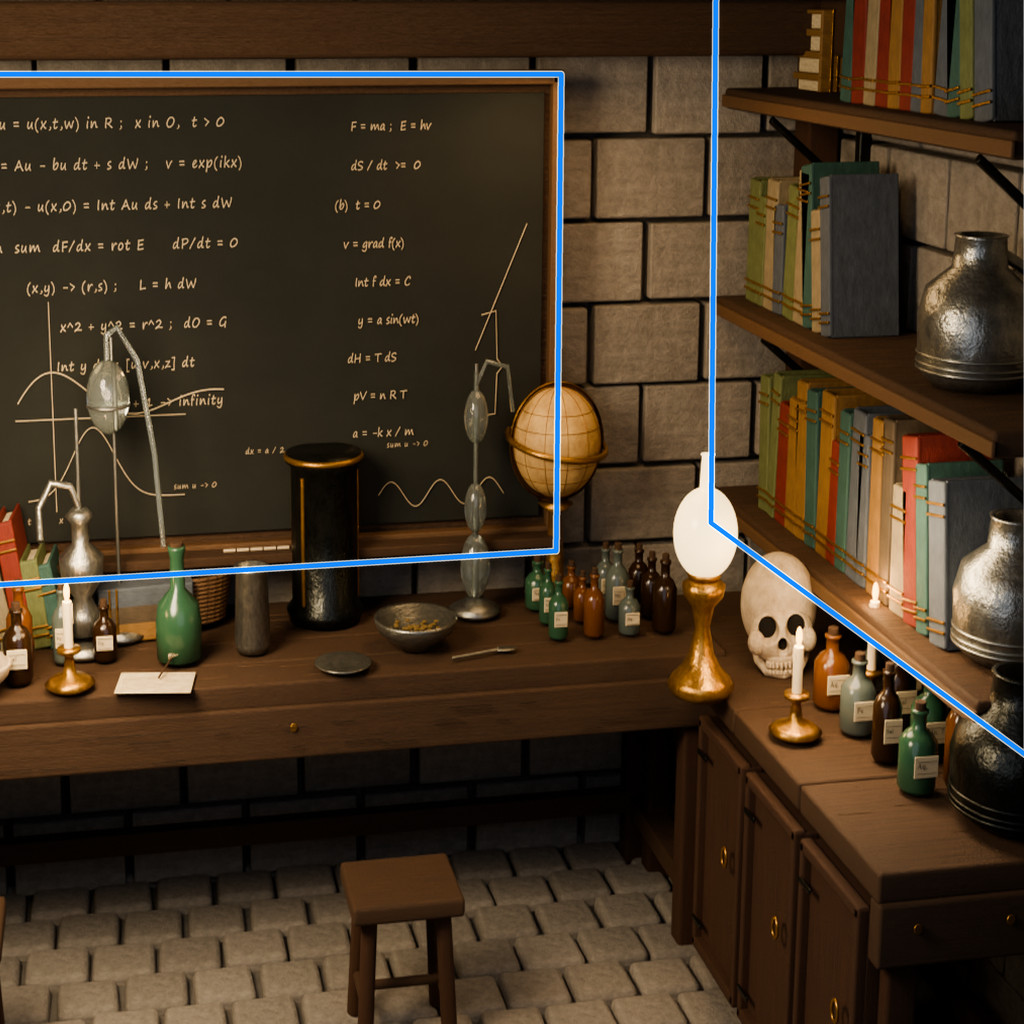} &
\includegraphics[width=0.196\textwidth]{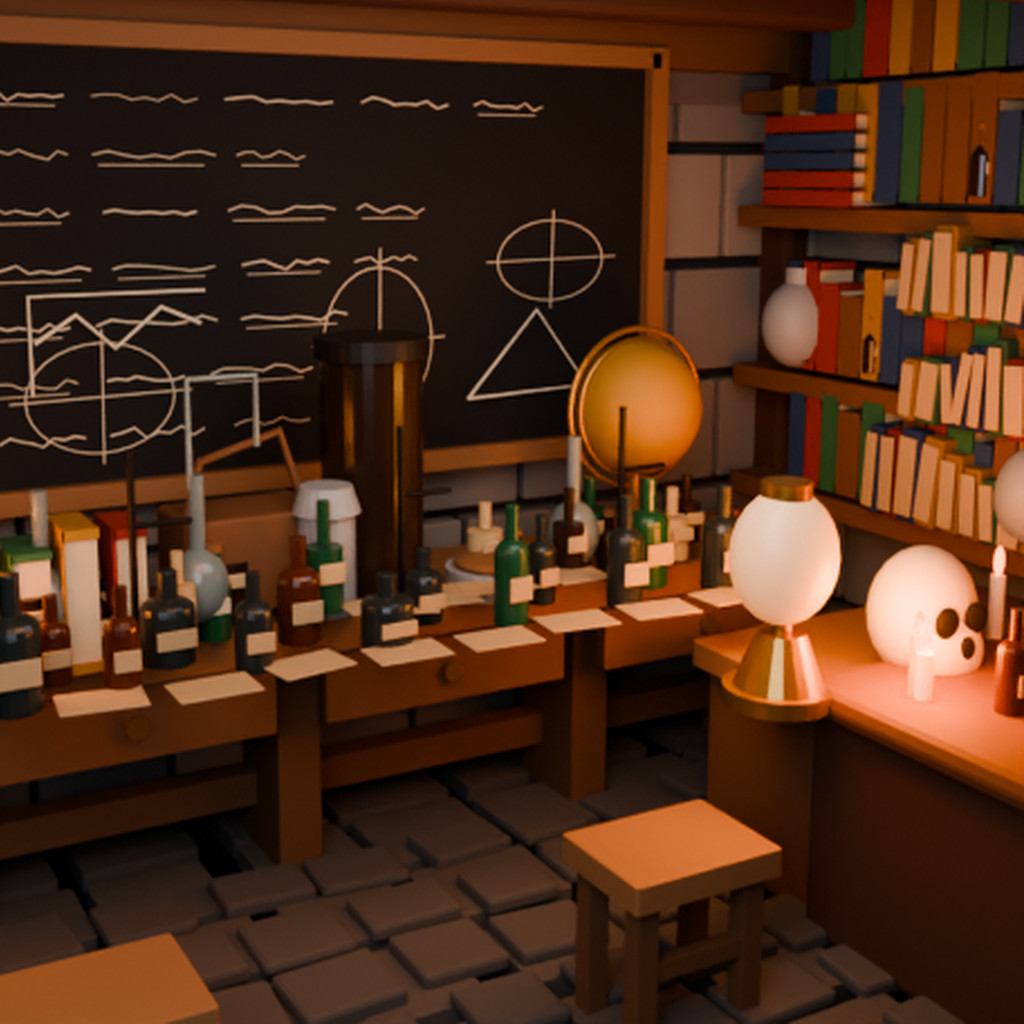} &
\includegraphics[width=0.196\textwidth]{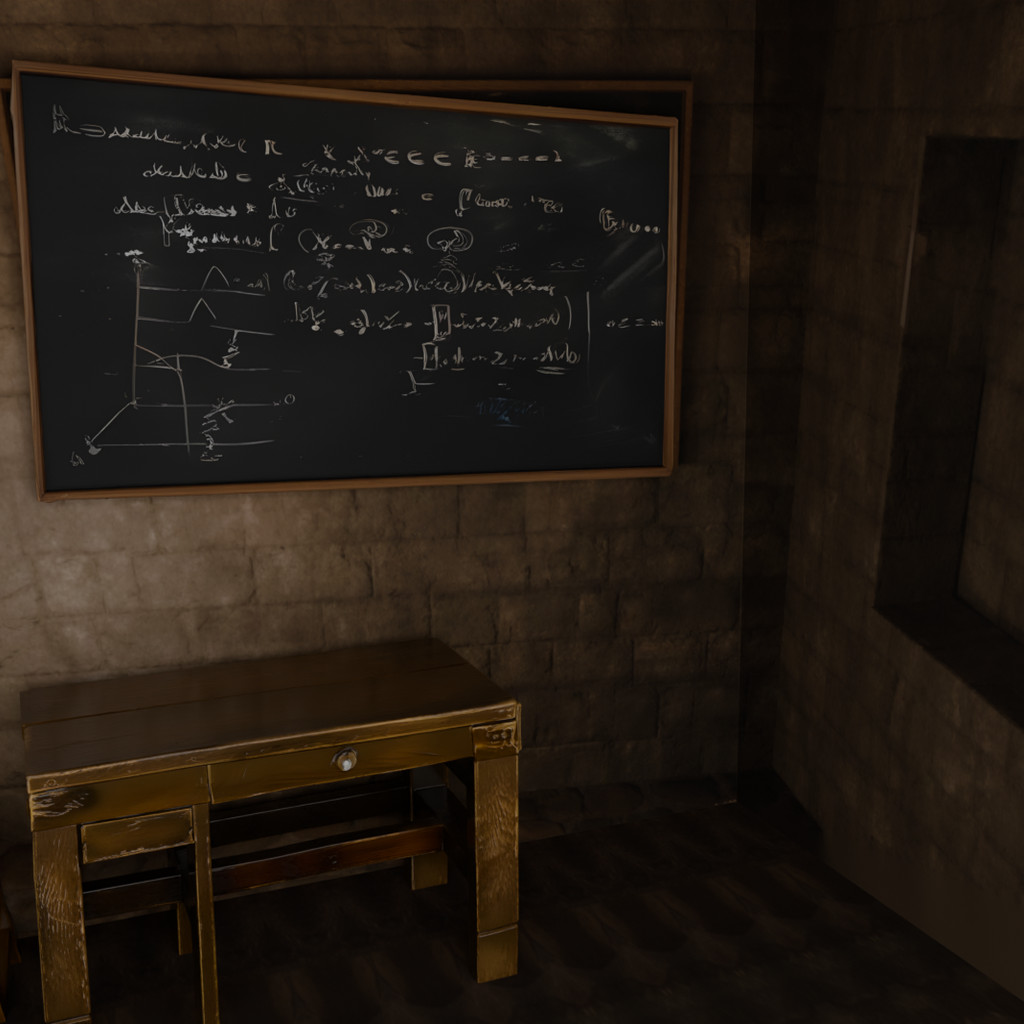}
\\[1pt]

\includegraphics[width=0.196\textwidth]{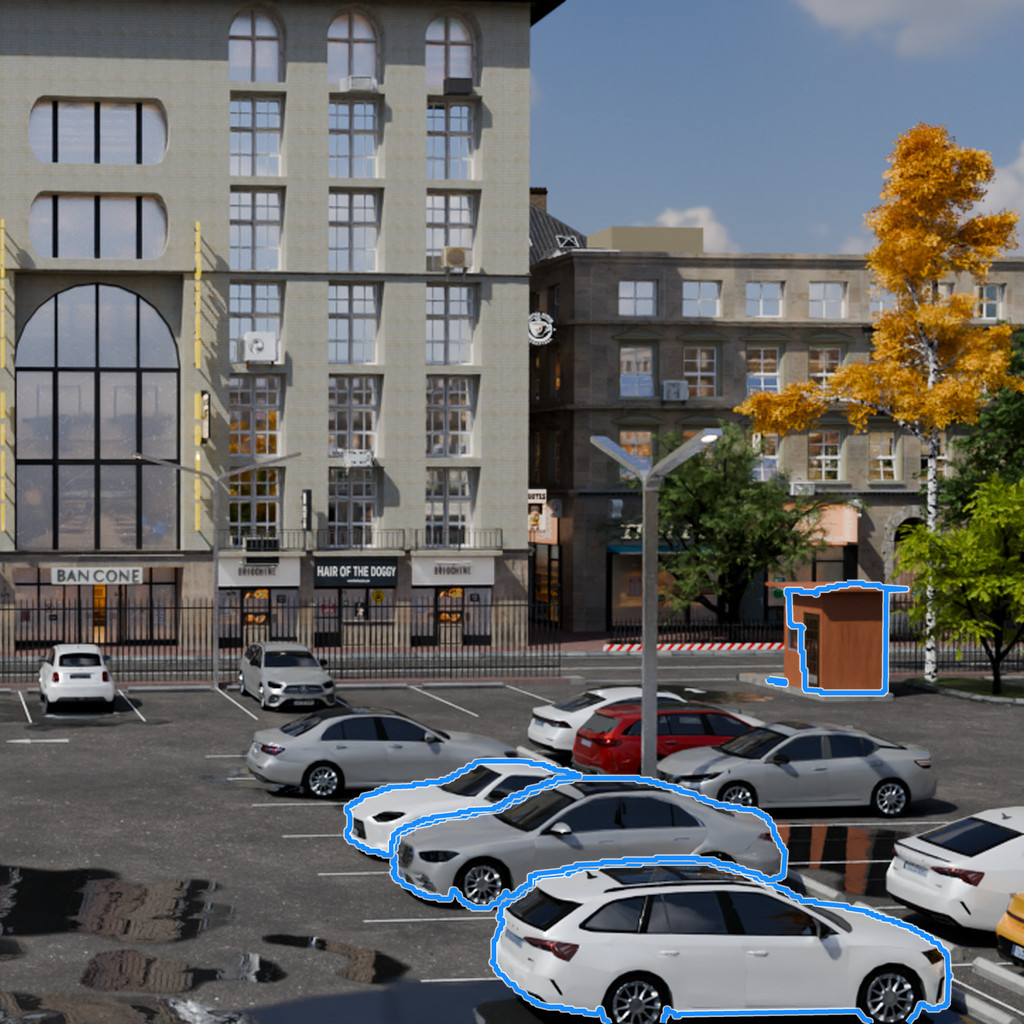} &
\includegraphics[width=0.196\textwidth]{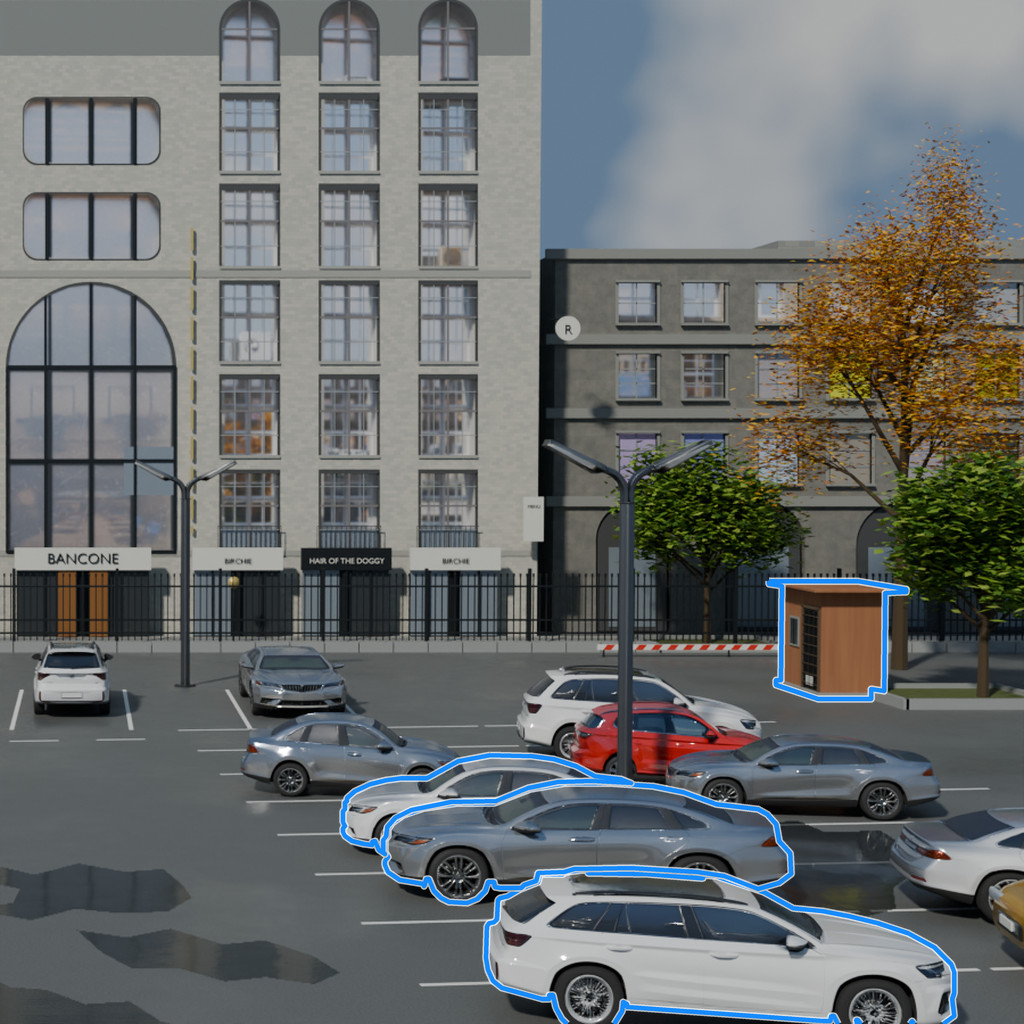} &
\includegraphics[width=0.196\textwidth]{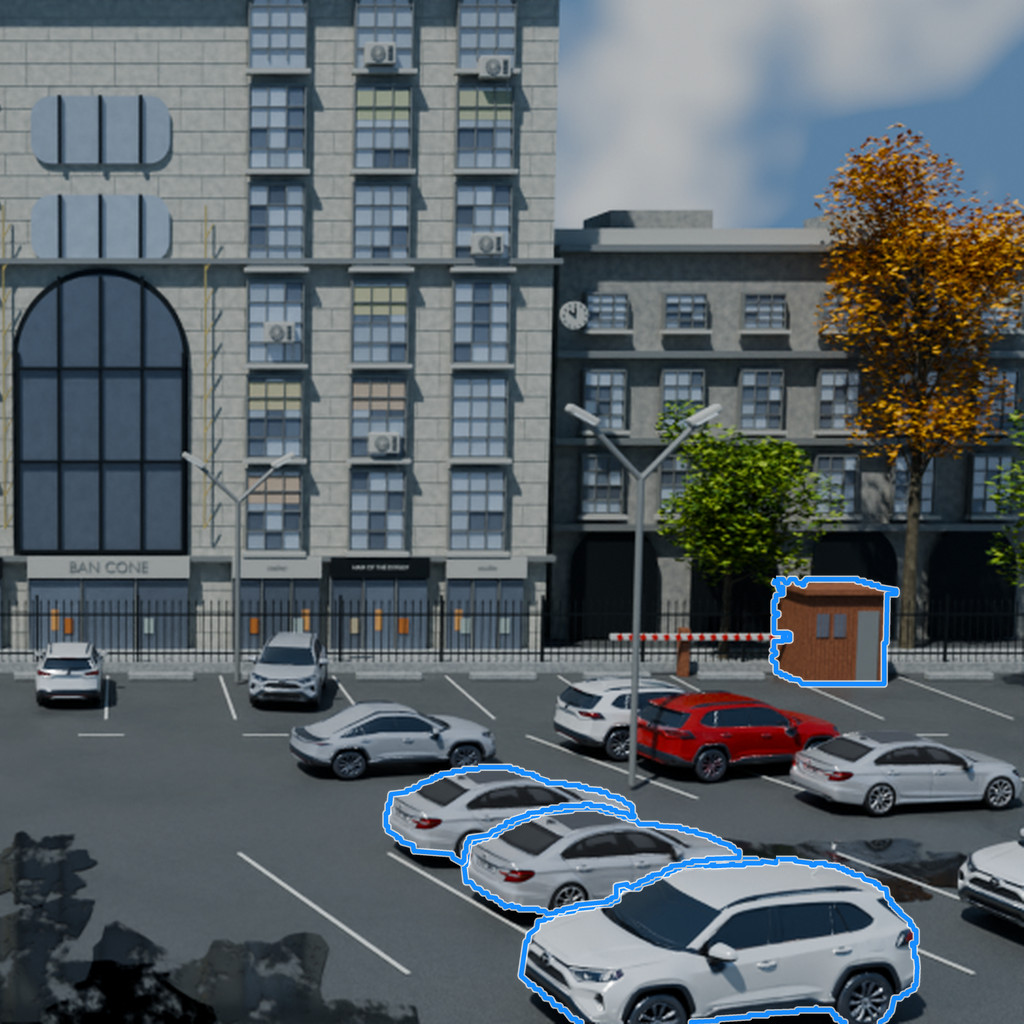} &
\includegraphics[width=0.196\textwidth]{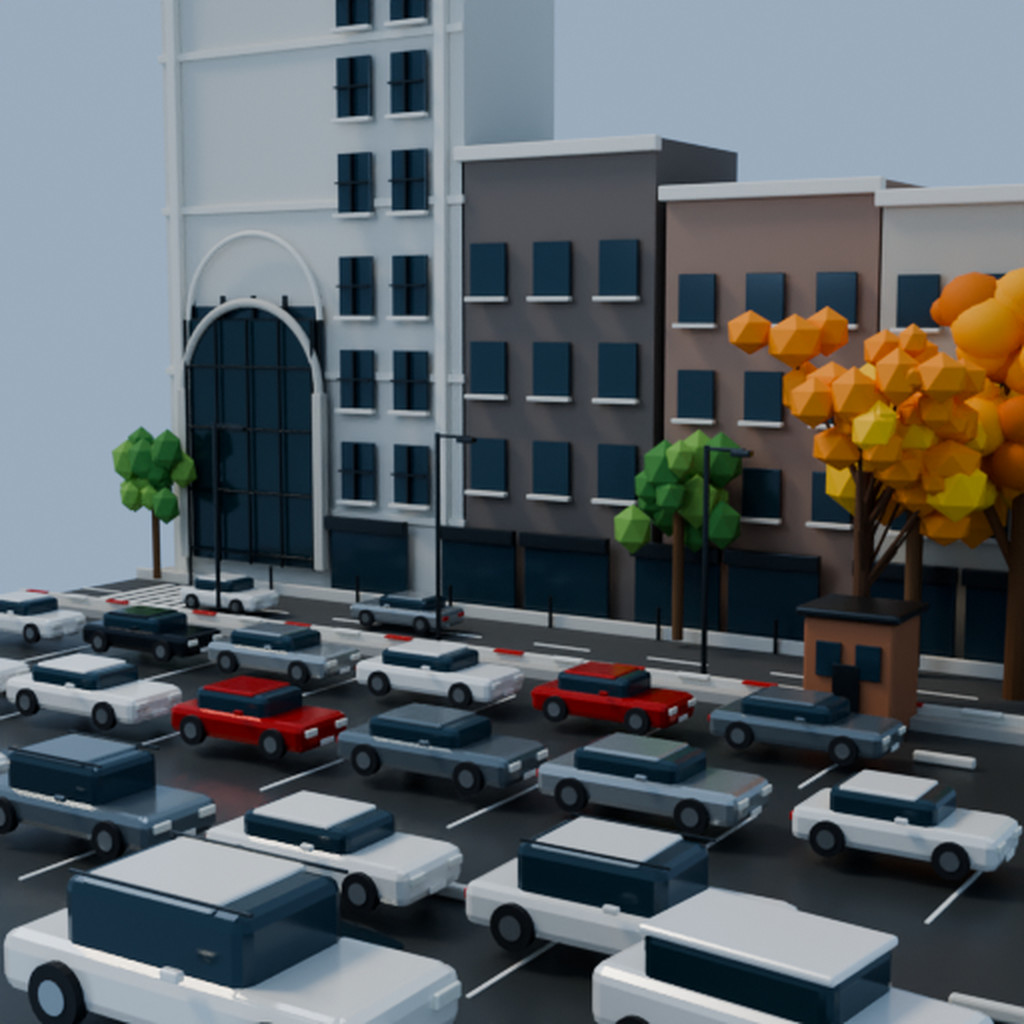} &
\includegraphics[width=0.196\textwidth]{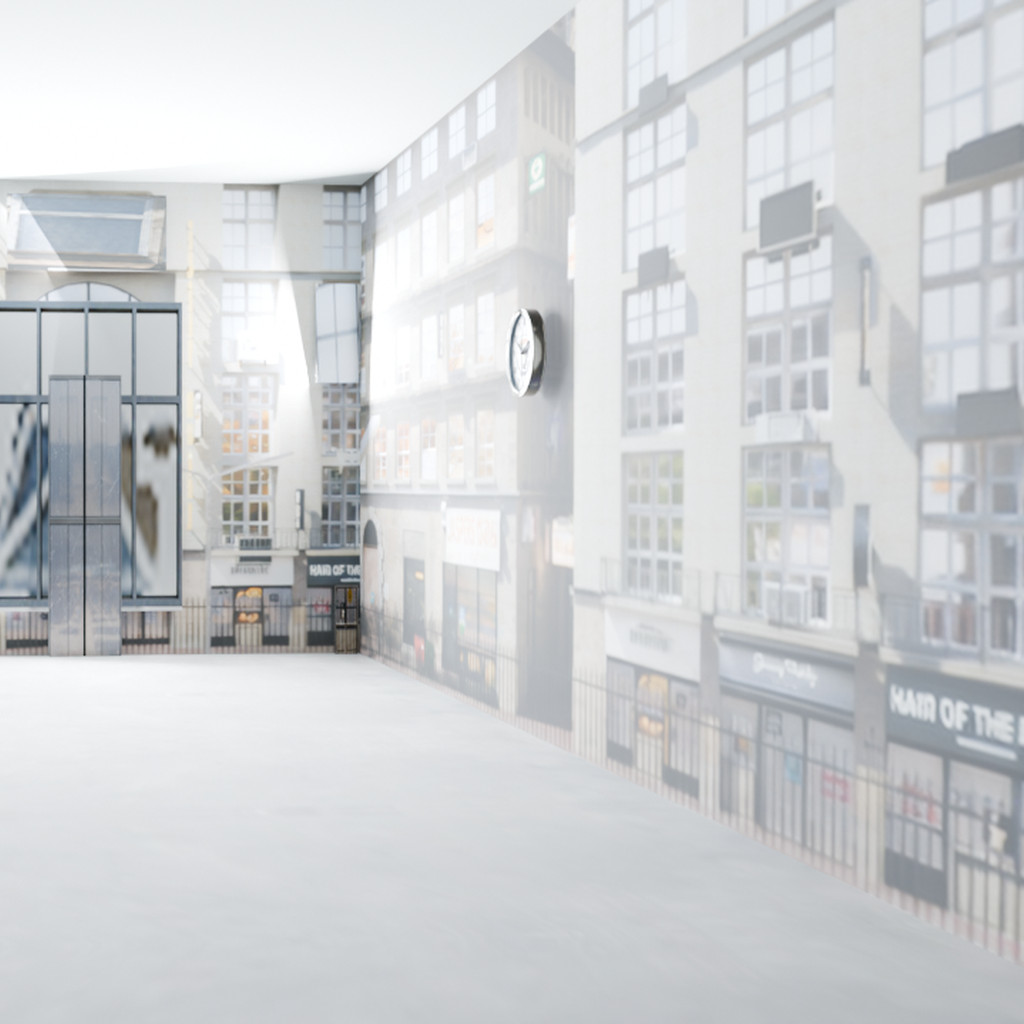}
\\[1pt]

\end{tabular}
\endgroup

\caption{
Qualitative comparison with reconstruction baselines.
Columns show the reference, \method, Astra, VIGA, and Harmony.
Blue outlines highlight reconstruction differences or errors in Astra that are corrected by \method.
}
\label{fig:main_compare}
\end{figure*}

\textbf{Issue and Strategy Recommendation.}
Based on past experience, the evolving advisor guides two key decisions: which issues to prioritize and which repair strategies to apply.
First, when the verifier reports a new set of issues $\mathcal{P}_t=\{p_1,\cdots,p_m\}$, 
the advisor will consult the experience bank and track the number of previous repair attempts for each issue, denoted as $t_1,\cdots,t_m$. 
It then prioritizes issues to report to the main agent by selecting a subset:
\begin{equation}
\label{equ:question recon}
    \mathcal{P}_t^* =
    \operatorname{TopK}_{p_i \in \mathcal{P}_t}
    \max\left(0, s_i - \alpha t_i\right),
\end{equation}
where $s_i$ denotes issue $p_i$'s severity, which is assessed by
the verifier, while $\alpha>0$ is a penalty coefficient. 
\cref{equ:question recon} recommends severe issues while gradually deprioritizing repeated repairs, reducing ineffective refinement loops.
Moreover, for each issue belonging to type $P$, the advisor samples repair strategies based on past utilities:
\begin{equation}
\label{equ:stratefy recon}
    \Pr(R_j \mid P) =
    \frac{\exp(O_j/\tau)}
    {\sum_k \exp(O_k/\tau)}.
\end{equation}
where $\tau>0$ is a temperature parameter. Here, $k$ ranges over all historical strategies corresponding to issue type $P$.
Additionally, to encourage new strategy exploration, we include an exploration option \(R_{\mathrm{alt}}\) with fixed utility \(O_{\mathrm{alt}}=0\), which prompts the advisor to propose a new strategy when sampled. 
\cref{equ:stratefy recon} favors historically effective strategies over repeatedly ineffective attempts.
Together, these mechanisms turn accumulated experience into actionable guidance for subsequent reconstruction.

\section{Experiment}
\label{sec:experiments}

\begin{table*}[t]
\centering
\caption{
Quantitative comparison with reconstruction baselines on \method-Bench.
Best and second-best results are marked in bold and underlined, respectively.
}
\label{tab:main_compare}

\begingroup
\footnotesize
\setlength{\tabcolsep}{2pt}
\setlength{\maresMetricWidth}{
    \dimexpr(\textwidth-16\tabcolsep)/9\relax
}
\renewcommand{\arraystretch}{1.15}

\begin{tabular}{
    @{}*{9}{>{\centering\arraybackslash}p{\maresMetricWidth}}@{}
}
\toprule
Method
& \shortstack{Asset\\ F@2\%  (\%) $\uparrow$}
& \shortstack{Asset\\ LPIPS $\downarrow$}
& \shortstack{Position\\ Error (\%) $\downarrow$}
& \shortstack{Orientation\\ Error ($^{\circ}$) $\downarrow$}
& \shortstack{Camera\\ Error ($^{\circ}$)$\downarrow$}
& \shortstack{Image\\ LPIPS $\downarrow$}
& \shortstack{Collision\\ Rate (\%) $\downarrow$}
& \shortstack{Floating\\ Rate (\%) $\downarrow$} \\
\midrule

GPT-6-Astra
& \underline{77.59}
& \underline{0.40}
& \underline{9.22}
& \underline{18.29}
& \underline{9.37}
& \underline{0.48}
& 20.74
& 12.75 \\

VIGA
& 65.82
& 0.47
& 16.08
& 25.31
& 15.56
& 0.66
& 32.07
& 34.90 \\

Harmony
& 28.14
& 0.77
& 19.69
& 42.77
& 13.47
& 0.81
& \underline{14.71}
& \textbf{2.17} \\

\midrule
\method
& \textbf{86.28}
& \textbf{0.29}
& \textbf{7.77}
& \textbf{10.70}
& \textbf{6.34}
& \textbf{0.45}
& \textbf{5.92}
& \underline{6.76} \\

\bottomrule
\end{tabular}
\endgroup
\end{table*}

\begin{table*}[t]
\centering
\caption{
Quantitative comparison across foundation models and coding harnesses on \method-Bench.
Each pair uses the same foundation model, with better results marked in bold.
}
\label{tab:cross_model}

\begingroup
\footnotesize
\setlength{\tabcolsep}{2pt}
\setlength{\maresBaseWidth}{0.12\textwidth}
\setlength{\maresHarnessWidth}{0.10\textwidth}
\setlength{\maresMetricWidth}{
    \dimexpr(
        \textwidth-\maresBaseWidth-\maresHarnessWidth-18\tabcolsep
    )/8\relax
}
\renewcommand{\arraystretch}{1.15}

\begin{tabular}{
    @{}
    p{\maresBaseWidth}
    p{\maresHarnessWidth}
    *{8}{>{\centering\arraybackslash}p{\maresMetricWidth}}
    @{}
}
\toprule
Base model
& Harness
& \shortstack{Asset\\ F@2\%  (\%) $\uparrow$}
& \shortstack{Asset\\ LPIPS $\downarrow$}
& \shortstack{Position\\ Error (\%) $\downarrow$}
& \shortstack{Orientation\\ Error ($^{\circ}$) $\downarrow$}
& \shortstack{Camera\\ Error ($^{\circ}$)$\downarrow$}
& \shortstack{Image\\ LPIPS $\downarrow$}
& \shortstack{Collision\\ Rate (\%) $\downarrow$}
& \shortstack{Floating\\ Rate (\%) $\downarrow$} \\
\midrule

\multirow{2}{*}{DeepSeek-V4.1}
& DSH
& 65.24
& 0.41
& 15.74
& 28.32
& 28.07
& 0.57
& 34.83
& 10.83 \\

& \method
& \textbf{76.47}
& \textbf{0.35}
& \textbf{9.93}
& \textbf{19.53}
& \textbf{16.95}
& \textbf{0.56}
& \textbf{32.66}
& \textbf{4.17} \\

\midrule
\multirow{2}{*}{Grok-4.7}
& Cursor
& 69.61
& 0.48
& 11.38
& 25.95
& 24.03
& 0.66
& 28.74
& 14.29 \\

& \method
& \textbf{78.34}
& \textbf{0.35}
& \textbf{10.13}
& \textbf{16.82}
& \textbf{14.34}
& \textbf{0.61}
& \textbf{26.46}
& \textbf{7.12} \\

\midrule
\multirow{2}{*}{GPT-6.1-Sol}
& Codex
& 75.74
& 0.37
& 8.25
& 21.41
& 8.94
& 0.48
& 23.63
& 12.94 \\

& \method
& \textbf{86.28}
& \textbf{0.29}
& \textbf{7.77}
& \textbf{10.70}
& \textbf{6.34}
& \textbf{0.45}
& \textbf{5.92}
& \textbf{6.76} \\

\midrule
\multirow{2}{*}{GPT-6-Astra}
& Codex
& 77.59
& 0.40
& 9.22
& 18.29
& 9.37
& 0.48
& 20.74
& 12.75 \\

& \method
& \textbf{85.66}
& \textbf{0.26}
& \textbf{4.26}
& \textbf{11.11}
& \textbf{6.40}
& \textbf{0.46}
& \textbf{4.53}
& \textbf{4.95} \\

\bottomrule
\end{tabular}
\endgroup
\end{table*}

We conduct experiments to investigate:
(1) Whether \method outperforms existing agentic reconstruction methods and general-purpose coding harnesses.
(2) Whether accumulated experience helps reduce ineffective refinement.
(3) Whether the two core components of \method effectively improve reconstruction quality and efficiency.

\subsection{Baselines}
We first compare \method with three baselines: \textbf{GPT-6 Astra} \cite{openai_gpt6_astra} with the Codex harness, \textbf{VIGA} \cite{viga}, and \textbf{Harmony} \cite{harmony}.
Both VIGA and Harmony are agentic reconstruction methods.
VIGA allows agents to invoke a limited set of 3D tools, while Harmony is a recent state-of-the-art method that integrates a predefined 3D perception pipeline into the agent workflow.
We further evaluate \method against native coding harnesses using the same foundation models, including DeepSeek-V4.1-Flash with DeepSeek Harness (DSH) \cite{deepseek_harness} and Grok 4.7 with Cursor \cite{cursor_agent}, to assess the generality of our harness.
By default, \method uses GPT-6.1-sol as its base model and uses Hunyuan3D \cite{hunyuan3d_mcp} as the creator subagent's provider.
For fair comparison, all baseline coding agents are also equipped with the same Hunyuan3D MCP.

\subsection{Dataset and Evaluation Metrics}
We evaluate all methods on \method-Bench, where each agent is required to reconstruct from a single reference image under the same user instruction.
We let every coding agent run until it terminates on its own, then manually group reconstructed mesh parts into individual assets, match them with their ground-truth counterparts, normalize them into canonical poses, and assess reconstruction quality from four aspects:
(1) \textbf{Asset Fidelity}, including geometry fidelity using visible-surface F-score at a 2\% threshold (F@2\%), and appearance fidelity using asset-level LPIPS \cite{LPIPS}.
(2) \textbf{Layout Accuracy}: each asset's position error, orientation error, and the camera's orientation error against the ground truth.
(3) \textbf{Image Similarity}: The overall visual similarity with the reference using LPIPS.
(4) \textbf{Physical Plausibility}, involving collision and floating rates.
Averaged metrics are reported. We provide more details in the appendix.

\begin{figure}[htbp]
    \centering
    \includegraphics[width=\columnwidth]{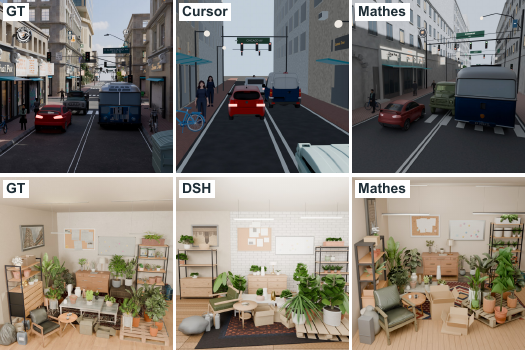}
    \caption{Qualitative comparison of \method with general coding harnesses (DSH, Cursor) on different base models (Deepseek-V4.1-flash, Grok-4.7). 
    }
    \label{fig:cursor-deepseek}
\end{figure}

\subsection{Results}

\cref{tab:main_compare} compares \method with GPT-6 Astra, VIGA, and Harmony, while \cref{tab:cross_model} compares \method with existing coding harnesses across different foundation models.
Overall, \method achieves leading reconstruction performance across all four evaluation aspects.
First, \method consistently outperforms GPT-6 Astra running in Codex with Hunyuan3D MCP.
As illustrated in \cref{fig:main_compare}, although Astra produces renderings close to the reference images, it often misrepresents scene details (outlined in blue). 
In contrast, \method more accurately reconstructs object geometry, orientations, and spatial arrangements.
Meanwhile, \method substantially outperforms existing reconstruction methods, including VIGA and Harmony.
Although Harmony achieves a lower floating rate, it omits substantial scene content, particularly in local and outdoor scenes.
Moreover, as shown in \cref{tab:cross_model}, \method improves foundation models' reconstruction ability and outperforms their default harness configurations, including Codex, Cursor, and DSH.
Qualitative comparisons in \cref{fig:cursor-deepseek} further illustrate these improvements, which validate the benefits of 3D subagents and the evolving advisor, demonstrating \method's generalizability.

\subsection{Efficiency Analysis}

An important question is: 3D tools improve quality, but do they significantly slow down the reconstruction process?
We compare the average reconstruction time of \method, Codex, and VIGA on \method-Bench.
Both \method and Codex use GPT-6.1-Sol as the base model.
Although launching and running multiple 3D modules introduces additional overhead, \method still achieves runtime comparable to Codex and substantially shorter than VIGA, as shown in \cref{fig:memory_efficiency}(a).
This suggests that efficient tool brick chain execution and better advisor guidance can offset the additional cost of 3D module calls, while delivering significantly better reconstruction quality.

\subsection{Ablation Study}
We conduct ablation studies to investigate:
(1) whether the multi-agent architecture facilitates
effective 3D tool use and reconstruction;
and (2) whether past experience reduces ineffective refinement.
All ablation experiments use GPT-6.1-Sol on \method-Bench.
We report Image LPIPS and overall scores of asset fidelity,
layout accuracy, and physical plausibility using averaged standardized submetrics.

\subsubsection{Subagent and Advisor Effectiveness}
First, we evaluate the effectiveness of the two key components of \method.
We consider two variants:
(1) \textbf{w/o subagents}, which removes 3D subagents, directly exposing individual 3D modules to the main agent;
and (2) \textbf{w/o advisor}, which removes the evolving advisor, returning raw verification feedback without prioritizing issues.

\begin{table}[htbp]
    \centering
    \caption{
    Ablation study of \method's two components.
}
    \label{tab:ablation}
    \scriptsize
    \setlength{\tabcolsep}{3pt}
    \renewcommand{\arraystretch}{1.15}
    \resizebox{\columnwidth}{!}{
    \begin{tabular}{lcccc}
        \toprule
        Method &
        \shortstack{Asset\\Fidelity $\uparrow$} &
        \shortstack{Layout\\Accuracy $\uparrow$} &
        \shortstack{Physical\\Plausibility $\uparrow$} &
        \shortstack{Image\\LPIPS $\downarrow$} \\
        \midrule
        w/o subagents
        & \underline{77.18} & \underline{88.09} & 87.30
        & \textbf{0.44} \\

        w/o advisor
        & 72.56 & 84.58 & \underline{92.46}
        & 0.52 \\
        \midrule

        Full \method
        & \textbf{81.32}
        & \textbf{91.75}
        & \textbf{93.66}
        & \underline{0.45} \\
        \bottomrule
    \end{tabular}
    }
\end{table}

As shown in Table~\ref{tab:ablation}, removing either component degrades reconstruction performance on most metrics, validating the effectiveness of \method's two key components.
The efficiency results in \cref{fig:memory_efficiency} (a) further show that removing either 3D subagents or the evolving advisor significantly increases reconstruction time, further validating the efficiency of both designs.

\subsubsection{Long Task Performance Validation}
In \method, past repair experience primarily guides reconstruction
through the evolving advisor's strategy recommendations.
To evaluate its benefit, we compare full \method, which recommends
the strategy with high historical utility according to \cref{equ:stratefy recon}, against
\textbf{w/o Memory}, which provides no recommendations.
Both variants perform nine refinement rounds from the same
initial scenes on eight \method-Bench cases
(four indoor, two outdoor, and two local arrangements).
We report average per-round gains and cumulative
overall-score improvements.

\begin{figure}[t]
    \centering
    \includegraphics[width=\columnwidth]
        {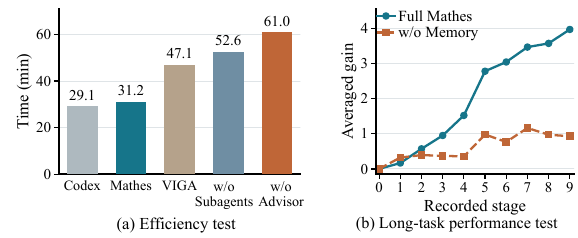}
    \caption{Efficiency and long-task performance analysis.}
    \label{fig:memory_efficiency}
\end{figure}

\begin{table}[htbp]
    \centering
    \caption{
        Long-task performance of \method.
    }
    \label{tab:long_task}

    \begingroup
    \footnotesize
    \setlength{\tabcolsep}{2pt}
    \renewcommand{\arraystretch}{1.15}

    \begin{tabular}{
        @{}
        p{0.25\linewidth}
        *{4}{
            >{\centering\arraybackslash}
            p{\dimexpr(0.75\linewidth-8\tabcolsep)/4\relax}
        }
        @{}
    }
        \toprule
        Method
        & \shortstack{Asset Fidelity\\Gain $\uparrow$}
        & \shortstack{Layout\\Gain $\uparrow$}
        & \shortstack{Physics\\Gain $\uparrow$}         
        & \shortstack{$\Delta$ LPIPS\\ ($\times 10^{-3}$) $\downarrow$}\\
        \midrule

        w/o Memory
        & 0.11
        & 0.01
        & 0.19
        & -2.71 \\

        Full \method
        & \textbf{0.14}
        & \textbf{0.31}
        & \textbf{0.86}
        & \textbf{-5.45} \\

        \bottomrule
    \end{tabular}
    \endgroup
\end{table}

As shown in \cref{tab:long_task}, memory-guided refinement achieves greater gains across all four aspects.
Fig.~\ref{fig:memory_efficiency}(b) further illustrates how these gains
accumulate over successive refinement rounds.
While both variants initially achieve similar improvements,
their performance gradually diverges: full \method maintains
consistent progress, whereas the variant without memory
quickly plateaus and occasionally degrades.
These results validate the benefits of accumulated experience for effective long-term refinement.
We provide qualitative comparisons of reconstructions with and
without memory in the appendix.
\section{Conclusion}

In this work, we investigate coding agents for single-view 3D scene reconstruction. 
We first introduce \method-Bench to reveal limitations of frontier coding agents: perceptual hallucination and ineffective refinement.
Furthermore, we propose \method, a multi-agent harness combining 3D subagents for flexible tool orchestration, and an evolving advisor for experience-guided refinement.
Experiments demonstrate \method's consistent improvements over existing methods.

\section{LLM Usage Statement}
All research ideas, algorithmic designs, experimental designs, result analyses, and substantive manuscript content were developed by the authors. We used OpenAI's ChatGPT and Codex to assist with generating portions of the research code. GPT models were also used for language polishing and grammatical refinement of author-written manuscript text. All AI-assisted outputs were reviewed and finalized by the authors, who take full responsibility for the work.
{
    \small
    \bibliographystyle{ieeenat_fullname}
    \bibliography{main}

@String(CVPR= {IEEE Conf. Comput. Vis. Pattern Recog.})

@String(ICCV= {Int. Conf. Comput. Vis.})

@String(TOG= {ACM Trans. Graph.})

@String(CVPR  = {CVPR})

@String(ICCV  = {ICCV})

@String(TOG   = {ACM TOG})

@inproceedings{scenecraft,
  title={SceneCraft: An LLM Agent for Synthesizing 3D Scenes as Blender Code.},
  author={Hu, Ziniu and Iscen, Ahmet and Jain, Aashi and Kipf, Thomas and Yue, Yisong and Ross, David A and Schmid, Cordelia and Fathi, Alireza},
  booktitle={ICML},
  pages={19252--19282},
  year={2024}
}

@article{layoutgpt,
  title={Layoutgpt: Compositional visual planning and generation with large language models},
  author={Feng, Weixi and Zhu, Wanrong and Fu, Tsu-jui and Jampani, Varun and Akula, Arjun and He, Xuehai and Basu, Sugato and Wang, Xin Eric and Wang, William Yang},
  journal={Advances in neural information processing systems},
  volume={36},
  pages={18225--18250},
  year={2023}
}

@inproceedings{layoutvlm,
  title={Layoutvlm: Differentiable optimization of 3d layout via vision-language models},
  author={Sun, Fan-Yun and Liu, Weiyu and Gu, Siyi and Lim, Dylan and Bhat, Goutam and Tombari, Federico and Li, Manling and Haber, Nick and Wu, Jiajun},
  booktitle={2025 IEEE/CVF Conference on Computer Vision and Pattern Recognition (CVPR)},
  pages={29469--29478},
  year={2025},
  organization={IEEE}
}

@inproceedings{holodeck,
  title={Holodeck: Language guided generation of 3d embodied ai environments},
  author={Yang, Yue and Sun, Fan-Yun and Weihs, Luca and VanderBilt, Eli and Herrasti, Alvaro and Han, Winson and Wu, Jiajun and Haber, Nick and Krishna, Ranjay and Liu, Lingjie and others},
  booktitle={2024 IEEE/CVF Conference on Computer Vision and Pattern Recognition (CVPR)},
  pages={16277--16287},
  year={2024},
  organization={IEEE}
}

@article{seig,
  title={Thinking in Blender: Staged Executable Inverse Graphics with Vision-Language Models},
  author={He, Guangzhao and Luo, Rundong and Ma, Wei-Chiu and Averbuch-Elor, Hadar},
  journal={arXiv preprint arXiv:2606.02580},
  year={2026}
}

@article{code-as-room,
  title={Code-as-Room: Generating 3D Rooms from Top-Down View Images via Agentic Code Synthesis},
  author={Yang, Yixuan and Luo, Zhen and Gan, Wanshui and Hao, Jinkun and Lu, Junru and Yan, Jinghao and Lyu, Zhaoyang and Xu, Xudong},
  journal={arXiv preprint arXiv:2605.18451},
  year={2026}
}

@article{lumera,
  title={Engine-Native Editable 3D World Reconstruction with Objects and Lighting},
  author={Chen, Junhao and Chen, Xinghao and Zhang, Henghaofan and Qiao, Zihao and Zhang, Saining and Li, Yongzhi and Huang, Ruqi and Li, Sisi and Sheng, Yimin and Zhu, Jianyi and others},
  journal={arXiv preprint arXiv:2607.20889},
  year={2026}
}

@article{sage,
  title={Sage: Scalable agentic 3d scene generation for embodied ai},
  author={Xia, Hongchi and Li, Xuan and Li, Zhaoshuo and Ma, Qianli and Xu, Jiashu and Liu, Ming-Yu and Cui, Yin and Lin, Tsung-Yi and Ma, Wei-Chiu and Wang, Shenlong and others},
  journal={arXiv preprint arXiv:2602.10116},
  year={2026}
}

@article{lego-anything,
  title={LEGO-Anything: Coding Agents for 3D Scene Reconstruction},
  author={Li, Xirui and Shi, Peng and Dong, Mingwen and Zhang, Sheng and Xu, Zhuoyan and Lee, Dongkyu and Chang, Shuaichen and Xiang, Yi and Pan, Lin and Jiang, Jiarong},
  journal={arXiv preprint arXiv:2609.36380},
  year={2026}
}

@article{ll3m,
  title={Ll3m: Large language 3d modelers},
  author={Lu, Sining and Chen, Guan and Dinh, Nam Anh and Lang, Itai and Holtzman, Ari and Hanocka, Rana},
  journal={arXiv preprint arXiv:2508.08228},
  year={2025}
}

@inproceedings{sceneweaver,
          title={SceneWeaver: All-in-One 3D Scene Synthesis with an Extensible and Self-Reflective Agent},
          author={Yang, Yandan and Jia, Baoxiong and Zhang, Shujie and Huang, Siyuan},
          booktitle = {Advances in Neural Information Processing Systems (NeurIPS)},
          year={2025}
        }

@inproceedings{sceneorchestra,
  title={Sceneorchestra: Efficient agentic 3d scene synthesis via full tool-call trajectory generation},
  author={He, Yun and Yu, Kelin and Zwicker, Matthias},
  booktitle={European Conference on Computer Vision},
  pages={521--538},
  year={2026},
  organization={Springer}
}

@inproceedings{viga,
  title={Vision-as-inverse-graphics agent via interleaved multimodal reasoning},
  author={Yin, Shaofeng and Ge, Jiaxin and Wang, Zora Zhiruo and Wang, Chenyang and Li, Xiuyu and Black, Michael J and Darrell, Trevor and Kanazawa, Angjoo and Feng, Haiwen},
  booktitle={European Conference on Computer Vision},
  pages={557--575},
  year={2026},
  organization={Springer}
}

@article{articraft,
  title={Articraft: An agentic system for scalable articulated 3d asset generation},
  author={Zhou, Matt and Li, Ruining and Lyu, Xiaoyang and Song, Zhaomou and Huang, Zhening and Zheng, Chuanxia and Rupprecht, Christian and Vedaldi, Andrea and Wu, Shangzhe},
  journal={arXiv preprint arXiv:2605.15187},
  year={2026}
}

@article{litereality-agent,
  title={LiteReality-Agent: An Agentic System for Interactable 3D Indoor Scene Reconstruction},
  author={Huang, Zhening and Li, Yueyan and Chiu, Johnathan and Lyu, Xiaoyang and Zhou, Matt and Yao, Yuxin and Lasenby, Joan and Wu, Shangzhe},
  journal={arXiv preprint arXiv:2610.01863},
  year={2026}
}

@article{harmony,
  title={HARMONY: Hierarchical agentic reasoning for MONocular image-to-scene synthesis},
  author={Sun, Shufan and Wang, Chen and Song, Enxin and Gu, Jiatao and Liu, Lingjie},
  journal={arXiv preprint arXiv:2609.26793},
  year={2026}
}

@article{rest3d,
  title={REST3D: Reconstructing Physically Stable 3D Scenes from a Single Image},
  author={Ma, Xiaoxuan and Wang, Jiashun and Ugrinovic, Nicolas and Litman, Yehonathan and Kitani, Kris},
  journal={arXiv preprint arXiv:2605.30338},
  year={2026}
}

@article{scenemosaic,
  title={SceneMosaic: Efficient and Diverse Simulation-Ready Scene Generation via Hybrid Agentic Layout Evolution},
  author={Ran, Xingjian and Mo, Xiaoye and Liu, Sihao and Zhang, Jianyu and Luo, Li and Dai, Bo},
  journal={arXiv preprint arXiv:2609.05594},
  year={2026}
}

@article{blenderworld,
  title={BlenderWorld: Benchmarking Visual Agents for 3D Creation from Real-World References},
  author={Fang, Xinyu and Wang, Yuchi and Yu, Weihao and Fang, Rongyao and Li, Zhaohai and Li, Zhixun and Gu, Tiancheng and Wei, Xilin and Zang, Yuhang and Li, Hongsheng and others},
  journal={arXiv preprint arXiv:2610.23986},
  year={2026}
}

@article{code4scene,
  title={Code4scene: Benchmarking coding agents for constructing and editing 3d scenes},
  author={Ye, Xiaokang and Mantri, Siddhant Hitesh and Chen, Zimeng and Zhang, Edward and Zheng, Zhaoxu and Li, Yuanheng and Chen, Yizhao and Huang, Tianyang and Qin, Lianhui},
  journal={arXiv preprint arXiv:2609.36777},
  year={2026}
}

@misc{aha3d,
  title        = {{AHa-3D}: Agentic Tool Use for Real2Sim with GPT-6 Astra},
  author       = {Xu, Congrong and Bian, Siyuan and Wang, Jiawei and Sun, Haowei and Gao, Jun},
  year         = {2026},
  month        = sep,
  howpublished = {Blog post},
  url          = {https://kevinxu02.github.io/real2sim-indoor-site/}
}

@article{yang2024swe,
  title={Swe-agent: Agent-computer interfaces enable automated software engineering},
  author={Yang, John and Jimenez, Carlos and Wettig, Alexander and Lieret, Kilian and Yao, Shunyu and Narasimhan, Karthik and Press, Ofir},
  journal={Advances in Neural Information Processing Systems},
  volume={37},
  pages={50528--50652},
  year={2024}
}

@inproceedings{wang2025openhands,
  title={Openhands: An open platform for ai software developers as generalist agents},
  author={Wang, Xingyao and Li, Boxuan and Song, Yufan and Xu, Frank F and Tang, Xiangru and Zhuge, Mingchen and Pan, Jiayi and Song, Yueqi and Li, Bowen and Singh, Jaskirat and others},
  booktitle={International Conference on Learning Representations},
  volume={2025},
  pages={65882--65919},
  year={2025}
}

@inproceedings{antoniades2025swe,
  title={Swe-search: Enhancing software agents with monte carlo tree search and iterative refinement},
  author={Antoniades, Antonis and {\"O}rwall, Albert and Zhang, Kexun and Xie, Yuxi and Goyal, Anirudh and Wang, William},
  booktitle={International Conference on Learning Representations},
  volume={2025},
  pages={64485--64515},
  year={2025}
}

@article{guo2024ds,
  title={Ds-agent: Automated data science by empowering large language models with case-based reasoning},
  author={Guo, Siyuan and Deng, Cheng and Wen, Ying and Chen, Hechang and Chang, Yi and Wang, Jun},
  journal={arXiv preprint arXiv:2402.17453},
  year={2024}
}

@article{wang2024executable,
  title={Executable code actions elicit better llm agents},
  author={Wang, Xingyao and Chen, Yangyi and Yuan, Lifan and Zhang, Yizhe and Li, Yunzhu and Peng, Hao and Ji, Heng},
  journal={arXiv preprint arXiv:2402.01030},
  year={2024}
}

@article{4dcodebench,
  title={4DCodeBench: Benchmarking Agents on Inverse Graphics of Dynamic Scenes},
  author={Shen, Ruihong and Kova{\v{c}}i{\v{c}}, {\v{Z}}iga and Kulits, Peter and Wang, Xingrui and Li, Zizhang and Tenenbaum, Joshua B and Yuille, Alan and Chen, Jieneng and Wu, Jiajun},
  journal={arXiv preprint arXiv:2610.03715},
  year={2026}
}

@article{lmbuild,
  title={LMBuild: Evaluating LLM Agents for Generating Buildable and Functional Structures},
  author={Liu, Jiateng and Wang, Rushi and Qian, Cheng and Zhang, Xuejun and Li, Sun and Liu, Jiayu and Shen, Yifan and Cao, Xu and Yao, Jiarui and Li, Bingxuan and others},
  journal={arXiv preprint arXiv:2610.04292},
  year={2026}
}

@inproceedings{l3go,
  title={L3go: Language agents with chain-of-3d-thoughts for generating unconventional objects},
  author={Yamada, Yutaro and Chandu, Khyathi and Lin, Bill Yuchen and Hessel, Jack and Yildirim, Ilker and Choi, Yejin},
  booktitle={Proceedings of the 2025 Conference of the Nations of the Americas Chapter of the Association for Computational Linguistics: Human Language Technologies (System Demonstrations)},
  pages={456--469},
  year={2025}
}

@inproceedings{blenderalchemy,
  title={Blenderalchemy: Editing 3d graphics with vision-language models},
  author={Huang, Ian and Yang, Guandao and Guibas, Leonidas},
  booktitle={European Conference on Computer Vision},
  pages={297--314},
  year={2024},
  organization={Springer}
}

@article{immersegen,
  title={Immersegen: Agent-guided immersive world generation with alpha-textured proxies},
  author={Yuan, Jinyan and Yang, Bangbang and Wang, Keke and Pan, Panwang and Ma, Lin and Zhang, Xuehai and Liu, Xiao and Cui, Zhaopeng and Ma, Yuewen},
  journal={IEEE Transactions on Visualization and Computer Graphics},
  year={2026},
  publisher={IEEE}
}

@misc{tripo2026claude,
  author       = {{Tripo}},
  title        = {How to Make 3D Models with {Claude Opus 5.5}},
  year         = {2026},
  howpublished = {\url{https://www.tripo3d.ai/blog/how-to-make-3d-models-with-claude-opus-5-5}},
  note         = {Updated November 4, 2026. Accessed November 5, 2026}
}

@misc{meshy2026mcp,
  author       = {{Meshy}},
  title        = {How to Generate 3D Models from {Claude} with {Meshy MCP}},
  year         = {2026},
  howpublished = {\url{https://www.meshy.ai/tutorials/meshy-mcp-guide}},
  note         = {Published August 5, 2026. Updated November 4, 2026. Accessed November 5, 2026}
}

@misc{openai_gpt6_astra,
  author       = {{OpenAI}},
  title        = {{GPT-6 Astra}},
  howpublished = {\url{https://developers.openai.com/api/docs/models/gpt-6-astra}},
  note         = {Official model documentation. Accessed November 5, 2026}
}

@misc{cursor_agent,
  author       = {{Cursor}},
  title        = {{Cursor Agent}},
  howpublished = {\url{https://cursor.com/docs/agent/overview}},
  note         = {Official documentation. Accessed November 5, 2026}
}

@misc{deepseek_harness,
  author       = {{DeepSeek}},
  title        = {{DeepSeek Harness}},
  howpublished = {\url{https://www.deepseek.com/en/harness/}},
  note         = {Official project website. Accessed November 5, 2026}
}

@misc{hunyuan3d_mcp,
  author       = {{Tencent Cloud}},
  title        = {{Tencent Hunyuan3D MCP}},
  howpublished = {\url{https://docs.cloudbase.net/ai/mcp/develop/server-templates/cloudrun-mcp-hunyuan-3d}},
  note         = {Official documentation. Accessed November 5, 2026}
}

@INPROCEEDINGS{vggt,
  author={Wang, Jianyuan and Chen, Minghao and Karaev, Nikita and Vedaldi, Andrea and Rupprecht, Christian and Novotny, David},
  booktitle={2025 IEEE/CVF Conference on Computer Vision and Pattern Recognition (CVPR)}, 
  title={VGGT: Visual Geometry Grounded Transformer}, 
  year={2025},
  volume={},
  number={},
  pages={5294-5306},
  doi={10.1109/CVPR52734.2025.00499}}

@misc{nvidia_isaac_sim,
  author       = {{NVIDIA}},
  title        = {{Isaac Sim}},
  howpublished = {\url{https://github.com/isaac-sim/IsaacSim}},
  note         = {Software. Citation metadata from the official repository.
                  Accessed November 5, 2026}
}

@INPROCEEDINGS{trellis,
  author={Xiang, Jianfeng and Lv, Zelong and Xu, Sicheng and Deng, Yu and Wang, Ruicheng and Zhang, Bowen and Chen, Dong and Tong, Xin and Yang, Jiaolong},
  booktitle={2025 IEEE/CVF Conference on Computer Vision and Pattern Recognition (CVPR)}, 
  title={Structured 3D Latents for Scalable and Versatile 3D Generation}, 
  year={2025},
  volume={},
  number={},
  pages={21469-21480},
  doi={10.1109/CVPR52734.2025.02000}}

@InProceedings{sam3d,
    author    = {Chen, Xingyu and CHU, FU-JEN and Gleize, Pierre and Liang, Kevin J and Sax, Alexander and Tang, Hao and Wang, Weiyao and Guo, Michelle and Hardin, Thibaut and Li, Xiang and Lin, Aohan and Liu, Jia-Wei and Ma, Ziqi and Sagar, Anushka and Song, Bowen and Wang, Xiaodong and Yang, Jianing and Zhang, Bowen and Doll\'ar, Piotr and Gkioxari, Georgia and Feiszli, Matt and Malik, Jitendra},
    title     = {SAM 3D: 3Dfy Anything in Images},
    booktitle = {Proceedings of the IEEE/CVF Conference on Computer Vision and Pattern Recognition (CVPR)},
    month     = {June},
    year      = {2026},
    pages     = {7220-7232}
}

@inproceedings{3dfront,
  title={3d-front: 3d furnished rooms with layouts and semantics},
  author={Fu, Huan and Cai, Bowen and Gao, Lin and Zhang, Ling-Xiao and Wang, Jiaming and Li, Cao and Zeng, Qixun and Sun, Chengyue and Jia, Rongfei and Zhao, Binqiang and others},
  booktitle={2021 IEEE/CVF International Conference on Computer Vision (ICCV)},
  pages={10913--10922},
  year={2021},
  organization={IEEE}
}

@inproceedings{scannet,
  title={Scannet: Richly-annotated 3d reconstructions of indoor scenes},
  author={Dai, Angela and Chang, Angel X and Savva, Manolis and Halber, Maciej and Funkhouser, Thomas and Nie{\ss}ner, Matthias},
  booktitle={2017 IEEE conference on computer vision and pattern recognition (CVPR)},
  pages={2432--2443},
  year={2017},
  organization={IEEE}
}

@inproceedings{groundingdino,
  title={Grounding dino: Marrying dino with grounded pre-training for open-set object detection},
  author={Liu, Shilong and Zeng, Zhaoyang and Ren, Tianhe and Li, Feng and Zhang, Hao and Yang, Jie and Jiang, Qing and Li, Chunyuan and Yang, Jianwei and Su, Hang and others},
  booktitle={European conference on computer vision},
  pages={38--55},
  year={2024},
  organization={Springer}
}

@inproceedings{yolo-world,
  title={Yolo-world: Real-time open-vocabulary object detection},
  author={Cheng, Tianheng and Song, Lin and Ge, Yixiao and Liu, Wenyu and Wang, Xinggang and Shan, Ying},
  booktitle={2024 IEEE/CVF Conference on Computer Vision and Pattern Recognition (CVPR)},
  pages={16901--16911},
  year={2024},
  organization={IEEE}
}

@article{imaginarium,
  title={Imaginarium: Vision-guided high-quality 3d scene layout generation},
  author={Zhu, Xiaoming and Huang, Xu and Xie, Qinghongbing and Deng, Zhi and Yu, Junsheng and Guan, Yirui and Liu, Zhongyuan and Zhu, Lin and Zhao, Qijun and Liu, Ligang and others},
  journal={ACM Transactions on Graphics (TOG)},
  volume={44},
  number={6},
  pages={1--24},
  year={2025},
  publisher={ACM, New York, NY, USA}
}

@article{luo2026scenerigagenticsimulationready3d,
  title={SceneRig: An Agentic System for Simulation-Ready 3D Scene Reconstruction from Single Images},
  author={Rundong Luo and Yunong Liu and Di Cao and Matthew Tancik and Shyamal Buch and Colton Stearns and Wenqi Xian},
  journal={arXiv preprint arXiv:2610.28585},
  year={2026}
}

@article{li2026recursivecodeworldmodels,
  title={Recursive Code World Models: Building Complex Worlds through Recursive Scene Programs},
  author={Zhiqi Li and Yuxuan Liao and Bo Zhu},
  journal={arXiv preprint arXiv:2609.11499},
  year={2026}
}

@article{shan2026unravelrecoveringinteractive3d,
  title={Unravel: Recovering an Interactive 3D Scene from a Single Image},
  author={Hui Shan and Keyang Luo and Binjia Zhou and Ming Li and Kai Li and Xin Wang and Zhenyang Li and Zesong Yang and Weikai Chen and Runze Zhang and Xin Wang and Yanwei Fu and Zhen Chen and Xiangru Huang},
  journal={arXiv preprint arXiv:2610.16146},
  year={2026}
}

@article{kim2026sceneconductor3dscenegeneration,
  title={SceneConductor: 3D Scene Generation from a Single Image with Multi-Agent Orchestration},
  author={Jeonghwan Kim and Yushi Lan and Yongwei Chen and Hieu Trung Nguyen and Chuanyu Pan and Xingang Pan},
  journal={arXiv preprint arXiv:2606.08402},
  year={2026}
}

@article{wu2026phymixphysicallyconsistentsingleimage,
  title={PhyMix: Towards Physically Consistent Single-Image 3D Indoor Scene Generation with Implicit--Explicit Optimization},
  author={Dongli Wu and Jingyu Hu and Ka-Hei Hui and Xiaobao Wei and Chengwen Luo and Jianqiang Li and Zhengzhe Liu},
  journal={arXiv preprint arXiv:2604.10125},
  year={2026}
}

@article{liu2025agentic3dscenegeneration,
  title={Agentic 3D Scene Generation with Spatially Contextualized VLMs},
  author={Xinhang Liu and Yu-Wing Tai and Chi-Keung Tang},
  journal={arXiv preprint arXiv:2505.20129},
  year={2025}
}

@article{ling2025scenethesislanguagevisionagentic,
  title={Scenethesis: A Language and Vision Agentic Framework for 3D Scene Generation},
  author={Lu Ling and Chen-Hsuan Lin and Tsung-Yi Lin and Yifan Ding and Yu Zeng and Yichen Sheng and Yunhao Ge and Ming-Yu Liu and Aniket Bera and Zhaoshuo Li},
  journal={arXiv preprint arXiv:2505.02836},
  year={2025}
}

@INPROCEEDINGS{LPIPS,
  author={Zhang, Richard and Isola, Phillip and Efros, Alexei A. and Shechtman, Eli and Wang, Oliver},
  booktitle={2018 IEEE/CVF Conference on Computer Vision and Pattern Recognition}, 
  title={The Unreasonable Effectiveness of Deep Features as a Perceptual Metric}, 
  year={2018},
  volume={},
  number={},
  pages={586-595},
  doi={10.1109/CVPR.2018.00068}}

@inproceedings{ravi2025sam,
  title={Sam 2: Segment anything in images and videos},
  author={Ravi, Nikhila and Gabeur, Valentin and Hu, Yuan-Ting and Hu, Ronghang and Ryali, Chaitanya and Ma, Tengyu and Khedr, Haitham and R{\"a}dle, Roman and Rolland, Chloe and Gustafson, Laura and others},
  booktitle={International Conference on Learning Representations},
  volume={2025},
  pages={28085--28128},
  year={2025}
}

@inproceedings{carion2026sam,
  title={Sam 3: Segment anything with concepts},
  author={Carion, Nicolas and Gustafson, Laura and Hu, Yuan-Ting and Debnath, Shoubhik and Hu, Ronghang and Suris Coll-Vinent, Didac and Ryali, Chaitanya and Alwala, Kalyan Vasudev and Khedr, Haitham and Huang, Andrew and others},
  booktitle={International conference on learning representations},
  volume={2026},
  pages={138846--138923},
  year={2026}
}

@article{yang2024depth,
  title={Depth anything v2},
  author={Yang, Lihe and Kang, Bingyi and Huang, Zilong and Zhao, Zhen and Xu, Xiaogang and Feng, Jiashi and Zhao, Hengshuang},
  journal={Advances in neural information processing systems},
  volume={37},
  pages={21875--21911},
  year={2024}
}

@article{wang2026moge,
  title={Moge-2: Accurate monocular geometry with metric scale and sharp details},
  author={Wang, Ruicheng and Xu, Sicheng and Dong, Yue and Deng, Yu and Xiang, Jianfeng and Lv, Zelong and Sun, Guangzhong and Tong, Xin and Yang, Jiaolong},
  journal={Advances in Neural Information Processing Systems},
  volume={38},
  pages={35928--35959},
  year={2025}
}

@article{depthanything3,
  title={Depth Anything 3: recovering the visual space from any views},
  author={Haotong Lin and Sili Chen and Jun Hao Liew and Donny Y. Chen and Zhenyu Li and Guang Shi and Jiashi Feng and Bingyi Kang},
  journal={arXiv preprint arXiv:2511.10647},
  year={2025}
}

@misc{hy_image,
  author={{Tencent Cloud}},
  title={{Hy-Image} API Guide},
  year={2026},
  howpublished={\url{https://cloud.tencent.com/document/product/1823/135745}},
  note={Official documentation. Updated October 12, 2026. Accessed November 24, 2026}
}
}

\clearpage
\maketitlesupplementary

\section{Real-world Reconstruction Tests}
\newlength{\wildwidth}

\begin{figure*}[t]
    \centering
    \setlength{\RealTestWidth}{\dimexpr\linewidth/4-3pt\relax}
    \setlength{\tabcolsep}{0pt}
    \renewcommand{\arraystretch}{1.0}

    \begin{tabular}{
        @{}c@{\hspace{2pt}}c
        @{\hspace{8pt}}
        c@{\hspace{2pt}}c@{}
    }
        \small Reference &
        \small Reconstruction &
        \small Reference &
        \small Reconstruction \\[3pt]

        \RealTestPair{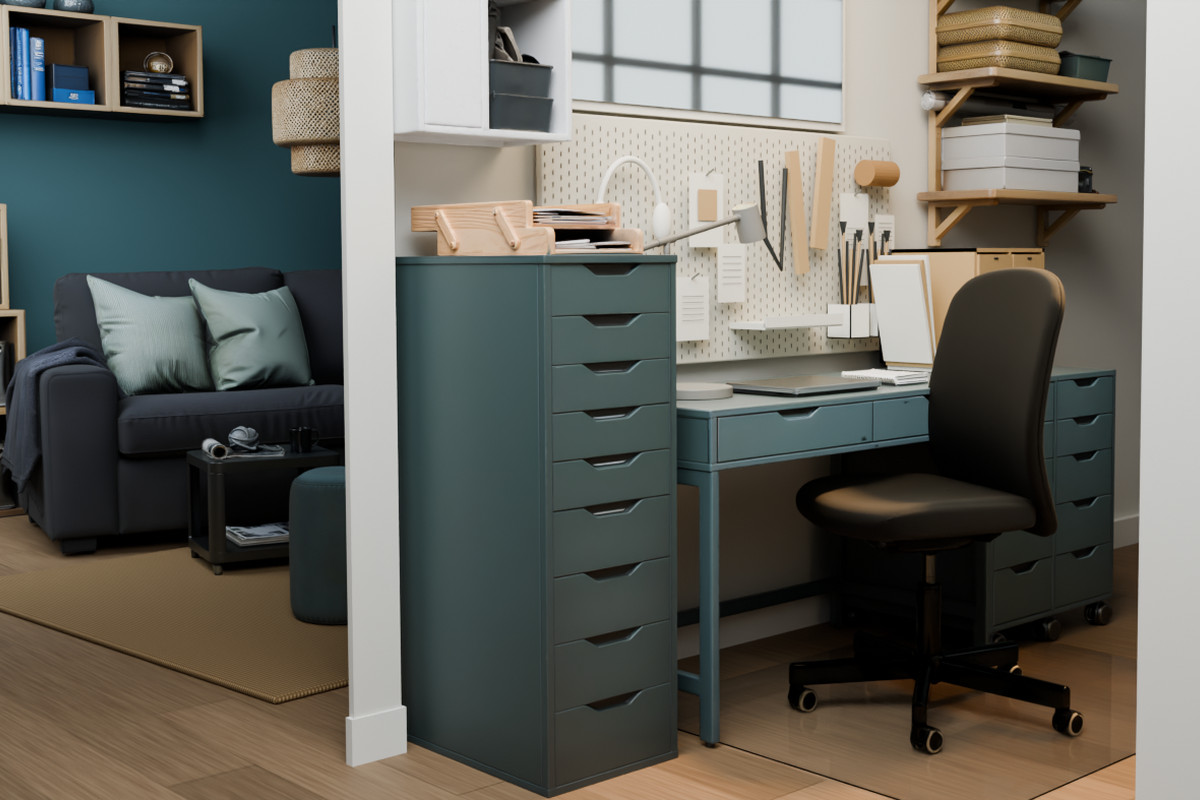} &
        \RealTestPair{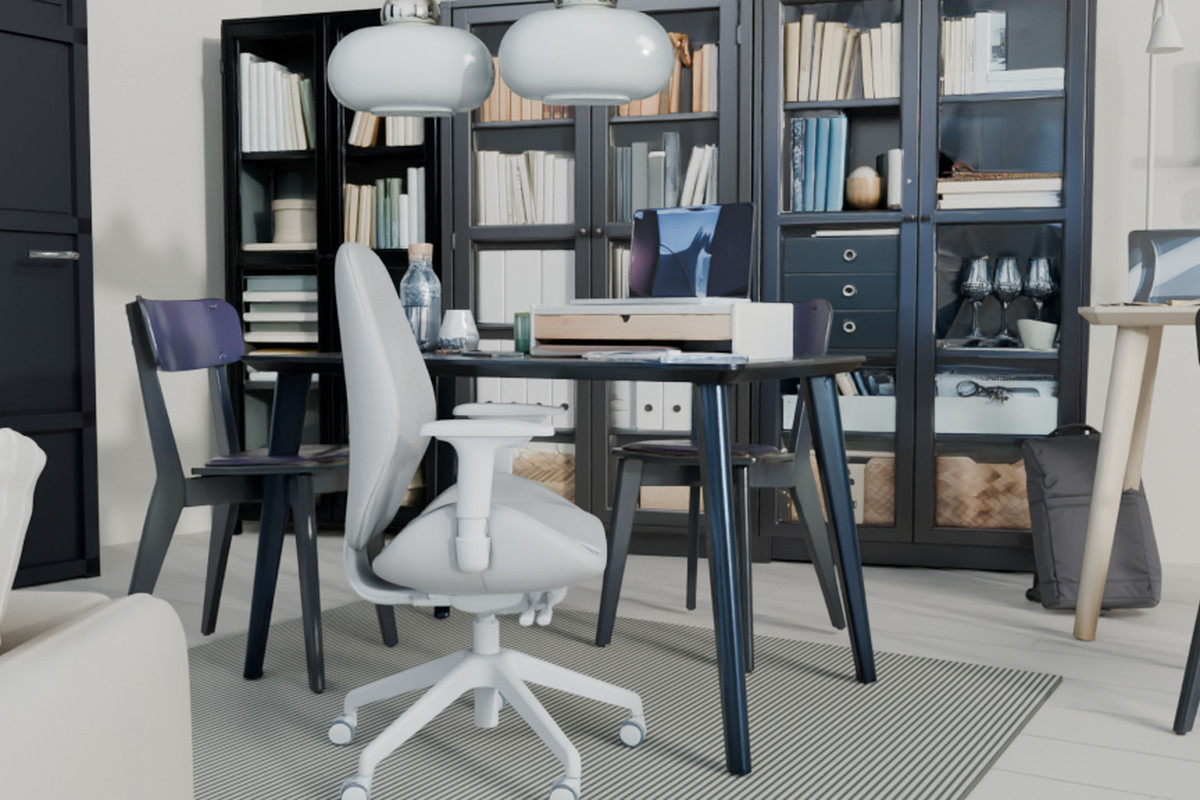} \\[2pt]
        \multicolumn{2}{c}{\footnotesize (a) Home office} &
        \multicolumn{2}{c}{\footnotesize (b) Dining workspace} \\[6pt]

        \RealTestPair{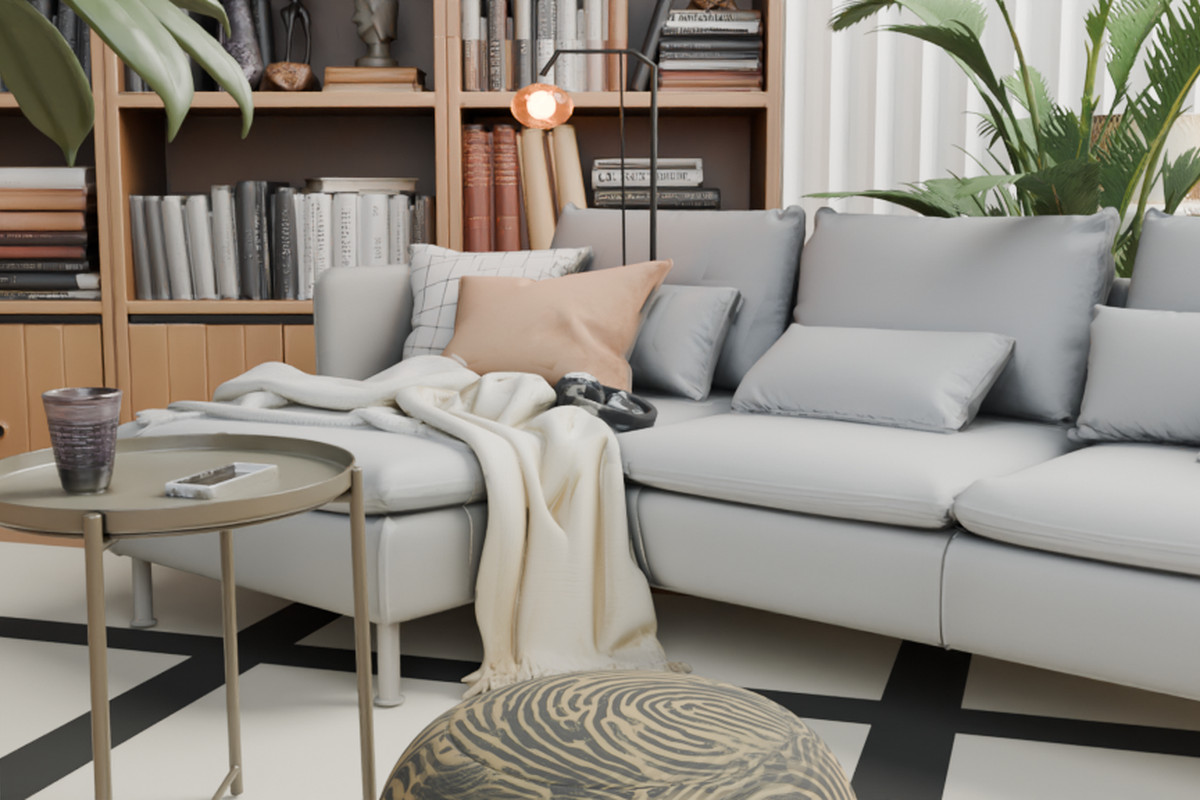} &
        \RealTestPair{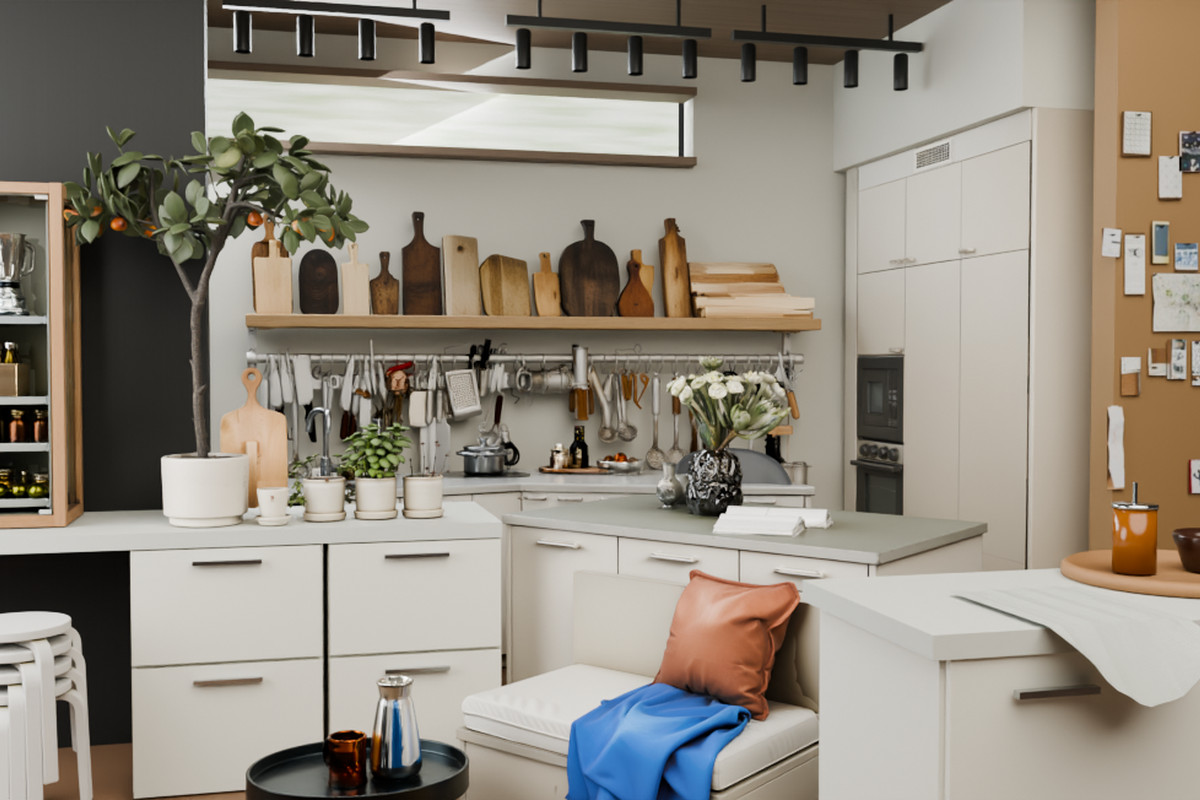} \\[2pt]
        \multicolumn{2}{c}{\footnotesize (c) Zoned living room} &
        \multicolumn{2}{c}{\footnotesize (d) Multifunctional kitchen} \\[6pt]

        \RealTestPair{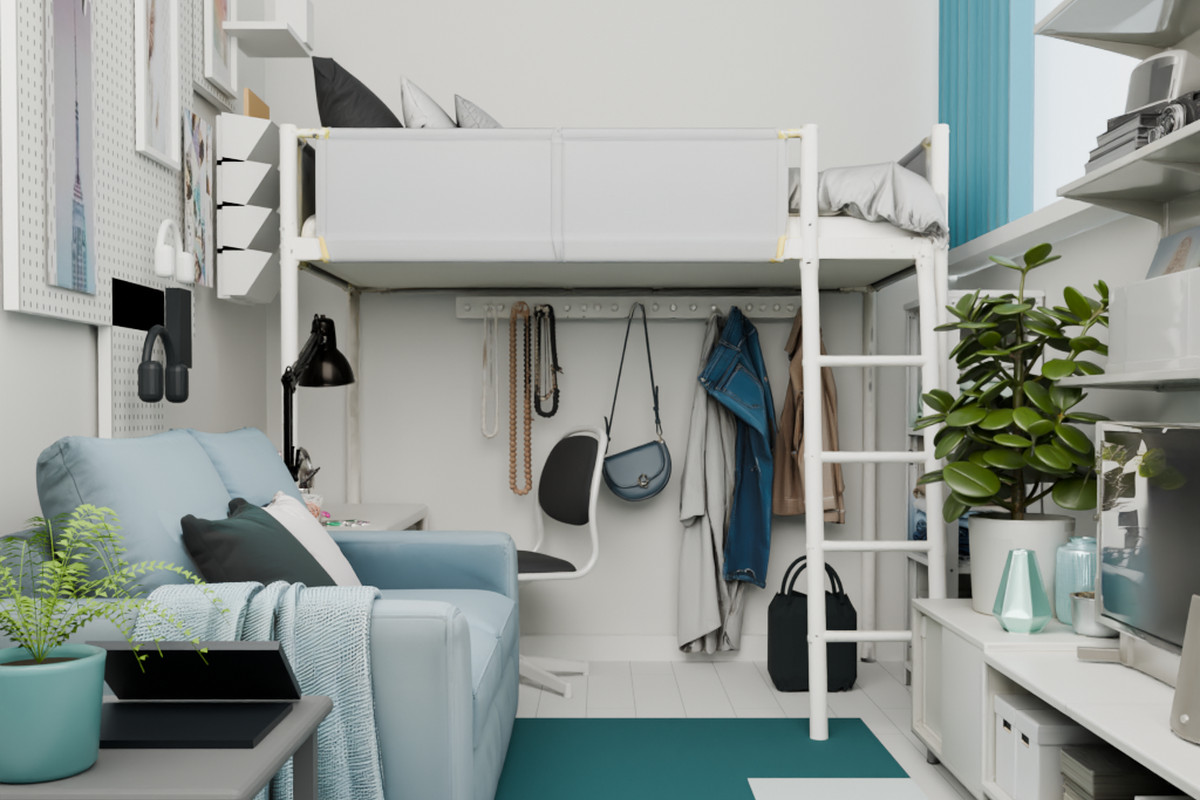} &
        \RealTestPair{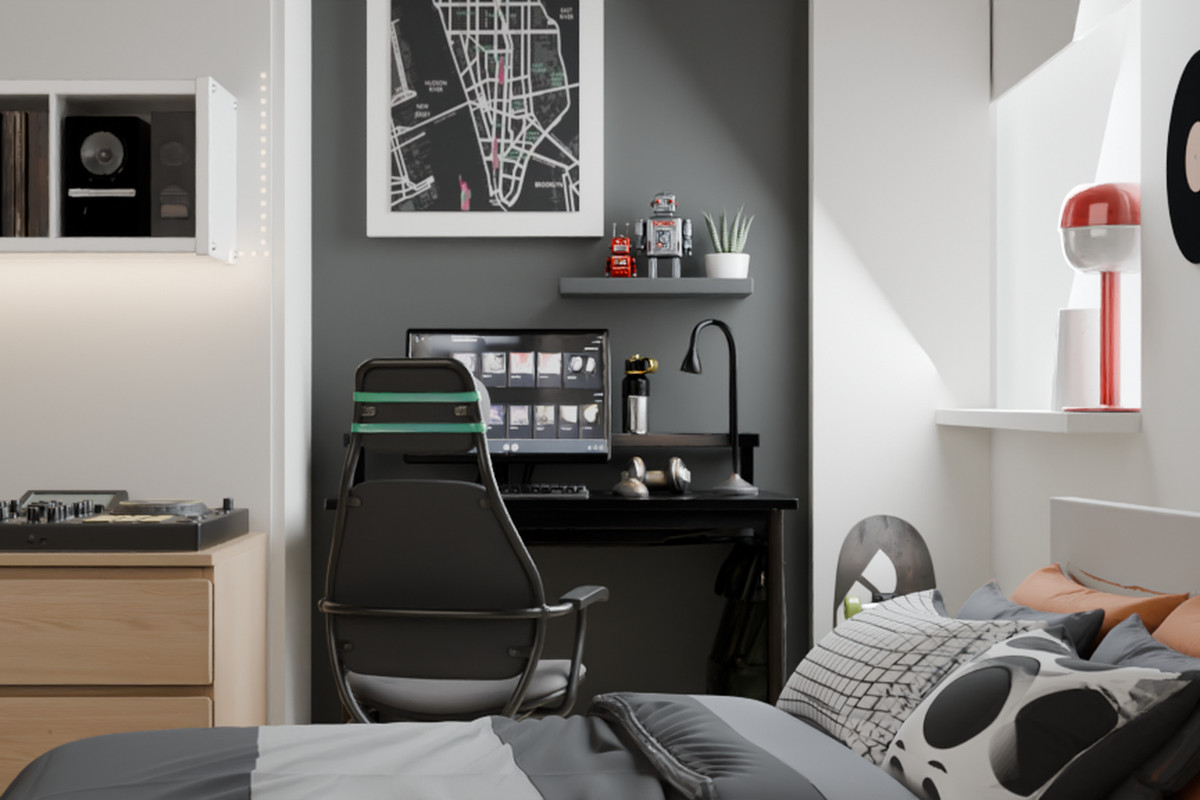} \\[2pt]
        \multicolumn{2}{c}{\footnotesize (e) Loft-bed apartment} &
        \multicolumn{2}{c}{\footnotesize (f) Teenager bedroom} \\[6pt]

        \RealTestPair{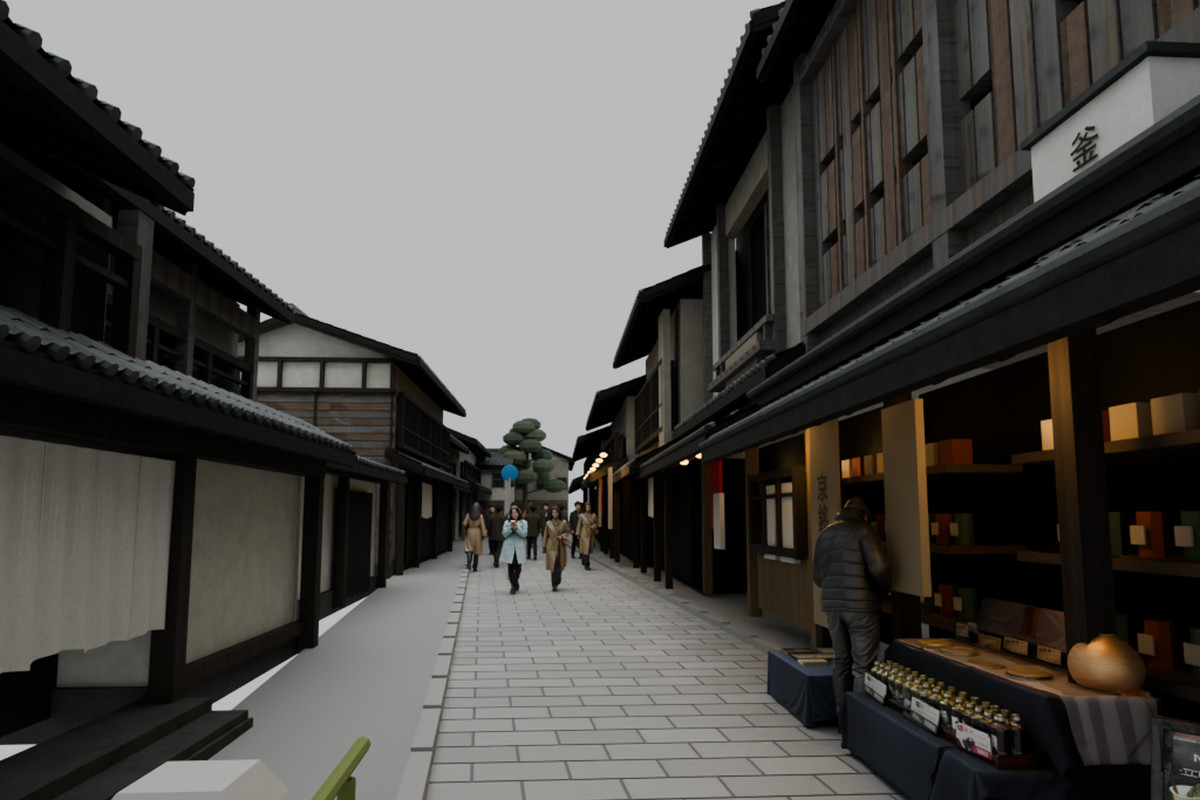} &
        \RealTestPair{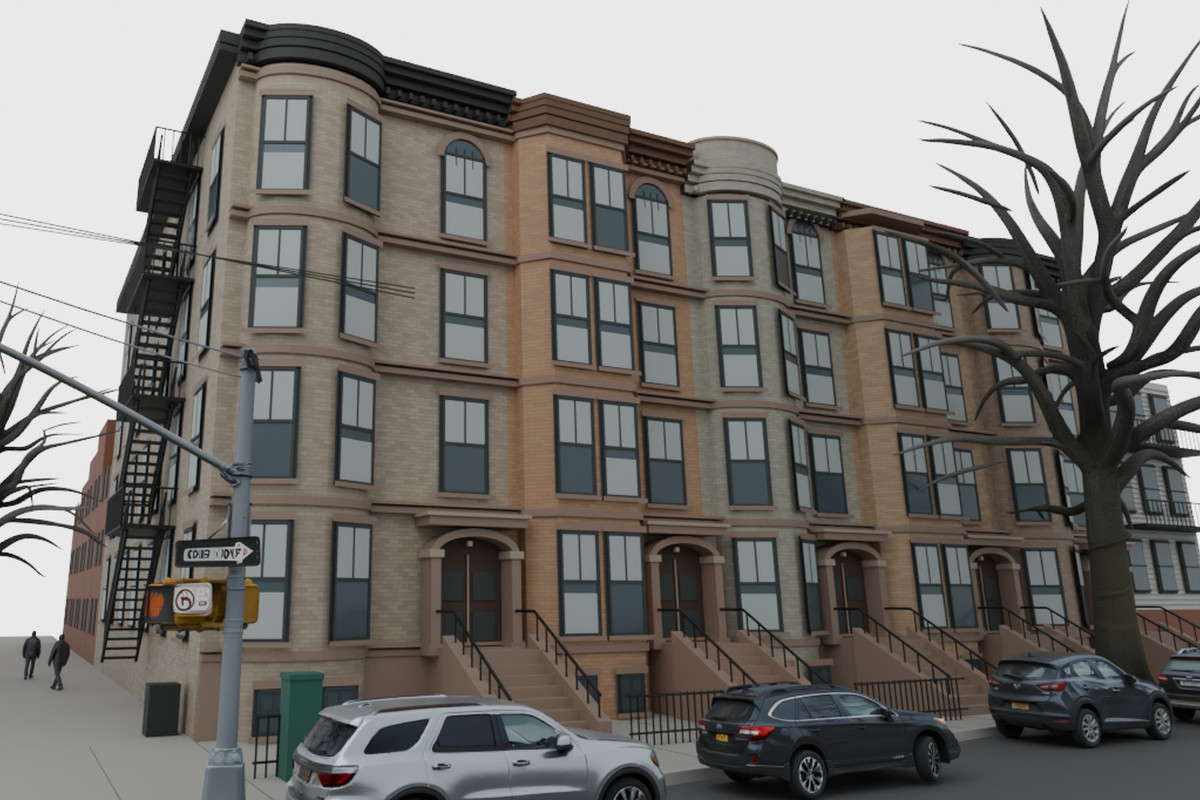} \\[2pt]
        \multicolumn{2}{c}{\footnotesize (g) Kyoto street} &
        \multicolumn{2}{c}{\footnotesize (h) Brooklyn brownstones} \\[6pt]

        \RealTestPair{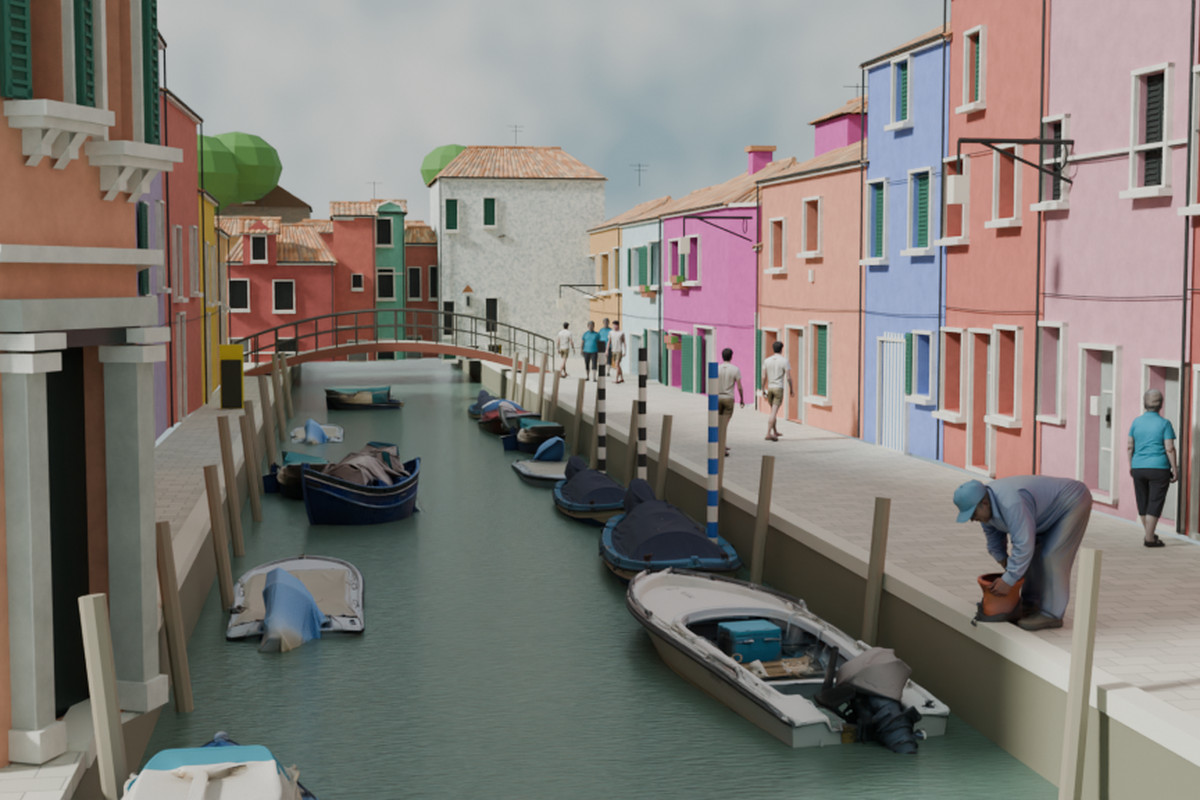} &
        \RealTestPair{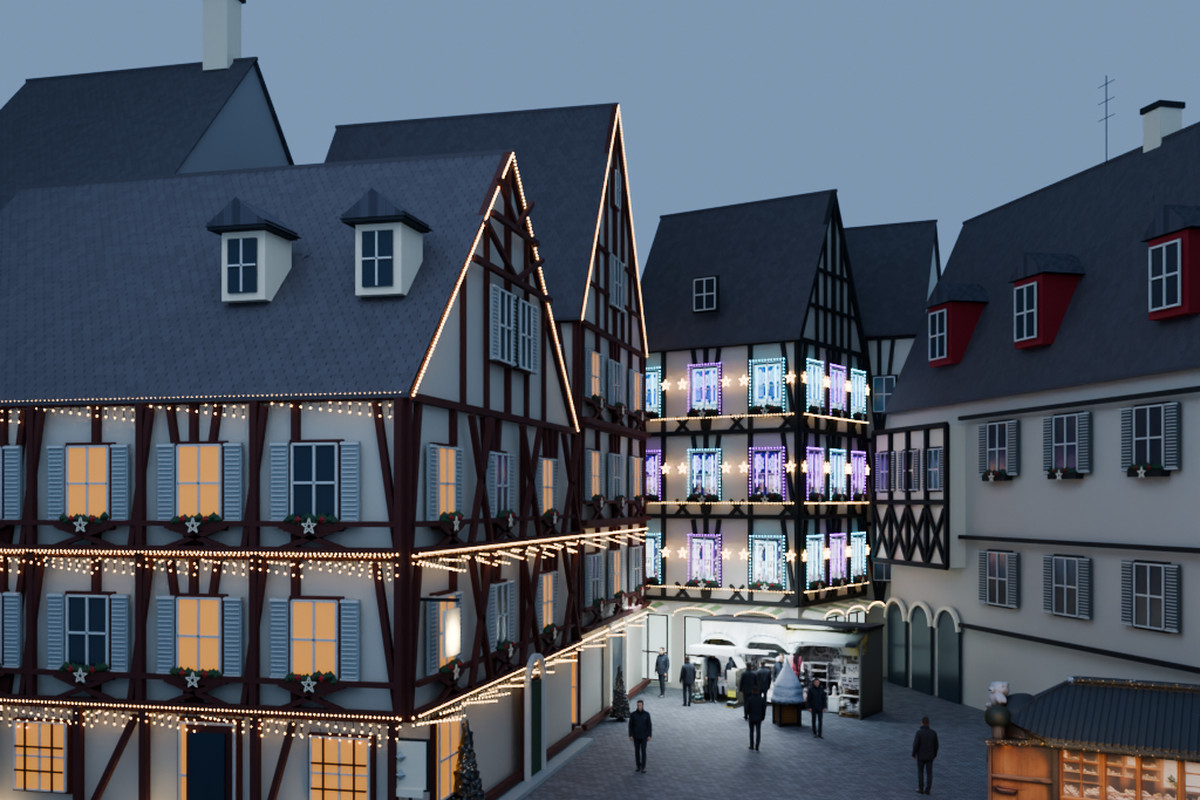} \\[2pt]
        \multicolumn{2}{c}{\footnotesize (i) Burano canal} &
        \multicolumn{2}{c}{\footnotesize (j) Colmar old town}
    \end{tabular}

    \caption{
        Qualitative reconstruction results on six indoor scenes
        and four outdoor photographs.
        Each pair shows the reference image on the left
        and the reconstruction on the right.
    }
    \label{fig:real_test}
\end{figure*}

To examine applicability beyond synthetic scenes, we curate ten real-world photographic examples: six interior images from IKEA’s official website and four outdoor real-world images. 
The interiors cover home offices, living and dining spaces, kitchens, and bedrooms, while the outdoor examples include traditional streets, residential facades, and a canal. 
Each photograph serves as a single-image reference for reconstruction. 
As shown in \cref{fig:real_test}, these qualitative results demonstrate our method's applicability to diverse real-world photographs beyond the synthetic benchmark.

\section{Benchmark Construction}

This section introduces the construction of \method-Bench. 
\textbf{Indoor scenes (16)} depict enclosed spaces of the kinds commonly
studied in indoor layout datasets. Most come from
Imaginarium~\cite{imaginarium}, a dataset of detailed, manually authored
3D scenes.
\textbf{Outdoor environments (8)} depict open or large semi-enclosed spaces,
such as villages, streets, and large factories. They come from Unreal
Engine asset packs.
\textbf{Local arrangements (6)} show close-up views of densely arranged
objects in a small portion of an indoor or outdoor space, such as a tabletop.
These views capture only part of the surrounding spatial structure. The
cases come from both Imaginarium and Unreal Engine asset packs.
Each case pairs a single reference image with an asset-separable 3D scene.
We designed the challenge criteria before selecting and assembling the 30 cases in \method-Bench. 
\paragraph{Challenge Design.}
First, we consider five reconstruction challenges. For the asset-based criteria, we define a significant asset as an
instance whose visible pixels occupy at least $0.5\%$ of the reference image. For these significant assets (or the entire scene), the construction challenges are defined as:

\begin{itemize}
    \item \textbf{Complex asset geometry.}
    We assign each asset a level from G1 to G3 based on how well its recognizable shape and defining
    parts can be modeled with basic, atomic primitives, such as cuboids, cylinders, spheres, and ellipsoids. 
    A G1 asset can be represented using at most eight non-repeated 
    primitives. 
    G2 requires more than eight non-repeated primitives to approximate the defining parts, as in a low-poly car
    with distinct bodywork, windows, wheels, and lights. 
    G3 covers assets whose defining shape cannot be
    reproduced adequately with these basic primitives, such as a detailed statue. The vision-language model
    (VLM) judges whether it could construct an approximation that meets this criterion and estimates the
    number of primitives it would need with explanation. 
    A scene qualifies if it contains at least three G2 assets or two
    G3 assets, each occupying at least $1\%$ of the reference image.

    \item \textbf{Complex asset appearance.}
    We assign an appearance level according to the simplest material or pattern that reproduces the
    asset's defining visible appearance. A uniform material suffices for T0. T1 requires a repeated
    pattern, such as stripes or a regular tile pattern. T2 requires a distinctive, non-repeating pattern
    whose arrangement matters, such as an illustrated graphic. A scene qualifies if it contains at least
    three significant T1 assets, one T2 asset occupying at least $5\%$ of the image, or two T2 assets
    each occupying at least $1\%$.

    \item \textbf{Dense assets.}
    A local arrangement qualifies if it contains at least 10 significant assets. An indoor or outdoor
    scene qualifies if it contains at least 15.

    \item \textbf{Stylized scenes.}
   These scenes have a consistent non-photorealistic visual style, such as
    simplified low-poly forms, stylized medieval environments, or stylized
    science-fiction environments. A scene sourced from an Unreal Engine
    Marketplace asset pack qualifies when the pack carries a tag such as
    \emph{Stylized}, \emph{Low Poly}, or \emph{Historical} and carries no
    \emph{Realistic} tag. Photorealistic scenes from Imaginarium are excluded
    from this category.

    \item \textbf{Out-of-distribution assets or environments.}
    At the asset level, we label an asset as out of distribution if its category
    falls outside our reference vocabulary. The indoor vocabulary comprises
    beds, sofas, tables, chairs, cabinets, shelves, lamps, curtains, rugs,
    tableware, bathroom fixtures, monitors and keyboards, books and paper,
    and common plants. The open-space vocabulary comprises buildings,
    vehicles, pedestrians, trees, streetlights, traffic signs, benches,
    and paved surfaces.
    At the scene level, our reference follows the room-scale scope of common
    indoor layout datasets. We treat living rooms, bedrooms, dining rooms,
    studies, kitchens, and bathrooms as in distribution. All outdoor environments
    and local arrangements fall outside this scope and receive the
    out-of-distribution label.
\end{itemize}

\paragraph{Scene Collection, Annotation, and Review.}
Of the 30 cases, 16 are selected from Imaginarium and 14 are selected or assembled using
Unreal Engine assets.
The VLM uses the primitive-construction and appearance criteria above to propose labels for significant
assets from the reference view. 
Human reviewers resolve cases where the visible evidence is ambiguous or
the proposed label fails to capture the defining shape or pattern. 
We then review the assembled scene and
reference render together, check that the labeled assets and challenges are visible, and verify that the
assets can be separated for evaluation. 
Each accepted case meets at least three challenges.
Table~\ref{tab:app_benchmark_characteristics} summarizes the prevalence of
selected scene characteristics in \method-Bench.

\begin{table}[t]
    \centering
    \small
    \setlength{\tabcolsep}{4pt}
    \caption{Scene characteristics in \method-Bench. Each row counts scenes
    out of 30. A scene may contribute to multiple rows.}
    \label{tab:app_benchmark_characteristics}
    \begin{tabular}{@{}lrr@{}}
        \toprule
        Characteristic & Scenes & Share \\
        \midrule
        Complex asset geometry & 25 & 83.3\% \\
        Complex asset appearance & 21 & 70.0\% \\
        Dense assets & 25 & 83.3\% \\
        Stylized scenes & 9 & 30.0\% \\
        Out-of-distribution assets or environments & 22 & 73.3\% \\
        \bottomrule
    \end{tabular}
\end{table}

\section{Experiment and Evaluation Settings}
\label{app:evaluation}

\paragraph{Experimental setup.}
We run VIGA~\cite{viga} and Harmony~\cite{harmony} using their original implementations. W
e run Codex, DeepSeek Harness (DSH), and
Cursor with their stock harness instructions and skills. 
By default, the main agent and all 3D subagents
in \method{} use GPT-6.1-Sol. We choose GPT-6.1-Sol as the default base model for cost-effective evaluation across the full benchmark and ablations, while also reporting a matched-model comparison with GPT-6 Astra. The GPT-6 Astra and GPT-6.1-Sol runs use the \texttt{high} reasoning
setting. The DeepSeek-V4.1-Flash and Grok 4.7 runs use \texttt{1017-max} and \texttt{xhigh},
respectively. Throughout the experiments, the main agent and the 3D subagents
use the same model API.
In \emph{w/o subagents} (in ablation study), the main agent can access the same set of
3D tool providers through the exposed modules. Because verification is itself encapsulated as a 3D subagent, removing 3D subagents also disables the evolving advisor; thus, \emph{w/o subagents} serves as a tool-matched single-agent baseline with direct access to the full suite of 3D modules.
Each coding agent receives a single reference image and the same modeling instruction, \emph{Accurately
reconstruct the scene shown in the image}. It runs autonomously until it decides to submit its final reconstruction. We give the coding-agent baselines the Hunyuan3D MCP~\cite{hunyuan3d_mcp} usage instructions and let them call
its text-to-3D and image-to-3D operations as often as needed. The creator subagent in \method{} uses the
same Hunyuan3D service. Although our framework supports TRELLIS as a lightweight local alternative, it is disabled in all benchmark experiments so that \method{} and the coding-agent baselines rely on the same Hunyuan3D generation backend.

\paragraph{Evaluation overview.}
We evaluate asset fidelity, layout accuracy, image similarity, and physical plausibility. The evaluation maintains two principles: (1) We evaluate the scene and the
assets at the finest granularity and (2) invisible assets should be excluded from evaluation.
When averaging the final metrics,
objects with a larger visible area in the reference image have greater weight in asset fidelity. Position and orientation errors use
asset bounding-box volumes as weights. The physical rates count each eligible entity equally.

\paragraph{Asset matching and evaluation units.}
We use Codex and GPT to propose mesh groupings and correspondences and then refine the assignments manually. Parts of one object, such as the legs, seat, and back of a chair, form a single asset.
Independently identifiable objects, such as individual plates on a table, are matched separately whenever
possible.

We use hierarchical matching to include as many assets as possible in the evaluation. In Astra and
VIGA reconstructions, objects associated with a recovered host may be missing or fused into its mesh.
We define a \emph{host asset} as a primary object in direct contact with the floor or a wall, such as a table or a cabinet. Each host forms a parent node of the objects attached to or supported by it (e.g., plates on the table). 
These attached or supported objects are defined as \emph{matched assets}.
After grouping mesh parts into assets, we further identify the host and matched assets, which formulate a \emph{matched host scene graph}.
Then, we first match hosts between the reconstruction and the ground-truth scene.
For Astra and VIGA, typically, all host assets can be identified and aligned.
For each host asset, we identify its attached objects on both the reconstruction and the ground-truth scene and pair them one to one
according to their object categories, appearance, and positions relative to the host. 
For each matched attached objects pairs, we separately evaluate them, then remove the attached objects from the corresponding host assemblies. 
Once all reliable correspondences have been established, the remaining unmatched attachments are grouped into the host. 
Any details fused into the host mesh stay with that host. 
We compare the two resulting groups as one paired evaluation unit, so differences in the remaining details contribute to its geometry and appearance scores.
For example, suppose the ground-truth table holds four plates and the reconstructed table holds only three corresponding plates. We compare the three matched plate pairs individually. The grouped unit
then compares the ground-truth table together with its fourth plate against the single reconstructed table, which reflects the missing fourth plates in the constructed scene.
Specifically, we manually spot-check the resulting groupings.
All manual refinement and spot-checking are conducted in a double-blind manner on randomized samples, with method identities hidden from human reviewers to prevent evaluation bias. We use these groupings solely to define evaluation units, preserving the original structure of both the reconstructed and ground-truth scenes.

\paragraph{Visibility weighting and aggregation.}
For a given asset metric, let $w_{c,i}$ denote the weight of evaluation
unit $i$ within scene $c$, and let $x_{c,i}$ denote its metric value.
We select evaluation units based on their visibility in the reference
image. Let $\mathcal A_c$ be the set of units eligible for the metric in
scene $c$, and let $\mathcal C$ be the set of evaluated scenes. We compute
a weighted average $S_c$ within each scene and an equally weighted mean
$\overline S$ across scenes:
\begin{equation}
\label{equ:app_asset_weight}
    S_c = \frac{\sum_{i\in\mathcal A_c} w_{c,i}x_{c,i}}
                 {\sum_{i\in\mathcal A_c} w_{c,i}},
    \qquad
    \overline S = \frac{1}{|\mathcal C|}\sum_{c\in\mathcal C} S_c.
\end{equation}
For asset geometry and appearance, we set $w_{c,i}=a_{c,i}$, where
$a_{c,i}$ is the unit's reference-visible pixel area, summed over its
members for a grouped unit. For asset position and orientation, we set
$w_{c,i}=v_{c,i}$, where $v_{c,i}$ is the unit's bounding-box volume.
For a matched host pair, an unaligned attached asset from the reconstruction
remains grouped with its host. 
If a ground-truth host has no match and is confirmed by manual inspection, the missing host is penalized with an asset LPIPS of $1$ and an
Asset F@2\% of $0$.
Position and orientation errors are computed over matched assets.
Collision and floating rates are computed over eligible reconstructed
entities.

\paragraph{Asset geometry.}
\textbf{Asset F@2\%.}
Asset F@2\% measures how closely the visible mesh surfaces of a reconstructed
asset match those of its ground-truth counterpart.
First, we use VLM-assisted front identification to orient assets with a verified semantic front to a common
canonical direction. We then center each unit at its bounding-box center and normalize its size by its bounding-box diagonal before shape comparison.
Let $\mathcal V_i^G$ and $\mathcal V_i^P$ be the visible ground-truth and aligned predicted surfaces of
unit $i$. We express the reference camera in the canonical frame and obtain these surfaces from first hits within the fixed reference-visible evaluation region. Let $P_i^{\mathrm{vis}}$ and $R_i^{\mathrm{vis}}$ be the fractions of prediction and ground-truth surface samples, respectively, whose
nearest distances to the counterpart visible surface are below $0.02D_i$, where $D_i$ is the ground-truth
box diagonal in the evaluation frame. We compute
\begin{equation}
\label{equ:app_visible_fscore}
    F_i@2\%=100\,\frac{2P_i^{\mathrm{vis}}R_i^{\mathrm{vis}}}
    {P_i^{\mathrm{vis}}+R_i^{\mathrm{vis}}},
\end{equation}
with $F_i@2\%=0$ when both fractions are zero.

\textbf{Shape fitting.}
Changes in proportions can reduce surface correspondence even when the defining parts agree. For example, many assets—especially in outdoor streets or close-up views—are partially occluded or truncated by the camera frustum (e.g., a table extending outside the image frame). Because the off-frame extent of such partially visible assets is inherently unobservable from a single image, naive bounding-box normalization can severely misalign their visible surfaces even when the visible geometry is accurately recovered. 
To address this issue, we first fit a proper
similarity transform, then optimize a bounded residual transform with independent scale factors along the
three axes, a yaw rotation, and a translation:
\begin{equation}
    T_{\mathrm{fit}}(x)
    =R_z(\psi)\operatorname{diag}(s_x,s_y,s_z)x+u.
\end{equation}
We constrain each scale factor to $[0.4,2.5]$ and the ratio of the largest to the smallest scale factor
to at most $3$. Each translation component lies in $[-0.25,0.25]$ in the normalized frame. We initialize
this fit by minimizing a smooth F-score loss on sampled points and refine it with the corresponding
hard-threshold objective. We apply the transform with the lowest final fitting loss to the evaluation copy and sample its visible surfaces for scoring.
This bounded alignment reduces the influence of proportion differences,
so the F-score better reflects agreement in the assets' visible structure
and defining parts.

\paragraph{Asset appearance.}
\textbf{Asset LPIPS.}
Asset LPIPS~\cite{LPIPS} measures the perceptual difference between the reconstructed
and ground-truth asset renders over the region visible in the reference image.
We render each matched unit with its original materials under common lighting.
Let $I_i^G$ be the ground-truth render, $I_{i,k}^P$ the predicted render
for alignment candidate $k$, and $\ell$ the spatial LPIPS distance map.
Using the fixed ground-truth visibility mask $M_i^G$ and candidate set
$\mathcal K_i$, we compute
\begin{equation}
\label{equ:app_asset_lpips}
    L_i^{\mathrm{asset}}=\min_{k\in\mathcal K_i}
    \frac{\sum_{u\in M_i^G}\ell(I_i^G,I_{i,k}^P)(u)}{|M_i^G|}.
\end{equation}
As in the geometry fit, we apply bounded adjustments to the predicted
asset's scale, yaw, and translation. 
We generate a fixed set of bounded scale, yaw, and translation candidates from an upright alignment. We
composite the renders over the same gray background and resize and pad them with their aspect ratios
preserved. The ground-truth mask follows the same image preprocessing and is held fixed across
candidates.

\paragraph{Layout accuracy.}
We register each reconstructed scene to the ground-truth frame with a shared similarity transform
$T_{\mathrm{scene}}(x)=sRx+t$, estimated from corresponding scene anchors or structural surfaces. We
apply this scene transform to the assets and camera for layout evaluation. Geometry and appearance use
their own asset-level evaluation fits.

\textbf{Position Error.}
For corresponding bounding-box bottom-center anchors $a_i^P$ and $a_i^G$, the relative position error is
\begin{equation}
\label{equ:app_position}
    e_i^{\mathrm{pos}}
    =100\,\frac{\|T_{\mathrm{scene}}(a_i^P)-a_i^G\|_2}{D_c},
\end{equation}
where $D_c$ is the maximum distance between the bounding-box centers of reference-visible ground-truth assets in scene $c$.

\textbf{Orientation Error.}
We use a VLM to identify assets with a distinct semantic front and manually spot-check the assigned
directions. After applying the shared scene rotation to the prediction, let $u_i^G$ and $u_i^P$ denote
the corresponding unit front vectors projected onto the horizontal plane. For assets with verified
directions, we compute
\begin{equation}
\label{equ:app_orientation}
    e_i^{\mathrm{ori}}
    =\frac{180}{\pi}\arccos\!\left(
        \operatorname{clip}\bigl((u_i^G)^\top u_i^P,-1,1\bigr)
      \right).
\end{equation}

\textbf{Camera Error.}
We express the ground-truth and submitted camera rotations, $R_G^C$ and $R_P^C$, in the same camera-axis
convention. The angular error measures their relative 3D rotation after scene alignment:
\begin{equation}
\label{equ:app_camera}
    e^{\mathrm{cam}}
    =\frac{180}{\pi}\arccos\!\left(
        \operatorname{clip}\!\left(
        \frac{\operatorname{tr}((R_G^C)^\top RR_P^C)-1}{2},-1,1
        \right)
      \right).
\end{equation}
The rotation angle captures differences in yaw, pitch, and roll.

\paragraph{Image similarity.}
\textbf{Image LPIPS.}
We render the final scene with its submitted camera, materials, and lighting. We resize the reference and
rendered images consistently and compute the mean of the spatial LPIPS distance over the full image
domain $\Omega$, of height $H$ and width $W$:
\begin{equation}
\label{equ:app_image_lpips}
    L^{\mathrm{image}}
    =\frac{1}{HW}\sum_{u\in\Omega}\ell(I^{\mathrm{ref}},I^{\mathrm{render}})(u).
\end{equation}

\paragraph{Physical plausibility.}
We evaluate physical plausibility with collision and floating rates on the submitted scene geometry.

\textbf{Collision Rate.}
We screen asset pairs by their bounding boxes and check area-weighted surface samples in both directions.
For a sample $x$ inside a closed material component of entity $j$, we measure its distance $d_j(x)$ to
the component boundary. A sample establishes penetration when
$d_j(x)>\max(\tau_{\mathrm{col}},\lambda_{ij}(x))+\varepsilon$, where
$\tau_{\mathrm{col}}=0.02\,\mathrm{m}$, $\lambda_{ij}(x)$ is the allowance for a declared local
connection (zero elsewhere), and $\varepsilon=10^{-6}\,\mathrm{m}$ is a numerical tolerance. Let $C_{ij}$
indicate whether either sampling direction finds such a witness. For the set $\mathcal E_c$ of countable
target entities, the scene rate is
\begin{equation}
\label{equ:app_collision}
    R_c^{\mathrm{col}}=\frac{1}{|\mathcal E_c|}
    \sum_{i\in\mathcal E_c}\mathbf 1\!\left[\exists j:\ C_{ij}=1\right].
\end{equation}
An entity involved in several penetrating pairs contributes once. Structural geometry can participate in
detection as a counterpart to a target entity.

\textbf{Floating Rate.}
For each support-evaluable entity $i$, we measure its minimum valid gap $g_i$ to an allowed support using
downward rays from the lower surface. For mounted or suspended assets, we measure the minimum surface
distance to the declared attachment host. We compute
\begin{equation}
\label{equ:app_floating}
    R_c^{\mathrm{float}}=\frac{1}{|\mathcal E_c^{\mathrm{sup}}|}
    \sum_{i\in\mathcal E_c^{\mathrm{sup}}}\mathbf 1[g_i>0.02\,\mathrm{m}],
\end{equation}
where $\mathcal E_c^{\mathrm{sup}}$ contains the entities with a verifiable support relationship and valid gap measurement. For each rate, we average over scenes with a nonempty denominator.

\paragraph{Normalized ablation scores.}
In ablation study, we report normalized averaged score for each evaluation aspect. 
For each asset fidelity, layout accuracy, and physical plausibility
submetric, we obtain its minimum and maximum in the main comparison (Mathes and 3 baselines, 120 method–scene pairs). 
We use these bounds for min--max normalization on a 100-point scale, with higher
scores indicating better performance. Each aspect score averages its
normalized submetrics, and the overall score is the mean
of the three aspect scores. We report Image LPIPS on its original scale.

\section{Failure Analysis of GPT-6 Astra}
\label{app:astra_failure}

To understand what errors GPT-6 Astra makes and how they arise during
refinement, we analyze ten recorded reconstruction stages for each of
15 scenes sampled from \method-Bench. Astra runs in Codex with Hunyuan3D MCP.
We identify severe errors in the final reconstructions and trace the
affected assets and structures through the preceding stages.

\paragraph{Candidate screening and manual review.}
We combine metric-based screening with manual review to identify three
types of severe error in the final reconstruction. These are (1) apparent asset
fidelity errors in geometry or appearance, (2) substantial asset pose errors in position, scale or orientation, and (3) primary errors in background spatial structure.
For asset-level errors, we focus on host assets with substantial
visibility in the reference image. 
Within each scene, we first nominate assets
with the lowest visible-surface F@2\% scores or the highest Asset LPIPS,
Position Error, or Orientation Error values. We compare each candidate
with its ground-truth counterpart, manually assess the discrepancy, and
retain those judged critically severe. 
Moreover, we inspect background structure directly against the ground-truth scene, looking for discrepancies such as an incorrect room shape indoors or an incorrect building layout outdoors. We verify the relevant spatial relationships in the scene geometry when needed. We count each confirmed error once per scene, target asset or region, and error category.

\paragraph{Error trajectories.}
For each retained error, we track the same asset or structural
relationship across all ten stages. We record when the discrepancy first
became observable, which stages contain changes to the target, and how
many identifiable adjustments the agent made. We assign each error one
of the following trajectory labels.

\begin{itemize}
    \item \textbf{A. Repeated repair attempts with a residual error.}
    The agent explicitly identifies the discrepancy during VLM-based
    visual review and makes at least two targeted adjustments.
    Individual edits may improve or worsen the match to the ground truth,
    and the discrepancy remains in the final reconstruction.

    \item \textbf{B. Deterioration during refinement.}
    The relevant asset property or spatial relationship is initially
    correct. An identifiable edit later introduces a substantial error,
    for example when the agent changes the target to improve the rendered
    match or acts on a mistaken interpretation of the reference.

    \item \textbf{C. Persistent error without an observed repair.}
    The discrepancy is present in the initial reconstruction and remains
    unaddressed through the final stage.
\end{itemize}

\paragraph{Failure patterns.}
We confirmed 43 distinct severe errors across the 15 sampled scenes
(Table~\ref{tab:app_astra_failure_types}). The trajectories show that
Astra can overlook substantial geometry and appearance discrepancies
even on prominent assets. Once a pose error is recognized, repeated
adjustments can still leave the underlying discrepancy unresolved.
Edits intended to improve the rendered view can also disrupt initially
correct spatial relationships. These patterns illustrate two recurring
failure modes in Astra: \emph{perceptual hallucination} in interpreting
the reference and \emph{ineffective refinement} in correcting the 3D scene.

\begin{table}[t]
    \centering
    \small
    \setlength{\tabcolsep}{4pt}
    \caption{Confirmed severe errors in the final reconstructions of
    15 \method-Bench scenes. Shares are computed over all 43 errors.
    Columns A--C give the trajectory counts.}
    \label{tab:app_astra_failure_types}
    \begin{tabular}{@{}lrrrrr@{}}
        \toprule
        Error category & Count & Share & A & B & C \\
        \midrule
        Asset fidelity & 24 & 55.8\% & 9 & 3 & 12 \\
        Asset pose & 15 & 34.9\% & 7 & 4 & 4 \\
        Background spatial structure & 4 & 9.3\% & 0 & 3 & 1 \\
        \midrule
        Total & 43 & 100.0\% & 16 & 10 & 17 \\
        \bottomrule
    \end{tabular}
\end{table}

We examine three reconstruction trajectories using saved Blender scenes,
executed editing scripts, and the agent's public progress messages. The cases
illustrate an introduced structural error, a persistent orientation error,
and repeated refinement of an incorrect asset interpretation.

\begin{figure}[htbp]
  \centering
  \includegraphics[width=0.84\linewidth]{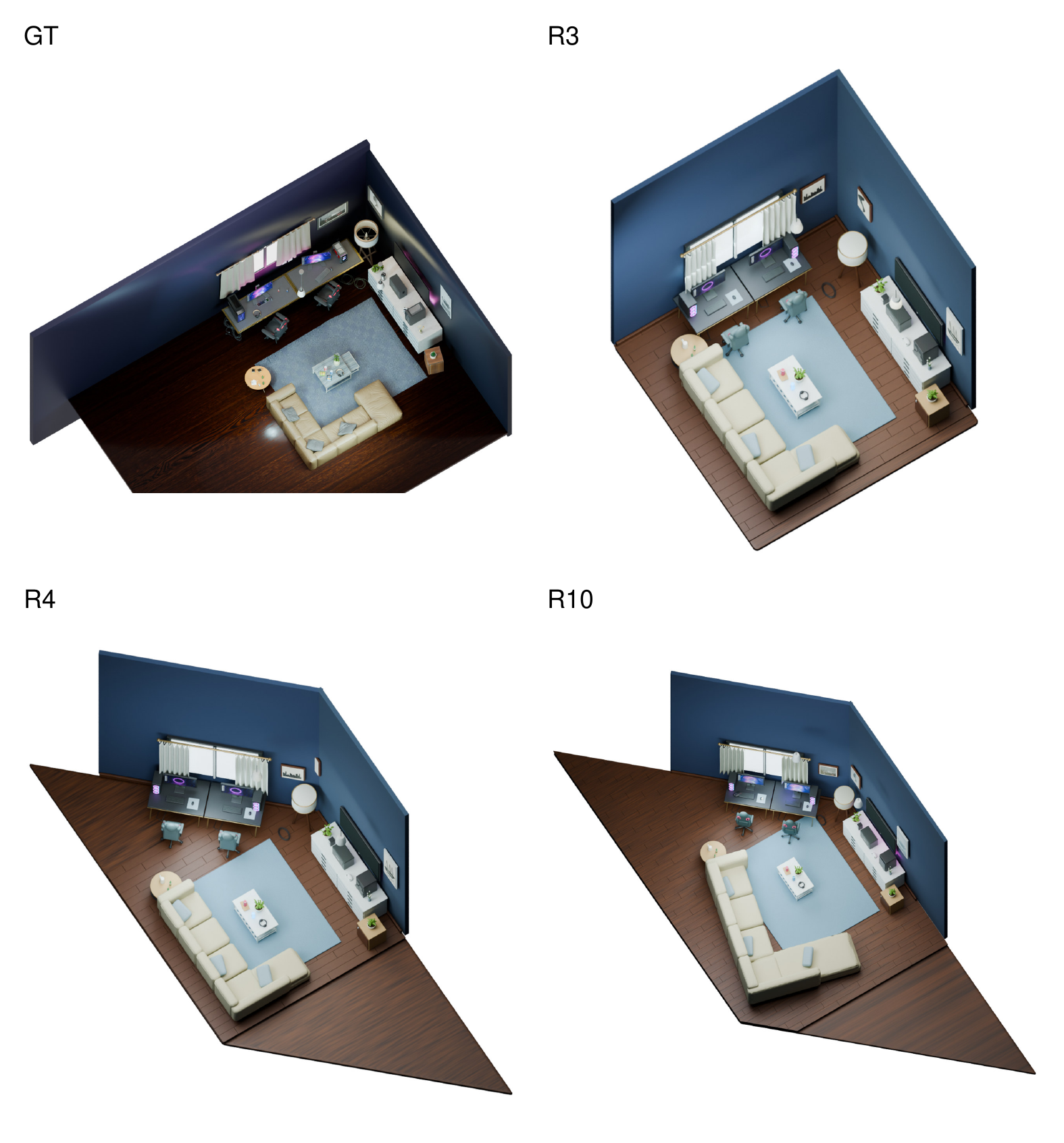}
  \caption{Game-room reconstruction. The GT and R3 have a right-angle
  corner; R4 introduces a $133^{\circ}$ corner that persists in R10.}
  \label{fig:room-layout}
\end{figure}

\paragraph{Case 1: A structural error introduced during refinement.}
The game-room reconstruction retained a $90^{\circ}$ wall corner through R3.
At R4, the editing script explicitly attempted to ``open the visible corner
to match reference projected wall directions.'' It rotated the left wall
and gaming-area assembly by $43^{\circ}$, changing the interior corner to
$133^{\circ}$. This angle persisted through R10
(Figure~\ref{fig:room-layout}). The agent's subsequent public assessment was:
\begin{quote}
\emph{``Round 4 has brought the projected directions of the walls and the
two-person desk closer to the reference.''}
\end{quote}
Later edits focused on furniture, floor boundaries, materials, and lighting,
while the incorrect wall angle remained.

\begin{figure}[htbp]
  \centering
  \includegraphics[width=\linewidth]{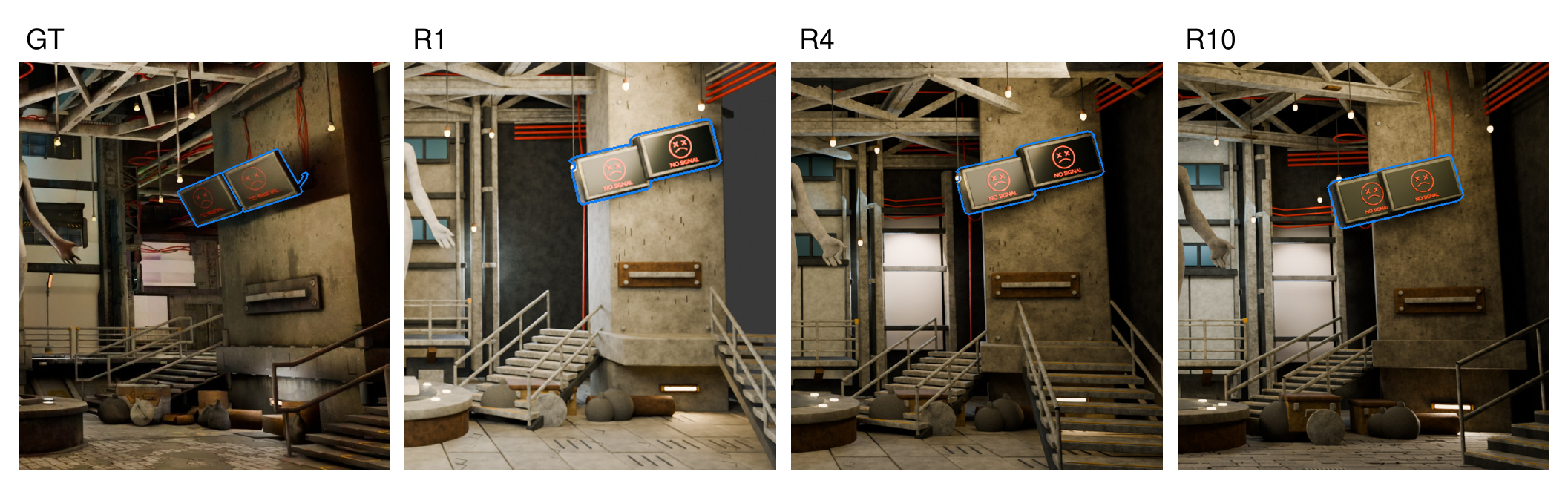}
  \caption{Right-hand warning displays in the statue hall. Blue outlines
  identify the displays.}
  \label{fig:factory-monitors}
\end{figure}

\paragraph{Case 2: A persistent monitor-orientation error.}
In \cref{fig:factory-monitors}, the two right-hand warning displays in the statue hall retained the same
world-space rotational transforms across all ten checkpoints. At R4, their host pier was rotated by
$18^{\circ}$ without a corresponding rotation of the displays. At R9, the right displays were translated, but their orientations were unchanged.
The orientation error therefore survived for ten iteration rounds.

\begin{figure}[htbp]
  \centering
  \includegraphics[width=\linewidth]{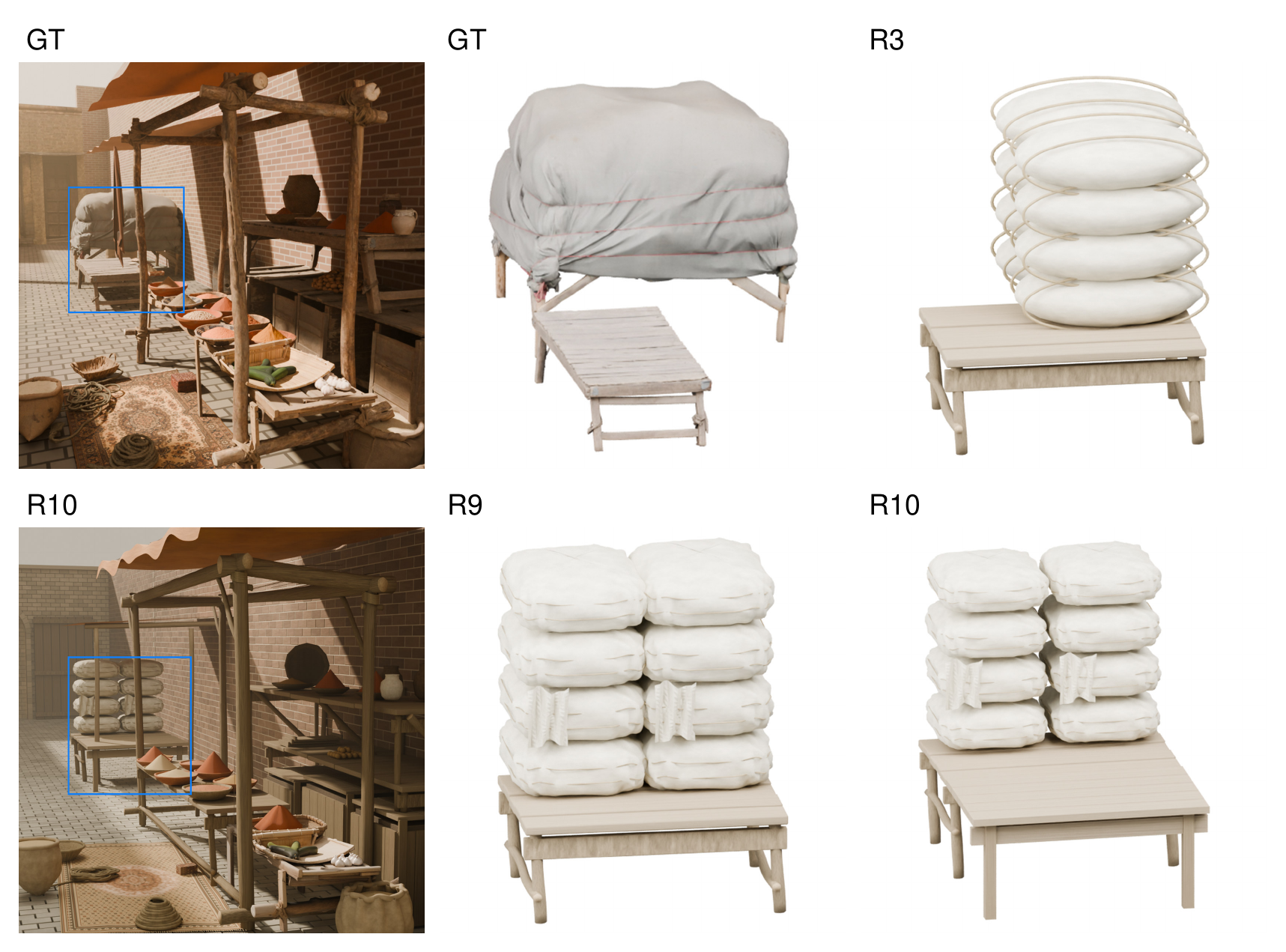}
  \caption{Bazaar cargo assembly. The left column shows square crops of
  the complete GT and R10 images, with the target assembly outlined in
  blue. The remaining panels show isolated white-background renders:
  GT and R3 above, R9 and R10 below.}
  \label{fig:bazaar-cargo}
\end{figure}

\paragraph{Case 3: Repeated refinement of the wrong cargo interpretation.}
The bazaar GT contains rear cargo under a continuous draped and tied cover,
with a separate low table in front. The reconstruction instead represents
the cargo as separate cloth bales.
At R4, Astra rebuilt the cargo as eight separate bales. Subsequent edits changed the bales and their support, but the continuous draped cover remained absent at R10, as is presented in \cref{fig:bazaar-cargo}.

\section{Mathes Implementation Details}
\label{app:implementation}
This section explain \method's design in detail.

\subsection{3D subagents and tool bricks}
\label{app:subagents}

\paragraph{3D subagent execution.}
The subagent plans a brick chain from the task and the description cards for its available bricks. The
harness prepares the inputs, completes the dependencies, and executes the chain. The subagent reviews the
outputs and uses them to report its findings or revise the chain, as shown in
Algorithm~\ref{alg:subagent_execution}.

\begin{algorithm}[t]
\caption{Execution of a 3D subagent request}
\label{alg:subagent_execution}
\begin{algorithmic}[1]
\Require Task $q$, image or scene references $X$, brick cards $\mathcal{B}$, attempt budget $N$
\State $C \gets \mathrm{Plan}(q,X,\mathcal{B})$ \hfill\textit{(bricks and providers)}
\For{$i=1,\ldots,N$}
    \State $(\widehat{C},f) \gets \mathrm{Harness.Complete}(C,X)$
    \If{$\widehat{C}$ is complete}
        \State $Y \gets \mathrm{Harness.Execute}(\widehat{C})$
        \State $f \gets \mathrm{Review}(q,X,Y)$
        \State \textbf{if} $\mathrm{Accepted}(f)$ \textbf{then} \Return $\mathrm{Report}(Y,f)$
    \EndIf
    \State $C \gets \mathrm{Revise}(C,f)$
\EndFor
\State \Return available outputs with their review status
\end{algorithmic}
\end{algorithm}

\paragraph{Subagent tasks.}
The perception subagent typically returns:
\begin{itemize}
    \item \textbf{Asset hierarchy.}
    Major assets and their constituent parts. For example, a dictionary entry \texttt{\{desk: [tabletop,
    legs]\}} groups the parts under the desk.
    \item \textbf{Camera parameters.}
    The camera intrinsics $K$ and, when estimated, a camera-to-scene pose $(R,t)$. For example, $K$
    contains the focal lengths $(f_x,f_y)$ and the principal point $(c_x,c_y)$.
    \item \textbf{Object layout.}
    The bottom-center position $\mathbf p=(x,y,z)$ and dimensions $(w,d,h)$ of each major asset in a
    shared scene frame, with yaw $\psi$ when its direction is estimated.
    \item \textbf{Scene graph.}
    Relations expressed as subject--predicate--object triples with their comparison frame. For example,
    $(\texttt{monitor},\texttt{supported\_by},\texttt{desk})$ defines a support relation and
    $(\texttt{chair},\texttt{faces},\texttt{desk})$ specifies a facing relation in the horizontal plane.
    \item \textbf{Visualizations.}
    Visualizations of the brick chain outputs, such as the chair mask, its depth map, and the associated
    point-map overlay.
\end{itemize}
The creator subagent returns textured meshes, file paths, dimensions, semantic front directions, and a
review of geometry and appearance. The verifier subagent returns issues with their targets, severity
scores, and supporting observations. The main agent can request the outputs relevant to its current task.

\paragraph{Tool brick interfaces.}
\cref{tab:appendix_bricks} specifies each brick's inputs and outputs. The perception subagent can use the perception bricks. The creator subagent can use the creation bricks and the localization and segmentation bricks. The verifier subagent can use the perception and verification bricks. The harness adapts the shared input and output types to the selected providers.

\begin{table*}[t]
\centering
\caption{Tool brick input and output interfaces. A dash denotes an
operation implemented by the harness. Adapters supply additional
provider-specific inputs.}
\label{tab:appendix_bricks}
\footnotesize
\renewcommand{\arraystretch}{1.15}
\setlength{\tabcolsep}{4pt}
\begin{tabular}{@{}p{0.17\textwidth}p{0.20\textwidth}p{0.29\textwidth}p{0.27\textwidth}@{}}
\toprule
Brick & Provider & Inputs & Outputs \\
\midrule
\multicolumn{4}{@{}l}{\textbf{Perception}} \\
$\boxed{\text{get\_bbox}}$ & Grounding DINO~\cite{groundingdino}, YOLO-World~\cite{yolo-world}
 & RGB image, text queries & 2D bounding boxes \\
\multirow[c]{2}{*}{$\boxed{\text{get\_mask}}$} & SAM2~\cite{ravi2025sam} (box prompt)
 & RGB image, 2D bounding boxes & Target masks \\
 & SAM3~\cite{carion2026sam} (text prompt) & RGB image, text queries & Target masks \\
$\boxed{\text{get\_depth}}$ & Depth Anything V2~\cite{yang2024depth}, Depth Anything 3~\cite{depthanything3}
 & RGB image & Depth map \\
$\boxed{\text{get\_point\_map}}$ & MoGe2~\cite{wang2026moge}, VGGT~\cite{vggt}, Depth Anything 3
 & RGB image & 3D point map in camera coordinates \\
$\boxed{\text{get\_camera}}$ & VGGT
 & RGB image & Camera intrinsics and pose \\
$\boxed{\text{camera\_to\_scene}}$ & ---
 & Camera-frame points or pose, or depth samples with pixel coordinates
   and camera intrinsics
 & 3D points or pose in scene coordinates, camera-to-scene transform \\
\multirow[c]{2}{*}{$\boxed{\text{get\_layout}}$\textsuperscript{b}} & SAM3D~\cite{sam3d}
 & RGB image, target description & Oriented 3D asset pose in camera coordinates \\
 & --- (geometry) & Asset points in scene coordinates
 & Visible axis-aligned 3D box in scene coordinates \\
\midrule
\multicolumn{4}{@{}l}{\textbf{Creation}} \\
$\boxed{\text{refine\_mask}}$ & Hy-Image~\cite{hy_image}
 & RGB asset crop, asset mask & Refined masked RGB crop \\
$\boxed{\text{text2mesh}}$ & Hunyuan3D
 & Asset description & Textured mesh \\
$\boxed{\text{image2mesh}}$ & Hunyuan3D, TRELLIS~\cite{trellis}
 & Asset conditioning image & Textured mesh \\
\midrule
\multicolumn{4}{@{}l}{\textbf{Verification}} \\
$\boxed{\text{visual\_check}}$ & VLM
 & Reference and rendered RGB images & Local and global visual discrepancies \\
$\boxed{\text{check\_collision}}$ & --- & Standardized Blender scene\textsuperscript{c}
 & Penetrating pairs, asset count, penetration depths \\
$\boxed{\text{check\_floating}}$ & --- & Standardized Blender scene\textsuperscript{c}
 & Floating assets, support gaps, contact fractions \\
$\boxed{\text{check\_semantic}}$ & --- & Standardized Blender scene, reference scene graph with relation frames\textsuperscript{c}
 & Violated relations, affected assets, measurements \\
\bottomrule
\end{tabular}

\par\smallskip
\begin{minipage}{0.98\textwidth}
\scriptsize\raggedright
\textsuperscript{b} SAM3D estimates an oriented pose. The geometry
implementation takes the coordinate-wise extrema of the supplied
scene-frame asset points to obtain a visible axis-aligned 3D box.
\par
\textsuperscript{c} A standardized Blender scene records which Blender
objects belong to each asset and specifies front directions for assets
with a clear semantic front.
\end{minipage}
\end{table*}

\begin{table*}[htbp]
\centering
\caption{Representative brick calls and chains. Arrows indicate data
dependencies. Parenthesized groups provide outputs that the harness
combines. The harness supplies camera intrinsics for depth back-projection.}
\label{tab:appendix_chains}
\scriptsize
\setlength{\tabcolsep}{4pt}
\renewcommand{\arraystretch}{1.12}
\begin{tabular}{@{}p{0.17\textwidth}p{0.62\textwidth}p{0.17\textwidth}@{}}
\toprule
Task & Brick chain & Output \\
\midrule
Localization & $\boxed{\text{get\_bbox}}$ & 2D bounding boxes \\
Segmentation (text) & $\boxed{\text{get\_mask}}$ (SAM3) & Target masks \\
Segmentation (boxes) &
$\boxed{\text{get\_bbox}}\!\rightarrow\!\boxed{\text{get\_mask}}$ (SAM2)
& Target masks \\
\midrule
Camera estimation & $\boxed{\text{get\_camera}}$ & Camera intrinsics and pose \\
Asset depth &
$(\boxed{\text{get\_depth}},\,
\boxed{\text{get\_bbox}}\!\rightarrow\!\boxed{\text{get\_mask}})$
& Asset depth samples \\
Asset points &
$(\boxed{\text{get\_point\_map}},\,\boxed{\text{get\_mask}})$
& Visible asset points \\
Bounds from depth &
$(\boxed{\text{get\_depth}},\,\boxed{\text{get\_mask}})$
$\rightarrow\boxed{\text{camera\_to\_scene}}$
$\rightarrow\boxed{\text{get\_layout}}$ (geometry)
& Scene-frame axis-aligned 3D box \\
Bounds from points &
$(\boxed{\text{get\_point\_map}},\,\boxed{\text{get\_mask}})$
$\rightarrow\boxed{\text{camera\_to\_scene}}$
$\rightarrow\boxed{\text{get\_layout}}$ (geometry)
& Scene-frame axis-aligned 3D box \\
Oriented layout &
$\boxed{\text{get\_layout}}$ (SAM3D)
$\rightarrow\boxed{\text{camera\_to\_scene}}$
& Oriented 3D pose in scene coordinates \\
\midrule
Image-driven creation &
$\boxed{\text{get\_mask}}\!\rightarrow\!\boxed{\text{image2mesh}}$
& Textured mesh \\
Refined creation &
$\boxed{\text{get\_mask}}\!\rightarrow\!\boxed{\text{refine\_mask}}
\!\rightarrow\!\boxed{\text{image2mesh}}$
& Textured mesh \\
Text-driven creation & $\boxed{\text{text2mesh}}$ & Textured mesh \\
\bottomrule
\end{tabular}
\end{table*}

\paragraph{Visual and geometric verification.}
The verifier subagent uses multiple verification bricks to check scene  differences and errors. 
Before invoking the verifier, the main agent binds each asset to its Blender objects, for example by grouping the legs, seat, and back of a chair under one asset. The main agent also needs to record the fronts of assets with a clear semantic orientation. Then the verifier can invoke following bricks:

\textbf{Visual.}
The $\boxed{\text{visual\_check}}$ brick uses a VLM to select the two regions with the strongest apparent discrepancies between the reference and the current render. The local reviews inspect paired magnified crops for identity, shape, pose, appearance, and occlusion. 
A global review examines the full images,
considers the local findings and related 3D evidence provided by other bricks, and checks scene-level discrepancies such as room structure, camera framing, and lighting. 
The local and global reviews use the same model as the verifier subagent, GPT-6.1-Sol in the default setting.

\textbf{Collision.}
The $\boxed{\text{check\_collision}}$ brick uses bounding boxes to screen
asset pairs and a bounding volume hierarchy (BVH) to query triangle
intersections. For each candidate pair, it uses ray parity to check
whether surface samples from each asset lie inside a closed mesh
component of the other. For a sample $\mathbf{x}$ inside a component
$B$, the penetration depth is its distance to the nearest point on the
component boundary,
$d_B(\mathbf{x})=\min_{\mathbf{y}\in\partial B}
\|\mathbf{x}-\mathbf{y}\|_2$.
The brick reports the penetrating pairs, the number of affected assets,
and the measured depths.

\textbf{Floating.}
The $\boxed{\text{check\_floating}}$ brick identifies candidate supports
from support relations and nearby geometry. It samples the lower surface
of each asset and casts downward rays from those samples to the candidate
supports. It records the minimum measured gap and the near-contact
fraction $|L_{\mathrm{contact}}|/|L|$, where $L$ is the set of lower-surface
samples and $L_{\mathrm{contact}}$ is the subset within the contact
tolerance. For mounted and suspended assets, it checks the asset against
its specified attachment host.

\textbf{Semantic relations.}
The $\boxed{\text{check\_semantic}}$ brick takes the scene graph returned
by the perception subagent and checks each reference relation on the
bound Blender assets in the specified frame. It uses projected positions
to check image-plane ordering, depth to check front--back relations, and
geometric tests to check support and containment. For example, to check
$\texttt{chair}\ \texttt{faces}\ \texttt{desk}$, it measures the angle
between the chair's horizontal front direction and the horizontal vector
from the chair to the desk. It reports a violation if the angle exceeds
the relation's tolerance.

\paragraph{Automatic brick chain completion.}
The subagent selects the bricks and providers for a task. The harness
resolves their required inputs and executes the chain in dependency
order. It automatically prepares and transfers intermediate data for
the four connection patterns below. \Cref{tab:appendix_chains} shows
representative chains.

\begin{itemize}
    \item \textbf{Detection to segmentation.}
    $\boxed{\text{get\_bbox}}$ to $\boxed{\text{get\_mask}}$.
    The harness maps the bounding boxes from the original image grid
    to the box-prompted segmenter's input grid, then maps the resulting
    masks back to the original grid.

    \item \textbf{Masks to depth and points.}
    $\boxed{\text{get\_mask}}$ with $\boxed{\text{get\_depth}}$ or
    $\boxed{\text{get\_point\_map}}$.
    The harness supplies the shared RGB image and uses the recorded crop
    and resize transforms to align each mask to the depth or point-map
    grid by nearest-neighbor resampling. It then selects the asset's
    depth samples with their pixel coordinates, or its visible 3D points.

    \item \textbf{Geometry to scene layout.}
    The harness passes the selected depth samples from
    $\boxed{\text{get\_depth}}$ or points from
    $\boxed{\text{get\_point\_map}}$ to
    $\boxed{\text{camera\_to\_scene}}$. For depth samples, it also
    supplies camera intrinsics expressed on the depth grid, obtaining
    them from $\boxed{\text{get\_camera}}$ when needed. It forwards the
    resulting scene-frame points to the geometry implementation of
    $\boxed{\text{get\_layout}}$. For the SAM3D implementation, the
    harness passes the estimated asset pose from
    $\boxed{\text{get\_layout}}$ to $\boxed{\text{camera\_to\_scene}}$.

    \item \textbf{Conditioning images to meshes.}
    $\boxed{\text{get\_mask}}$ to $\boxed{\text{image2mesh}}$,
    optionally via $\boxed{\text{refine\_mask}}$.
    The harness extracts an RGB crop using the asset mask and pads it
    while preserving its aspect ratio. If refinement is selected, it
    passes the crop and its aligned mask to $\boxed{\text{refine\_mask}}$.
    It then passes the original or refined crop to
    $\boxed{\text{image2mesh}}$.
\end{itemize}

\begin{figure*}[htbp]
    \centering

    \includegraphics[width=0.98\textwidth]{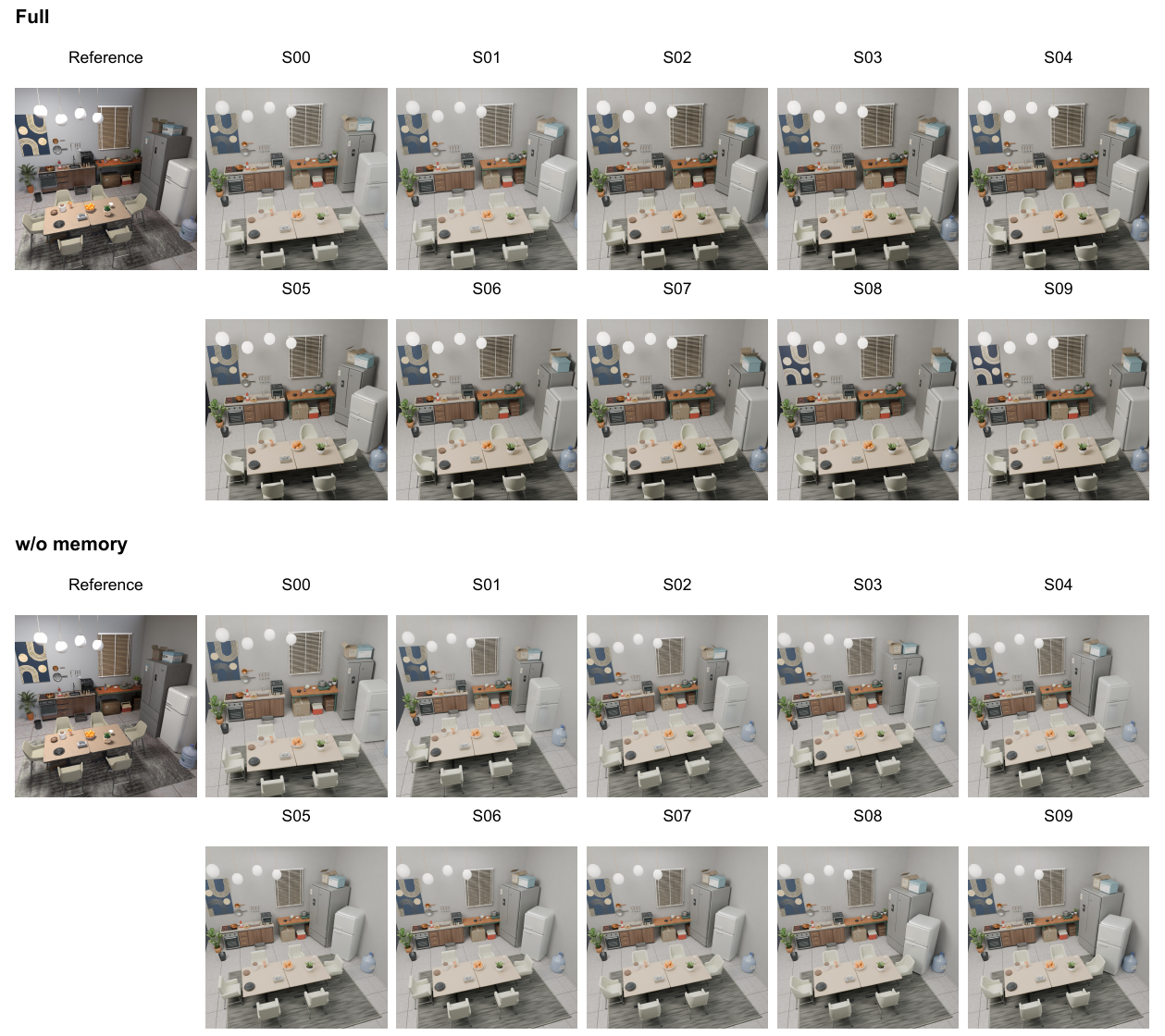}

    \caption{
        Refinement trajectories for Full \method{} and \emph{w/o Memory}.
        Each trajectory shows the reference followed by nine refinement
        rounds (S01--S09). In Full \method{}, the advisor recommends a
        wall-based orientation constraint at S06. The \emph{w/o Memory}
        trajectory revisits refrigerator orientation and occlusion in
        several rounds.
    }
    \label{fig:memory_trajectories}
\end{figure*}

\newcommand{\MemoryRow}[2]{%
  \parbox[t][3.6em][t]{\linewidth}{\raggedright\strut #1}
  &
  \parbox[t][3.6em][t]{\linewidth}{\raggedright\strut #2}
  \\
}

\begin{table*}[htbp]
\centering

\begin{minipage}[t]{0.49\textwidth}
\centering
\caption{Summarized issues and executed repairs for \emph{w/o Memory}.}
\label{tab:memory_baseline}

\footnotesize
\setlength{\tabcolsep}{3pt}

\begin{tabular}{@{}p{0.48\linewidth}p{0.48\linewidth}@{}}
\toprule
Round / issue & Agent repair \\
\midrule

\MemoryRow
    {S01: Camera framing mismatch}
    {Fit camera landmarks and edges}

\MemoryRow
    {S02: Residual projection error}
    {Orbit the camera around a fixed target}

\MemoryRow
    {S03: Refrigerator scale mismatch}
    {Rescale the refrigerator body}

\MemoryRow
    {{S04: Refrigerator facing mismatch}}
    {{Rotate the refrigerator root}}

\MemoryRow
    {{S05: Inconsistent refrigerator orientations}}
    {{Rotate both refrigerator roots}}

\MemoryRow
    {S06: Disconnected countertops}
    {Extend countertop and apron meshes}

\MemoryRow
    {S07: Boxy chair silhouettes}
    {Procedurally rebuild all chair shells}

\MemoryRow
    {{S08: Refrigerator occlusion and intersections}}
    {{Relayout refrigerators using collision checks}}

\MemoryRow
    {{S09: Persistent facing and occlusion errors}}
    {{Fine-tune poses using projected proportions}}

\bottomrule
\end{tabular}
\end{minipage}
\hfill
\begin{minipage}[t]{0.49\textwidth}
\centering
\caption{Summarized issues and advisor recommendations for Full.}
\label{tab:memory_full}

\footnotesize
\setlength{\tabcolsep}{3pt}

\begin{tabular}{@{}p{0.48\linewidth}p{0.48\linewidth}@{}}
\toprule
Round / issue & Advisor recommendation \\
\midrule

\MemoryRow
{S01: Misoriented refrigerators}
{Jointly rotate and reposition both refrigerators}

\MemoryRow
    {S02: Flat, washed-out lighting}
    {Adjust intensity and exposure}

\MemoryRow
    {S03: Water jug outside frame}
    {Constrain visibility and floor contact}

\MemoryRow
{S04: Disconnected chair backs and arms}
{Rebuild all chairs with continuous curved shells}

\MemoryRow
    {S05: Workbench gaps and box intersections}
    {Check mesh support and clearance}

\MemoryRow
    {{S06: Refrigerators remain oblique}}
    {Align the back of each refrigerator with its corresponding wall.}

\MemoryRow
    {S07: Floating carton flaps}
    {Use true flap-to-rim hinge edges}

\MemoryRow
    {{S08: Raised, mismatched artwork}}
    {{Switch to a flat image texture}}

\MemoryRow
    {S09: Countertop junction gap}
    {Align measured countertop edges}

\bottomrule
\end{tabular}
\end{minipage}

\end{table*}

\subsection{Evolving advisor and experience bank}
\label{app:advisor}

\paragraph{Verifier findings and issue consolidation.}
The verifier receives the brick outputs and assigns each issue $p_i$
a severity score $s_i\in[0,100]$ based on its current impact, with
higher scores indicating more severe discrepancies. The findings include violations of asset relations, such as a chair facing away from
a desk, discrepancies in asset geometry, and scene-level issues such as insufficient lighting or an
incorrect camera view.

Different verification bricks may identify the same issue, so we first merge related issues before passing them to the advisor.
For asset-specific findings, we group related issues by asset and aspect, including appearance, size, and pose. 
For example, reports of an incorrect sofa shape and an incorrect cushion shape can form a single sofa appearance issue that retains both descriptions.
For scene-level issues, such as a camera mismatch or a dark room, we propose merges using text-embedding similarity. 
Subsequently, a VLM reviews these proposals and checks whether the issue combination is reasonable. 
New issues' severity take the highest severity score of issues before merging.
This consolidation gives the advisor a compact issue set and supports
tracking the same issue over successive rounds.

\paragraph{Repair identification.}
Experience bank also records the history repairs made to the issues.
The repair record is submitted by the main agent.
At each verifier call, the main agent summarizes the repairs it executed for each issues reported in the previous verification. 
Specifically, it submits the repairs' motivation, and the actual operation and parameters. 
For example, the main agent reports that, it translated a chair root by $0.15\,\mathrm{m}$ along the scene's $x$ axis to align it with the table. 
Here, ``aligning with the table'' is the motivation for the repair, while ``translated a chair root by $0.15\,\mathrm{m}$'' is the operation and specific parameters.

\paragraph{Cross-round tracking and repair outcomes.}
The experience bank tracks the history of each issue.
It is maintained strictly within a single scene across its refinement rounds, avoiding cross-scene data leakage. 
Across verifications, the advisor needs to track whether a previously reported issue persists and evaluates the executed repair. 
Asset-specific issues retain their history when the same asset and defect aspect are observed again, even when the reported size, pose, or description changes. The VLM matches other issues to prior records using the affected scene region or relation and the underlying defect.

For each executed repair, the advisor compares the reference with before-and-after observations of the same target. It also uses relevant numerical evidence from 3D verification outcomes, such as penetration depth, support gap, or orientation error. 
Based on these evidence, it assigns an outcome $o_i\in[-1,1]$ that reflects the change in the target discrepancy. A score of $1$ represents resolution or substantial improvement, $0$ represents no material change, and $-1$ represents substantial regression.
Compared with open-ended full-scene 2D inspection by a coding agent, this evaluation is less prone to perceptual hallucination for two reasons: (1) the VLM is scoped to verify the localized issues via targeted before-and-after comparison rather than diagnosing the entire scene at once, and (2) its judgment is grounded in quantitative 3D measurements returned by the verifier bricks.

\paragraph{Issue and strategy grouping.}
Subsequently, the advisor groups individual issues into reusable types $P$ and groups the repairs within each issue type into strategy types $R_j$. 
First, we propose issue groups by average-linkage clustering of text embeddings
using cosine distance. 
The advisor then checks and refines these groups by checking whether members share the same defect condition and can be solved with similar strategies. It then summarizes the issue cluster into an issue type.
For example,  ``chairs have wrong cushion shapes'' and ``the cup on the cupboard is missing'' can be semantically different, but they share similar conditions: host asset has the wrong attachment, and both can be solved by re-generation or other strategies, thus the advisor groups them into the same issue type.
Then, for each issue type, their history repairs are extracted and clustered. The advisor further checks and adjusts the repair clusters, and summarizes them into strategies.
For example, two changes to light intensity can share a strategy despite different magnitudes, while repositioning the light is a separate strategy. Finally, each strategy's utility is calculated as the mean of the available outcome scores of its assigned repairs.

\paragraph{Severity and strategy recommendation.}
The advisor prioritizes the current issues using the severity scores and the total number of previous repair attempts for each issue, following the formula in the main text.
It is worth noticing that, we penalize every prior attempt via $-\alpha t_i$ to prevent the agent from getting trapped in diminishing-returns micro-polishing (e.g., repeatedly nudging parameters by tiny margins) and starving other severe issues under a finite refinement budget.
Issues whose penalized priority drops to zero are filtered out from the top-$K$ selection. For a selected issue of type $P$, it samples a strategy from the historical strategies with assessed outcomes, $\mathcal R(P)$, and a
strategy-exploration option $R_{\mathrm{alt}}$ with fixed utility $O_{\mathrm{alt}}=0$:
\begin{equation}
\label{equ:appendix_strategy_sample}
    \Pr(R_j\mid P)=
    \frac{\exp(O_j/\tau)}
    {\sum_{R_k\in\mathcal R(P)\cup\{R_{\mathrm{alt}}\}}\exp(O_k/\tau)},
\end{equation}
where $O_j$ is the mean historical outcome of strategy $R_j$ and $\tau>0$ is the temperature. The exploration option is selected when no strategies have been proposed. When $R_{\mathrm{alt}}$ is sampled, the advisor examines past operations and their outcomes and proposes a different intervention. The recommendation states the issue, affected assets, and proposed operation. 
We set $K=6$ and $\alpha=8$ in the issue-priority rule and use
$\tau=0.5$ for strategy sampling.

\section{Long-Task Refinement Trajectories}

\Cref{fig:memory_trajectories,tab:memory_baseline,tab:memory_full} trace a refrigerator orientation issue in the long-task experiment. Both variants start from the same reconstruction. The main agent selects and executes repairs in response to verifier feedback. 
In Full Mathes, it receives advisor recommendations informed by previous repair outcomes and executes the corresponding repair.
Though in w/o memory, the advisor does not give strategy recommendations, the main agent still needs to explore a new strategy without consulting the experience bank. 
Each row shows one reported issue from the corresponding refinement round. Table 9 lists the repairs executed by the main agent in w/o Memory, and Table 10 lists the advisor’s recommendations in Full Mathes.

In Full \method, the correction at S01 partially improves the refrigerator orientations. During S02--S05, the agent attends to lighting, jug visibility, chair geometry, and workbench relations. The advisor retains the refrigerator issue and its repair history during these intervening rounds.
When the refrigerator issue returns at S06, the advisor uses the low utility of the previous projection-based repair to suggest a different constraint. The earlier repair inferred rotations from projected door-edge slopes and visible side proportions. The S06 recommendation identifies each refrigerator's back and its corresponding wall and aligns their planes. Following this recommendation, the agent aligned the refrigerators' orientations with their corresponding walls, directly resolving the issue.

In \emph{w/o Memory}, the main agent receives the reported issues and performs and records its own repairs. Its submitted repair descriptions let us trace the operations in \cref{tab:memory_baseline}. The agent rotates the refrigerator roots at S04--S05, rearranges the refrigerators using collision checks at S08, and refines their poses using projected proportions at S09. Facing and occlusion discrepancies recur across these rounds.

The full trajectory shows how the advisor preserves an issue while other repairs take priority and uses the recorded outcome to propose a different strategy when the issue returns.

\end{document}